\let\basebibliographystyle\bibliographystyle
\def\bibliographystyle#1{\basebibliographystyle{exportednat}}
\documentclass{colt2026}
\let\bibliographystyle\basebibliographystyle
\jmlrvolume{}\jmlryear{}\jmlrworkshop{}\jmlrpages{}\jmlrproceedings{}{}
\editor{}
\usepackage{times,etoolbox,mathtools,enumitem,microtype,booktabs,array,tikz}
\usetikzlibrary{arrows.meta,positioning,calc}
\definecolor{ink}{HTML}{17354E}
\definecolor{bay}{HTML}{006960}
\definecolor{ochre}{HTML}{A64C1D}
\hypersetup{colorlinks=true,linkcolor=ink,citecolor=bay,urlcolor=bay,
  pdfauthor={Lei Huang, Lingyou Pang, Chenglong Ye},
  pdftitle={Optimal All-Time Approximation and Width Separation in Fixed ReLU Recurrences}}
\title[All-Time Approximation and Width Separation]{Optimal All-Time Approximation and Width Separation\\in Fixed ReLU Recurrences}
\author[Huang, Pang and Ye]{%
  \Name{Lei Huang}\textsuperscript{*}\hfill
  {\normalfont\small\href{mailto:lllhuang@ucdavis.edu}{lllhuang@ucdavis.edu}}\\
  \addr Department of Statistics and Data Science, University of California, Davis
  \AND
  \Name{Lingyou Pang}\textsuperscript{*}\hfill
  {\normalfont\small\href{mailto:lpang7@jh.edu}{lpang7@jh.edu}}\\
  \addr Department of Applied Mathematics and Statistics, Johns Hopkins University
  \AND
  \Name{Chenglong Ye}\textsuperscript{\textdagger}\hfill
  {\normalfont\small\href{mailto:chenglong.ye@uky.edu}{chenglong.ye@uky.edu}}\\
  \addr Dr.\ Bing Zhang Department of Statistics, University of Kentucky\\[4pt]
  {\normalfont\small\textsuperscript{*}Equal contribution (co-first authors).\qquad
  \textsuperscript{\textdagger}Principal investigator.}%
}
\newcommand{\R}{\mathbb R}
\newcommand{\N}{\mathbb N}
\newcommand{\Z}{\mathbb Z}
\newcommand{\HH}{\mathcal H}
\newcommand{\FF}{\mathcal F}

\newcommand{\T}{\mathcal T}

\newcommand{\ff}{\mathrm{ff}}

\newcommand{\ho}{H\"older}
\newcommand{\clip}{\operatorname{clip}}
\newcommand{\dist}{\operatorname{dist}}
\newcommand{\trunc}{\operatorname{trunc}}

\newcommand{\head}[1]{\par\smallskip\noindent\textbf{#1}\enspace}

\newcommand{\eps}{\varepsilon}

\newcommand{\C}{\mathbb C}
\newcommand{\F}{\mathcal F}

\newcommand{\PP}{\mathcal P}
\newcommand{\Om}{\Omega}
\newcommand{\one}{\mathbf 1}

\newcommand{\mf}{m_{\mathrm{ff}}}

\newcommand{\Bqr}{B^s_{q,r}}
\newcommand{\dd}{\,\mathrm d}

\newcommand{\conv}{\operatorname{conv}}
\newcommand{\intr}{\operatorname{int}}
\newcommand{\rank}{\operatorname{rank}}

\newcommand{\Tref}[1]{Theorem~\ref{#1}}
\newcommand{\Lref}[1]{Lemma~\ref{#1}}
\newcommand{\Aref}[1]{Appendix~\ref{#1}}
\newcommand{\Sref}[1]{Section~\ref{#1}}
\newcommand{\para}[1]{\par\medskip\noindent\textbf{#1.}\enspace}
\newenvironment{namedproof}[1]{\par\noindent\textbf{#1.}\enspace}{\jmlrQED}
\BeforeBeginEnvironment{theorem}{\phantomsection}
\BeforeBeginEnvironment{lemma}{\phantomsection}
\BeforeBeginEnvironment{corollary}{\phantomsection}
\BeforeBeginEnvironment{proposition}{\phantomsection}
\BeforeBeginEnvironment{remark}{\phantomsection}
\begin{document}
\maketitle
\thispagestyle{plain}
\begin{abstract}
Given an input on the $d$-dimensional cube once, with no tolerance or time budget, one fixed recurrent ReLU layer with an affine readout can approximate a function at every integer step $t$, including intervening steps spent computing the next estimate. At sufficient fixed width, this recurrence attains the sharp smoothness-$s$ rate $(1+t)^{-s/d}$ uniformly on \ho\ balls and in $L^p$ on strictly embedded Sobolev and Besov balls; within each regime, a single initialization bias encodes the target. On strictly embedded $B^s_{q,\infty}$ balls with $q<\infty$, we identify the state growth required at the optimal rate, and we also construct individual targets that remain hard across all sufficiently large budgets. Under rowwise fixed-point rounding with $B$ fractional bits throughout, the sharp rate becomes $(1+\min\{t,B\})^{-s/d}$; for $0<s\le1$ on \ho\ balls, storing the program with $B$ fractional bits and using $b$ fractional bits elsewhere ($1\le b\le B$) gives the sharp rate $(1+\min\{t,B,2^{bd}\})^{-s/d}$. Each upper bound uses one fixed network at all times, whereas the rounded lower bounds hold at each prescribed time. Conversely, for $k$-dimensional outputs and first input coordinate $u$, any recurrence of width $k+1$ converges to $(u^2,\ldots,u^{k+1})$ at only countably many points on each input line parallel to the first axis, yielding width separations from untied networks for uniform and almost-everywhere convergence.
\end{abstract}

\section{Introduction}\label{main:intro}
A single-layer ReLU recurrence receives an input $x\in\Omega=[0,1]^d$ once---with no tolerance, time budget, or further input---and may be queried at any integer step $t\ge0$:
\begin{equation}\label{eq:model}
 z_0=\rho(Ux+a),\qquad z_{t+1}=\rho(Wz_t+b),\qquad y_t=Vz_t+c,
 \qquad \rho(v)_i=\max(v_i,0).
\end{equation}
Its state lies in $\R^m$ and output in $\R^k$; width, output dimension, and all six real arrays $\theta$ stay fixed across every $x$ and $t$. Unless a discrete format is specified, time counts exact-arithmetic layer applications, and an \emph{all-time} guarantee requires a valid estimate after every step, including intervening steps spent computing the next refinement.

Two questions govern this model. First, at sufficient fixed width, can one fixed trajectory match the worst-case order of networks choosing $\theta$ and a common integer stopping time anew per target and budget? In exact arithmetic, yes. With rounding, we prove lower bounds at prescribed times. Second, how small can width be? Here the convergence mode is decisive: width two suffices for uniform feedforward approximation on an interval, yet a width-two recurrent trajectory can converge to $x^2$ on at most countably many inputs---changing both weight sharing and the convergence requirement.

\head{Where time goes.}
On a $2^{-J}$ mesh of order $2^{dJ}$ sites, spending $J$ operations per site on addresses or coefficient precision would lose a logarithmic factor, while every intermediate step must still expose a valid readout. Three ideas eliminate this penalty: walking shared binary address prefixes, adapting precision by level and magnitude, and preserving exact zeros in approximate multiplication so errors never leak outside local supports. Together, they keep mean cost per site bounded at the finest dense level while the readout holds each component between updates. Complementing this exact-arithmetic rate, Theorem~\ref{thm:fixed} tracks per-step state precision; Corollary~\ref{cor:three} separates time, program-bit, and rounded-input limits for low-order \ho\ targets; Proposition~\ref{pr:state} identifies the required Besov state growth; and Corollary~\ref{cor:hard} builds a single target hard across all large budgets.

\head{Related work.}
Table~\ref{tab:related} (Appendix~\ref{app:compiler}) contrasts which parameters vary with budget across prior work. For fixed recurrences, \citet{hutter2025quantifierreversalapproximationparadigmrecurrent} introduced reversed approximation quantifiers and proved exponential convergence for univariate polynomials; \citet{AHB} established full-sequence convergence for continuous scalar functions on an interval. Their Table~3 gives $O(t^{-s}(\log t)^{1+s})$ for \ho\ smoothness $s$ and a bounded-weight lower bound, with an explicit width-$5320$ weight-controlled construction. For qualitative convergence alone we obtain width seven (separate biases) or eight (their shared-bias convention), comparing width alone; quantitative bounds below use more coordinates. Earlier, \citet{BCW} encoded continuous functions in a real number with a precision input, and \citet{Liang} studied programmability of multilayer looped networks.

Under a prescribed budget, \citet{ZLZ} obtain the low-order modulus rate; under local size bounds, \citet[Theorem~1 and Corollary~13]{Loops} give the sharp scalar \ho\ order $(JT)^{-\alpha/d}$ for $0<\alpha\le1$ over $T$ calls across $J$ modules (distinct from our stage index below). For a prescribed call sequence $\sigma$, their Appendix~C.5 gives the exact-arithmetic Lipschitz order $W(\sigma)^{-1/d}$, where the distinct-module sum $W$ adds the number of distinct modules visited up to and including each call. Even $J=1$ yields the low-order fixed-budget rate, as each call evaluates a whole module chosen for the budget. Cyclically connected layer groups with split signed outputs can simulate a fixed-depth module at cycle endpoints of \eqref{eq:model}, whereas here one layer is fixed per target and read after every step; see \citet[Section~5]{AHB} and \citet{TS} for related constructions.

For untied fixed-width layers of depth $L$, the sharp depth rate on strictly embedded spaces is $L^{-2s/d}$ \citep{JMLR:v24:23-0025}; \citet{Yang} and \citet{Nagler} give joint width--depth bounds, and we use related local polynomials and sparse integer codes. Weight sharing halves this exponent ($L^{-2s/d}$ versus $(1+t)^{-s/d}$): at fixed $d,k$, a shared layer's log pattern count with one fixed threshold at each of $N$ inputs is only $O_m(T+\log(N+1))$, agreeing with recurrent capacity bounds \citep{KS} and affine parameter tying \citep{Zhang}. Our time lower bound allows unrestricted real weights, whereas our upper bound uses only a constant number of program bits per step. Encoding may use arbitrary information about $f$, without guaranteeing computability, learnability, or perturbation stability.

\head{Beyond algebraic rates and roadmap.}
Stepping outside algebraic rates, Section~\ref{sec:analytic} treats real-valued analytic targets on the cube: local polynomial evaluation and multi-threshold converses give matching rates, and under a finite coordinate degree cap $D\ge2$ the two branches of $\Phi_D(t)$ meet at $1+t=(1+D)^{d+1}$, shifting stretched-exponential decay to exponential decay. Below, Section~\ref{main:rates} states our rate and width theorems; Section~\ref{main:upper} constructs the upper and state-growth bounds; Section~\ref{sec:lower} proves time, bit, and fixed-point limits; Section~\ref{sec:faces} gives the width-$(k+1)$ obstruction; and Section~\ref{sec:discussion} covers consequences---including latent dimensions one through three in \citet{Zhang}, a three-resource tradeoff, and empirical runs---and open problems.

\section{Rates and widths}\label{main:rates}
To formalize the two questions of Section~\ref{main:intro}, we evaluate vector error in the maximum norm and define both the step-$t$ error and the fixed-budget benchmark:
\[
 e_p(f,\theta,t)=\big\|\max_{i\le k}|f_i-y_{t,i}|\big\|_{L^p(\Omega)},\qquad
 E_m(T,\FF;p)=\sup_{f\in\FF}\inf_\theta\min_{0\le t\le T}e_p(f,\theta,t).
\]
Notice the quantifier structure of $E_m(T,\FF;p)$: both the network $\theta$ and one common integer stopping time $0\le t\le T$ (shared across all inputs and outputs) are chosen anew for each target and budget, minimizing \emph{after} measuring whole-domain error. Every target component lies in the stated scalar unit ball; constants may depend on $d,k$ and class parameters (and on fixed $m$ in lower bounds). Uniform loss uses the actual supremum. Let $\HH^s$ denote the $C^{a_0,\alpha}$ unit ball ($s=a_0+\alpha$, $a_0\in\N_0$, $0<\alpha\le1$) whose derivatives through order $a_0$ are bounded by one and whose top \ho\ seminorms are at most one in the maximum metric.

\head{Smoothness on the cube.}
Set $1/\infty=0$, with Euclidean length $|\cdot|$ in the seminorms below, weak derivatives on the open cube, and essential suprema for infinite indices. Integer Sobolev spaces ($n\ge0$) use $\|f\|_{W^{n,q}}=\sum_{|\nu|\le n}\|D^\nu f\|_q$; fractional spaces ($s=n+\beta$, $0<\beta<1$) add $|\nu|=n$ difference-quotient seminorms. Besov spaces ($K=\lfloor s\rfloor+1$) weight $\omega_K(f,h)_q$, the supremum over $|u|\le h$ of the $L^q$ norm of the $K$th forward difference on $\{x\in\Omega:x+Ku\in\Omega\}$. Appendix~\ref{app:spaces} records exact norms and proves local approximation estimates up to the boundary.

\begin{theorem}[All times]\label{thm:rate}
In each row below, $\forall f\in\FF\ \exists\theta_f\ \forall t\ge0$,
\[
 e_p(f,\theta_f,t)\le C(1+t)^{-s/d}.
 \qquad\text{For every fixed }m,\quad E_m(T,\FF;p)\ge c_m(1+T)^{-s/d}.
\]
\begin{center}
\begin{tabular}{lll}
\toprule
Class & Loss & Sufficient width\\
\midrule
$\HH^s,\ 0<s\le1$ & uniform & $d+k+41$\\
$\HH^s,\ s>1$ & uniform & $d+k+90$\\
$W^{s,q}$ or $B^s_{q,r}$, $\gamma=s-d(1/q-1/p)_+>0$ & $L^p$ & $d+5k+86$\\
\bottomrule
\end{tabular}
\end{center}
Here $1\le p,q,r\le\infty$ and $s>0$. Within each row only one initialization bias varies with the target and class parameters. All other coefficients are dyadic and fixed by $d,k$. For $\HH^s$, the states are bounded and $y_t\le y_{t+1}\le f$ componentwise. In the third row states grow at most polynomially, and are bounded for $s>d/q$. At $p=\infty$ use the continuous representative.
\end{theorem}
Unlike the benchmark $E_m(T,\FF;p)$, Theorem~\ref{thm:rate} fixes \emph{one} network $\theta_f$ per target across all $t\ge0$ and varies only a single scalar initialization bias \emph{within each row} of the table; the listed widths are sufficient rather than minimal. Row one follows from Theorem~\ref{th:C} (Appendix~\ref{app:cone}), rows two and three from Section~\ref{main:upper} (Appendix~\ref{app:walk}), and the converses from Section~\ref{sec:lower} (Appendix~\ref{app:hard}).

For arbitrary continuous targets without smoothness assumptions, the cone baseline gives a modulus-of-continuity rate at width $d+k+41$, while for $d+k<20$ an independent tent-map construction achieves qualitative uniform convergence with fewer coordinates:

\begin{theorem}[Continuous targets]\label{th:C}
For any $f\in C(\Omega,\R^k)$ put $M=\max(1,\|f\|_\infty)$, $h_t=(1+t)^{-1/d}$ and let $\omega_f$ be the maximum-norm modulus. Appendix~\ref{app:cone} gives monotone convergence from below at width $d+k+41$ with error at most $C_{d,k}(Mh_t+\omega_f(h_t))$. For qualitative uniform convergence an independent construction uses $3d+3k+1$ coordinates (Appendix~\ref{app:narrow}). For $d=k=1$ this is seven.
\end{theorem}
If one further enforces shared biases $a=b$, append a constant-one coordinate (initialized at one and maintained by bias one), reuse $a$ in both affine maps, and add feedback column $b-a$ on the existing rows; this yields scalar qualitative width eight and need not preserve the single-bias property.

Turning from sufficient widths to fundamental width limits, define four minimum-width quantities on $C(\Omega,\R^k)$: let $m_1,m_2,m_3$ be the least universal widths for uniform convergence along the \emph{full sequence} ($m_1$), along \emph{one common subsequence} across all inputs ($m_2$, with one fixed network per target in both cases), and at \emph{one step} with parameters chosen anew per tolerance ($m_3$); let $m_{\ff}$ be the maximum hidden width for uniform density by \emph{untied feedforward} ReLU networks with affine readout.

\begin{theorem}[Widths]\label{thm:width}
We have
\[
 m_{\ff}\le m_3\le m_2\le m_1\le\min(d+k+41,3d+3k+1),\quad
 m_2\ge k+1,\quad m_1\ge k+2.
\]
For $d=1$ or $k>2d$, $m_{\ff}\le k+1<m_1$. For almost-everywhere convergence or $\sum_t e_p^p<\infty$ with $1\le p<\infty$, one recurrence needs width at least $k+2$ for universality. A sequence of untied networks of width $\max(d,k,2)$ suffices for both criteria. The latter gaps are positive for $k\ge d-1$ and at least two for $k\ge\max(d,2)$.
\end{theorem}
\begin{figure}[t]
\centering
\begin{tikzpicture}[x=0.83cm,y=0.65cm,font=\small]
\draw[->,ink] (0,0)--(6.85,0) node[right] {$t$};
\draw[->,ink] (0,0)--(0,2.6) node[above] {error bound};
\draw[bay,very thick] (0,2.1)--(.9,2.1)--(.9,1.25)--(2.6,1.25)--(2.6,.68)--(5.9,.68)--(5.9,.35)--(6.54,.35);
\foreach \x/\h/\n in {.9/1.25/J,2.6/.68/{J+1},5.9/.35/{J+2}}{
\draw[gray,densely dotted] (\x,0)--(\x,\h);
\node[below] at (\x,0) {$T_{\n}$};}
\node[align=left,anchor=west] at (7.6,2.15) {Sufficient fixed width};
\node[anchor=west,bay] at (7.6,1.48) {same rate at all times and fixed budgets};
\node[anchor=west] at (7.6,.5) {Width $k+1$};
\node[anchor=west,ochre] at (7.6,-.17) {convergence to the curve fails a.e.};
\end{tikzpicture}
\caption{Error bound versus step (left), dropping after each full stage while components hold published values; width regimes (right), where small-width boundary returns obstruct even qualitative convergence.}\label{fig:time}
\end{figure}
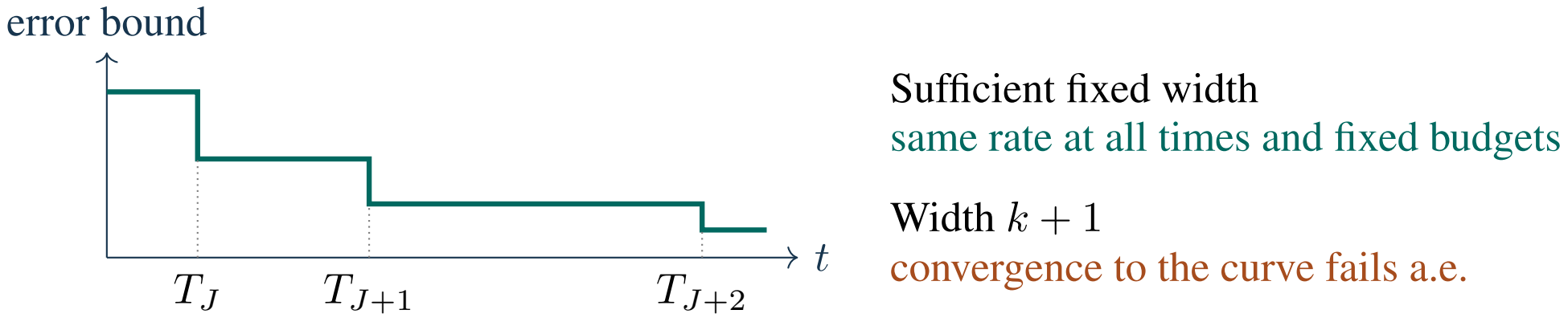

Figure~\ref{fig:time} contrasts these two regimes: stepwise all-time decay at sufficient width versus almost-everywhere failure at width $k+1$. We next develop the upper-bound machinery for rows two and three of Theorem~\ref{thm:rate} (Appendix~\ref{app:cone} treats row one's lower-cone envelope).

\section{Paying once for each significant coefficient}\label{main:upper}
For rows two and three of Theorem~\ref{thm:rate}, stage $J\ge1$ reaches error $O(2^{-sJ})$ in $O(2^{dJ})$ steps, updating outputs one component at a time while held components keep earlier estimates valid (Figure~\ref{fig:time}). Three pieces avoid any logarithmic overhead: a single-layer register machine, a local multiscale expansion with zero-preserving multiplication, and a prefix-tree walk with level-adapted quantization.

\head{Programming one layer.}
Appendix~\ref{app:compiler} implements a rotating register array, buffered readout, and decoder with fixed dyadic rows driven by an $x$-independent digit stream $\sigma_t$ (one elementary operation per active digit). One initialization bias stores $\sum_{t\ge0}2\sigma_t D^{-t-1}$ (up to fixed scale, for a power-of-two decoder base $D$ distinct from Section~\ref{sec:analytic}'s degree cap and Appendix~\ref{app:execution}'s delay ratio), unpacked step-by-step via adjacent ReLU threshold differences. Alignment, addition, subtraction, halving, positive part, minimum, and maximum each cost $O_{d,k}(1)$ steps. Output rows update one component---by running maximum for \ho\ targets or signed overwrite for $L^p$ classes---while holding all other components fixed; the signed-overwrite version also doubles the permitted logical range on demand without altering the visible readout.

\head{Local expansion.}
Set $K=\lfloor s\rfloor+1$ and let $R$ be the least power of two at least $\max(1,K-1)$ (at integral $s$, $R\ge s$ also reproduces Besov-difference polynomials). On side-$h=2^{-\ell}$ cubes, construct continuous tensor polynomials of coordinate degree $\le R$ on shared equispaced nodes: interpolate \ho\ targets ($q=p=\infty$) directly, and for $L^q$ classes assign each node one incident cell's best local polynomial. With $I_{-1}=0$ and normalization \eqref{eq:basis} (Appendix~\ref{sec:basis}),
\[
 D_\ell=I_\ell f-I_{\ell-1}f=\sum_i c_{\ell i}\psi_{\ell i},
 \qquad \|c_\ell\|_{\ell^q}\lesssim 2^{(d/q-s)\ell},\qquad
 \|f-I_\ell f\|_p\lesssim 2^{-\gamma\ell}.
\]
Each basis function $\psi_{\ell i}$ multiplies $dR$ clipped affine factors of modulus at most one and has support volume $\le(2h)^d$; crucially, at most $K_0=(R+1)^d$ functions are nonzero at any point (proved up to the boundary in Appendix~\ref{app:spaces}). To preserve that pointwise $K_0$ bound when evaluating products approximately---so tiny multiplication errors never leak across the order-$2^{d\ell}$ inactive basis functions at level $\ell$---we need a scale-$A$ multiplication primitive that keeps exact zeros exact:

\begin{lemma}[Multiplication at scale $A$]\label{lm:mult}
For $A>0$, $|u|,|v|\le A$ and $b'\in\N_0$, $O(1+b')$ operations produce $M=M_{A,b'}(u,v)$ with $|M|\le A$, $|M-uv/A|\le A4^{-b'-1}$ and $M=0$ if $uv=0$.
\end{lemma}
Appendix~\ref{app:walk} proves this via moving-scale dyadic tent subtractions \eqref{eq:square} refining piecewise-linear squaring (following \citet{Yarotsky}) and polarizing halved sums and differences; matching arguments force $M=0$ whenever either operand vanishes (iteration depth $b'$ is distinct from bias $b$ in \eqref{eq:model} and short precision $b$ in Section~\ref{sec:lower}).

\head{One level.}
To avoid paying full address length per site, fix a power-of-two quantization step $H_\ell$ and quantize toward zero via $n_i=\trunc(c_{\ell i}/H_\ell)$. A stackless depth-first walk on the binary address prefix tree $\T_\ell$ of nonzero integers reads one bit per axis per edge and restores the shifted inputs exactly within bounded range (Appendix~\ref{app:walk}). At each leaf, choosing the least $b'$ with $4^{b'}\ge dR|n_i|$ bounds normalized product error by $1/(4|n_i|)$, while zero preservation forces each computed term $w_i$ to vanish wherever $\psi_{\ell i}=0$ and obey
\[
 |w_i|\le |c_{\ell i}|,\qquad |w_i-c_{\ell i}\psi_{\ell i}|\le\tfrac54\min(H_\ell,|c_{\ell i}|).
\]
Working under one common level scale avoids repeated shifts, bounding elementary operations (with tree size counting vertices) by a constant times
\begin{equation}\label{eq:cost}
 1+\ell+|\log_2 H_\ell|+|\T_\ell|+\sum_{n_i\ne0}(1+\log_2|n_i|).
\end{equation}

\head{Dense levels.}
At stage $J$, set $N=2^{dJ},\ E=2^{-sJ},\ L=\lceil sJ/\gamma\rceil$. On dense levels $\ell\le J$, round $E2^{-(J-\ell)}$ down to a power of two (including a fixed factor $\eps_0$ before rounding for high-order \ho\ targets, so $(5/4)K_0\sum_{\ell\le J}H_\ell\le E/2$ for sufficiently small $\eps_0$). By the $\ell^q$ coefficient bound, mean absolute coefficients are $O(2^{-s\ell})$, so concavity of $\log(1+x)$ bounds mean bit cost at level $\ell$ by $O(1+J-\ell)$; full trees therefore cost $O(\sum_{\ell\le J}2^{d\ell}(1+J-\ell))=O(N)$, spending only bounded mean effort per address at the finest dense level.

\begin{figure}[t]
\centering
\begin{tikzpicture}[x=.81cm,y=.62cm,font=\small]
\foreach \x/\t in {0/{dense, $\ell\le J$},8/{sparse, $\ell>J$}}{
\node[ink] at (\x+2.8,3.85) {\t};
\foreach \a in {1,2,3}{
\pgfmathtruncatemacro{\nn}{2^\a-1}
\foreach \i in {0,...,\nn}{
\draw[black!22] ({\x+5.6*(floor(\i/2)+.5)/2^(\a-1)},4-\a)--({\x+5.6*(\i+.5)/2^\a},3-\a);
}}}
\foreach \x/\i in {0/0,0/1,0/2,0/3,0/4,0/5,0/6,0/7,8/0,8/1,8/6}{
\draw[bay,thick] (\x+2.8,3)--({\x+1.4+2.8*floor(\i/4)},2)--({\x+.7+1.4*floor(\i/2)},1)--({\x+.35+.7*\i},0);
\fill[ochre] ({\x+.35+.7*\i},0) circle (2pt);}
\end{tikzpicture}
\caption{One-dimensional address subtrees below the leading zero bit (right-endpoint branch omitted). Each highlighted edge is traversed twice (down and back), even when shared by many retained sites (dots); sparse fine levels visit only paths to significant coefficients.}\label{fig:prefix}
\end{figure}
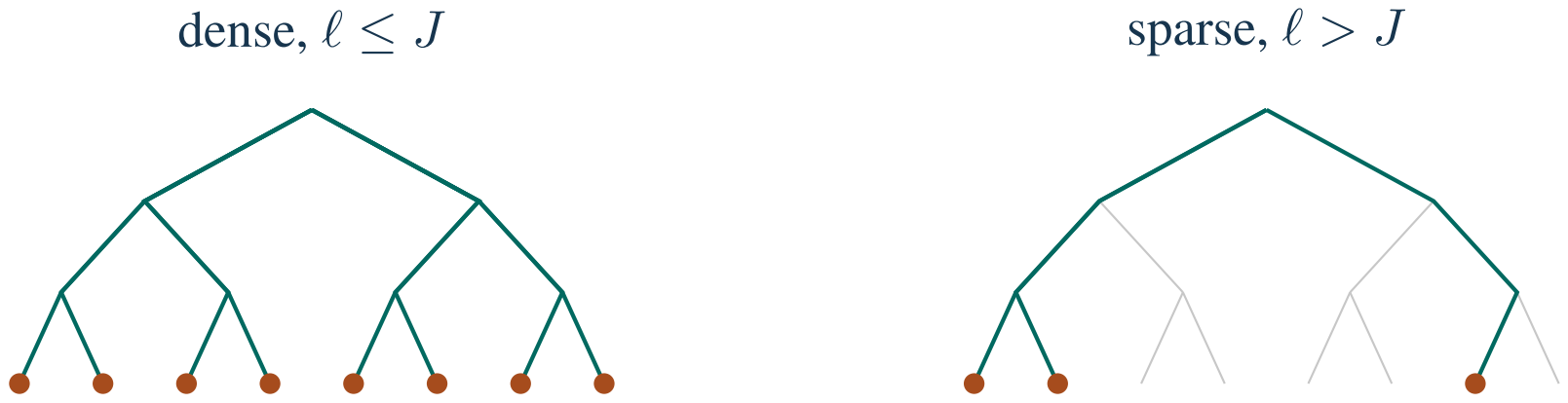

\head{Sparse levels.}
When $p>q$, truncating at $J$ leaves too large an $L^p$ tail, yet visiting every site down to $L$ would exceed $O(N)$ steps. On fine levels $\ell=J+j\le L$ ($j>0$), we therefore walk only significant prefixes (Figure~\ref{fig:prefix}), rounding $E2^{\lambda j}$ down as before with slope
\[
 d/q-s<\lambda<sq/(p-q)
\]
(upper endpoint zero for $p=\infty$; nonempty precisely under strict embedding $\gamma>0$). The lower endpoint governs work: retained counts $M_\ell$ and bit costs obey
\[
 M_\ell\le\sum_i |n_i|^q\lesssim N2^{-\eta j},\qquad \eta=q(s+\lambda)-d>0.
\]
For $M_\ell>0$, summing $\min(2^{da},M_\ell)$ over depths $a$ bounds tree size by $C M_\ell(1+\log(V_\ell/M_\ell))$ with $V_\ell=(R2^\ell+1)^d$ (within a factor $2^d$ of full addresses), giving $O(N(1+j)2^{-\eta j})$ by monotonicity up to $V_\ell$. The upper endpoint governs error: for $p<\infty$,
\[
 \Big\|D_\ell-\sum_iw_i\Big\|_p^p
 \lesssim h^d H_\ell^{p-q}\sum_i|c_{\ell i}|^q
 \lesssim E^p2^{-[sq-\lambda(p-q)]j}.
\]
For $p=\infty$ use $O(E2^{\lambda j})$, summable after taking norms. Combined with the $O(E)$ tail past $L$ and the $O((1+J)^2)=O(N)$ leading terms in \eqref{eq:cost}, each stage runs in $O(N)$ steps (Appendix~\ref{app:walk}).

\head{Publication.}
High-order \ho\ networks start at $Y_0=0$ ($y_0=-\one$, initial error at most two), subtract the stage error allowance, and publish by running maximum. Sobolev and Besov networks start at $y_0=0$ and install signed replacements: mid-stage, each coordinate holds an old or new estimate, so the sum of both full-vector errors bounds transitional error. Padding stages to $C_0 2^{dJ}$ steps gives the all-time rate (Appendix~\ref{app:walk}). When $s\le d/q$, $B^s_{q,\infty}$ targets can be unbounded; how large must the state grow at this rate?

\begin{proposition}[State growth]\label{pr:state}
For $B^s_{q,\infty}$ under strict embedding and $q<\infty$, set $\delta=s-d(1/q-1/p)>0$ and $a_*=d/q-s$. The rate in Theorem~\ref{thm:rate} is achievable with $1+\sup_x\|z_t(x)\|_\infty=O(G(t))$, where
\[
 G(t)=
 \begin{cases}
 1&s>d/q,\\
 \log(2+t)&s=d/q,\\
 (1+t)^{s a_*/(d\delta)}&s<d/q.
 \end{cases}
\]
For each such ball one target forces $1+\sup_x\|z_t(x)\|_\infty\gtrsim_\theta G(t)$ at all large times for every fixed network attaining the rate.
\end{proposition}
\head{Why the exponent changes.}
Note that the signed exponent $\delta=s-d(1/q-1/p)$ matches the strict-embedding margin $\gamma$ when $p\ge q$ (where summing level suprema through $L$ already achieves $O(G(t))$), but exceeds it when $p<q$ and $a_*>0$: then $\gamma=s$ and $L=J$, while $\delta>s$. To prevent state overshoot, we clip coefficients offline from $L_*=\lceil sJ/\delta\rceil$ (at most the cutoff $J$) onward: by the coefficient estimate, a cap $M$ at level $\ell$ adds at most $C2^{-sq\ell}M^{p-q}$ to $p$th-power error, so starting at $M=2^{a_*L_*}$ with slow geometric decay keeps errors summable while holding the state within range $O(2^{a_*L_*})$.

For necessity, set $M=1+\|y_t\|_\infty$. When $a_*>0$, the radial singularity $c|x-x_0|^{-a_*}$ (Euclidean distance from interior $x_0$, arbitrary at $x_0$) exceeds $2M$ on a punctured ball of radius $c'M^{-1/a_*}$, forcing $e_p\gtrsim M^{-\delta/a_*}$; at $a_*=0$, the logarithmic target forces $e_p\gtrsim\exp(-CM)$. The fixed affine readout transfers both lower bounds directly to the hidden state (Appendix~\ref{app:state}).

\section{What one step and one bit can buy}\label{sec:lower}
Having built fixed-width recurrences achieving Theorem~\ref{thm:rate} and pinned down their state growth, we now establish matching lower bounds across three escalating regimes: real weights, finite exact-arithmetic codebooks, and per-step fixed-point rounding. All three bound how many threshold-comparison patterns a fixed-width recurrence can realize on $N$ inputs, starting with real weights.
\begin{lemma}[A sign count]\label{lem:sign}
Fix \(m,d,k\), \(N\ge1\) input points and at most \(Q\ge1\) fixed
thresholds at each point. Compare the first output coordinate to these
thresholds, using the same \(t\le T\) at all points. Let \(\Pi\)
be the number of binary comparison vectors realizable by varying all
real coefficients and \(t\). Then
\begin{equation}\label{eq:sign}
       \log_2\Pi\le C_{d,k,m}
             \big(1+T+\log_2(N+1)+\log_2(Q+1)\big).
\end{equation}
\end{lemma}
Because the same fixed list of real parameters (determined by $d,k,m$) is reused at every step, enumerating per-input activation masks across $t+1$ layers turns every preactivation and threshold comparison into a polynomial of degree at most $t+2$; counting sign tables across the $T+1$ common readout times keeps $\log_2\Pi$ linear in $T$ and yields \eqref{eq:sign} (Appendix~\ref{app:packing}).

\head{Sharp capacity at fixed width.}
At a prescribed time $T$ with real weights, setting $Q=1$ and $\Pi=2^N$ in \eqref{eq:sign} gives pseudo-dimension $O_m(1+T)$ for the first readout. At sufficiently large fixed width this bound is sharp: in the $s=1$ bump family below with $n=\lfloor c(1+T)^{1/d}\rfloor$ ($c$ small), Theorem~\ref{thm:rate} achieves error below the bump height at time $T$, so one point per plateau realizes every zero-threshold labeling. Because initialization bias absorbs input translations, the real-weight rate converse also follows from \citet[Lemma~5.7]{Zhang}, the Sauer bound over $T+1$ common times, and \citet[Theorem~22]{JMLR:v24:23-0025}.

\head{From comparisons to error.}
For Theorem~\ref{thm:rate}'s worst-case real-weight converse, place a smooth bump of height $a n^{-s}$ with an independent sign in each of $N=n^d$ cells; a small fixed $a$ puts every labeling in the ball. To avoid inferring pointwise signs from an $L^p$ bound, fix each successfully approximated labeling's network and common time \emph{before} drawing one uniform point per plateau: small $L^p$ error relative to height then gives at most $N/16$ expected sign errors. By Markov's inequality and averaging, some common sample puts at least half the successful labelings within Hamming distance $N/8$ of realizable patterns, each ball covering at most $2^{h_2(1/8)N}$ strings ($h_2(1/8)<1$). Taking $N$ a large enough multiple of $1+T$ contradicts \eqref{eq:sign}; Appendix~\ref{app:hard} supplies the details and conditions on all but one level of a random bump series to build a single target hard across all large budgets:

\begin{corollary}[One target at every large budget]\label{cor:hard}
For nonintegral $s$ in $\HH^s$, and for every $s>0$ in $B^s_{q,\infty}$ under strict embedding, there is a single $f$ in the ball such that for every fixed width $m$ and all sufficiently large $T$,
\[
  \inf_\theta\min_{0\le t\le T} e_p(f,\theta,t)\ge c_m(1+T)^{-s/d}.
\]
For each fixed $\eps>0$ and each remaining case of Theorem~\ref{thm:rate}, one can choose $f$ with the additional lower-bound factor $(\log(2+T))^{-1-\eps}$. Whether this loss is necessary is open.
\end{corollary}
This split cuts \emph{within} the rows of Theorem~\ref{thm:rate} (integral \ho\ orders, all Sobolev balls, and $r<\infty$ Besov balls carry the log factor). While real-weight converses permit arbitrary parameters, our upper bounds unpack only constantly many bits per step; finite exact-arithmetic codebooks next isolate time versus description length:

\begin{proposition}[Time and description length]\label{pr:bits}
Fix a row of Theorem~\ref{thm:rate} and a sufficient width. For $B\in\N_0$ there is a set $\mathcal C_B$ of at most $2^B$ parameter choices such that
\[
  \forall f\in\FF\quad\exists\theta\in\mathcal C_B\quad\forall t\ge0,\qquad
  e_p(f,\theta,t)\le C(1+\min\{t,B\})^{-s/d}.
\]
At each prescribed $t$, every codebook of this size at any fixed width satisfies
\[
 \sup_{f\in\FF}\min_{\theta\in\mathcal C_B} e_p(f,\theta,t)\ge c_m(1+\min\{t,B\})^{-s/d}.
\]
\end{proposition}
Keeping the first $\lfloor B/\log_2 D\rfloor$ program digits and appending zeros matches earlier actions (Remark~\ref{rem:prefix}, Appendix~\ref{app:workspace}), and two trailing idles let any pending update finish identically and persist across mid-stage cuts; the converse combines Theorem~\ref{thm:rate} with bump packing at $\Pi\le2^B$ (Appendix~\ref{app:hard}). With $P$ parameter slots of $b$ bits each, $B=Pb$ suffices to count all choices. Even under arbitrary decoding, attaining the sharp fixed-width worst-case rate at $T$ needs $\Omega(T)$ bits (a target-dependent stop by $T$ adds at most $\log_2(T+1)$ bits). Yet codebooks assume exact arithmetic during execution and leave open what per-step state precision is required.

\subsection{Rounding the state at every step}
Let $Q_r(v)=2^{-r}\lfloor2^r v\rfloor$. All coefficients lie on assigned dyadic grids within a fixed bound $M_0$, and inputs round down once. Every row (initialization, update, and readout) accumulates exactly, applies its prescribed activation, clips to $[0,R_B]$ (states) or $[-R_B,R_B]$ (outputs), and rounds down to its destination grid. Positive integer $R_B$ and precisions are fixed before target selection; time counts layers, not bit operations.

The \emph{uniform format} gives every scalar $B$ fractional bits. The \emph{mixed format} gives $B$ fractional bits to one state coordinate and its initialization bias, and $b$ fractional bits ($1\le b\le B$, distinct from the bias vector in \eqref{eq:model}) to every other scalar, including inputs, readout, and all of $W$.

\head{How many short bits are needed?}
In the mixed format, all inputs $(u,0,\ldots,0)$ with $0\le u<2^{-b}$ round down to zero, so the target $x_1^{\min(s,1)}$ forces uniform error at least $2^{-1-b\min(s,1)}$. Attaining the \ho\ rate at $t=B$ therefore requires
\[
 b\ge \frac{s}{d\min(s,1)}\log_2(1+B)-O(1).
\]
Theorem~\ref{thm:fixed} shows that this logarithmic precision already suffices: the single long coordinate stores the program while all short coordinates retain only execution precision.

\begin{theorem}[Fixed-point computation]\label{thm:fixed}
At each width in Theorem~\ref{thm:rate}, the corresponding ball admits a uniform-format network chosen once per $f,B$ with
\begin{equation}\label{eq:rounded}
 e_p(f,\theta_{f,B},t)\le C(1+\min\{t,B\})^{-s/d}\qquad(t\ge0).
\end{equation}
A polynomial range $R_B$ suffices, and a constant range suffices for $\HH^s$ or $s>d/q$.
For $\HH^s$ the mixed format also achieves \eqref{eq:rounded} at constant range with monotone approximation from below whenever $C_*\log_2(2+B)\le b\le B$ and $B$ is sufficiently large.

For every row, in either format, at any fixed width $m$ and each prescribed time $T$,
\[
 \sup_{f\in\FF}\inf_{\theta} e_p(f,\theta,T)
 \ge c_m(1+\min\{T,B\})^{-s/d}.
\]
All legal parameters may depend on $f,T$ in the infimum. The mixed lower bound allows $1\le b\le B$ and arbitrary self-weights on the bounded $b$-bit grid. On $\HH^s$ both bounds hold for all $1\le p\le\infty$.
\end{theorem}
Here too, each upper bound fixes one network $\theta_{f,B}$ for all $t\ge0$, while the converse holds at each prescribed time $T$.

\head{How the program is read.}
At fixed scale, each threshold pair returns one on a hit and zero otherwise even after both short rows round separately, keeping the long update exact; at variable scale, the difference is $\Lambda\one_{\{\sigma_t\ge l\}}$. For high-order \ho\ targets, stage-$J$ products need only $O(J+1)$ extra fractional places, reserved beforehand by halving and doubling input slots (Appendix~\ref{app:precision}).

\head{A time bound for a rounded recurrence.}
Counting descriptions gives the storage bound $(1+B)^{-s/d}$, whereas the time bound $(1+T)^{-s/d}$ must handle rounding discontinuities that break Lemma~\ref{lem:sign}. For large $b$ relative to $T$, a parameter net controls outputs through $T$ since each rounding costs at most $2^{-b}$. For $b=O(T+1)$ with arbitrary $B$, fix an input and all short parameters so only the long initialization bias varies. At step $j$, partition its ordered grid into $K_j$ intervals where the short state is constant and the long coordinate is monotone, with summed long oscillation $V_j$. On an interval of oscillation $v$, each next short row is monotone and changes at most $1+2^b M_0v$ times; splitting at those changes and long clipping endpoints preserves monotonicity and bounds summed child oscillations by the parent oscillation, at most $M_0v+2^{-B}$. Consequently,
\[
 K_{j+1}\le C_m(K_j+2^bV_j),\qquad V_{j+1}\le M_0 V_j+2^{-B}K_j.
\]
Since $b\le B$, $K_j+2^bV_j$ grows by at most a constant factor per step even for a negative self-weight, giving $K_T\le C^{T+1}2^b$. Cuts across $N$ inputs share one bias grid and add; counting short parameters yields a log sign count of order at most $T+1+\log(N+1)$, so plateau sampling applies for every $p$ (Appendix~\ref{app:rounded-lower}).

\section{A countable convergence set}\label{sec:faces}
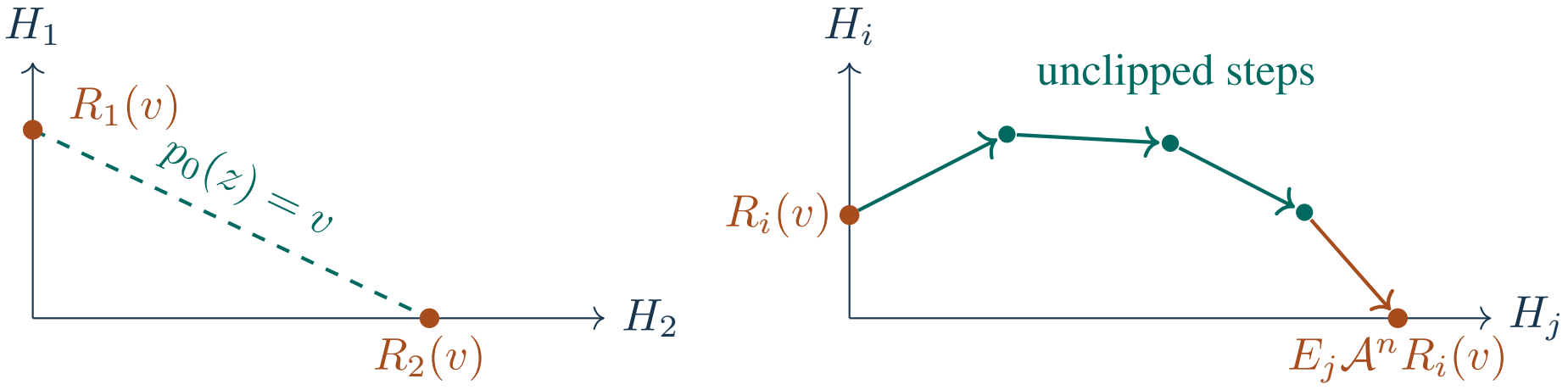
\begin{figure}[t]
\centering
\begin{tikzpicture}[x=.91cm,y=.70cm,font=\small]
\draw[->,ink] (0,0)--(4.9,0) node[right] {$H_2$};
\draw[->,ink] (0,0)--(0,2.85) node[above] {$H_1$};
\draw[dashed,bay,thick] (0,2.1)--(3.4,0) node[midway,above,sloped] {$p_0(z)=v$};
\fill[ochre] (0,2.1) circle (2.2pt) node[right,xshift=4pt,yshift=5pt] {$R_1(v)$};
\fill[ochre] (3.4,0) circle (2.2pt) node[below] {$R_2(v)$};
\begin{scope}[shift={(7,0)}]
\tikzset{jump/.style={thick,->,shorten >=2.4pt,shorten <=2.2pt}}
\draw[->,ink] (0,0)--(5.5,0) node[right] {$H_j$};
\draw[->,ink] (0,0)--(0,2.85) node[above] {$H_i$};
\draw[bay,jump] (0,1.15)--(1.35,2.05);
\draw[bay,jump] (1.35,2.05)--(2.75,1.95);
\draw[bay,jump] (2.75,1.95)--(3.9,1.18);
\draw[ochre,jump] (3.9,1.18)--(4.7,0);
\foreach \x/\y in {1.35/2.05,2.75/1.95,3.9/1.18}{\fill[bay] (\x,\y) circle (1.9pt);}
\fill[ochre] (0,1.15) circle (2.2pt) node[left] {$R_i(v)$};
\fill[ochre] (4.7,0) circle (2.2pt) node[below] {$E_j\mathcal A^n R_i(v)$};
\node[bay] at (2.8,2.72) {unclipped steps};
\end{scope}
\end{tikzpicture}
\caption{Left: on faces with invertible restricted readout, $p_0(z)=v$ fixes $R_1(v)$ and $R_2(v)$. Right (schematic): unclipped affine steps from $R_i(v)$ end clipped at $E_j\mathcal A^n R_i(v)$ on $H_j$.}\label{fig:faces}
\end{figure}

Sections~\ref{main:upper} and~\ref{sec:lower} settle our first question at sufficient fixed width; turning to our second question---how small can width be?---we establish the width-$(k+1)$ obstruction behind Theorem~\ref{thm:width}. Write $\mathcal A(z)=Wz+b$, $p_0(z)=Vz+c$, and coordinate faces $H_i=\{z:z_i=0\}$. At width $k$, an invertible readout $p_0$ fixes the state from the output alone; at width $k+1$, a full-rank readout leaves a one-dimensional kernel $\ker V=\R w$ ($w\ne0$), so hitting a single nonsingular face $H_i$ supplies the missing equation $z_i=0$ and uniquely fixes $z$ from $p_0(z)$. As Figure~\ref{fig:faces} illustrates, this controls arbitrarily long positive-orthant excursions \emph{without} assuming bounded states.

\begin{proposition}\label{prop:all}
Fix a width-$(k+1)$ network and $x'\in[0,1]^{d-1}$. With $f(u)=(u^2,\ldots,u^{k+1})$, the set $S=\{u\in[0,1]:y_t(u,x')\to f(u)\}$ is at most countable.
\end{proposition}

\head{Geometric proof overview.}
Appendix~\ref{app:width} gives the full proof of Proposition~\ref{prop:all}; we outline its three stages. Since any nontrivial affine relation on $f(u)=(u^2,\ldots,u^{k+1})$ defines a nonzero polynomial, every proper affine subspace has finite preimage under $f$. Thus $\rank V<k$ finishes immediately; otherwise $\ker V=\R w$ ($w\ne0$), and countably many exclusions exhaust $S$:
\begin{enumerate}[label=(\roman*),leftmargin=*,nosep]
\item \emph{Clean boundary visits.} Finite-time outputs are piecewise affine (matching $f$ finitely often), and eventually strictly positive trajectories stay affine on each piece of $z_t(u,x')$, so any affine limit's first coordinate meets $u^2$ at most twice. Discarding these hits plus the closed subspaces $p_0(H_i\cap H_j)$ ($i\ne j$) and singular $p_0(H_i)$ forces every late visit onto one nonsingular face $H_i$, fixing state $R_i(v)$ from output $v$ via the inverse $R_i$ of $p_0|_{H_i}$ (Figure~\ref{fig:faces}, left).

\item \emph{No unbounded excursions.} Between visits, states evolve unclipped under $\mathcal A$ (Figure~\ref{fig:faces}, right). For gaps $n_l\ge3$ tending to infinity from $i$ to $j$, let $v_l\to y=f(u)$ be the initial outputs. Continuity at offsets one and two forces $p_0\mathcal A R_i$ and $p_0\mathcal A^2 R_i$ to fix $y$ and hence be identities by our exclusions. Thus $\mathcal A R_i(v)-R_i(v)=w\beta_i(v)$ ($\beta_i\not\equiv0$, else $R_i(v_l)$ stays on $H_i$); subtracting gives $VWw=0$, so $Ww=\lambda w$ (distinct from Section~\ref{main:upper}'s slope). Induction gives ($0^0=1$):
\begin{equation}\label{eq:excursion}
 \mathcal A^a R_i(v)=R_i(v)+w\beta_i(v)S_a,\qquad S_a=\sum_{b'=0}^{a-1}\lambda^{b'} .
\end{equation}
The affine forms $\ell_a(v)=(\mathcal A^a R_i(v))_j$ have finitely many limiting coefficient directions $q_*$. For each fixed $a\ge1$, interior positivity gives $\ell_a(y)\ge0$ in the limit. Thus $\ell_{n_l}(y)\ge0$ while $\ell_{n_l}(v_l)\le0$ at exit. After normalization, a subsequential limit places $y$ on an excluded hyperplane $\{v:q_*\cdot(v,1)=0\}$.

\item \emph{No bounded-gap returns.} With bounded gaps, finitely many return maps $p_0 E_j\mathcal A^n R_i$ occur ($E_j$ zeros only coordinate $j$). Each infinitely recurring type fixes $y$ and must be the identity, freezing visit outputs at $y$ in finite time---a forbidden hit.
\end{enumerate}

\head{From Proposition~\ref{prop:all} to Theorem~\ref{thm:width}.}
By Proposition~\ref{prop:all}, the convergence set for $f(x_1)$ is countable on each line parallel to the first axis, Borel by the countable limit criterion, hence measure zero by Fubini. For $1\le p<\infty$, Tonelli shows $\sum_t e_p^p<\infty$ implies a.e.\ convergence, so zero padding rules out both at widths $\le k+1$. Because the readout undoes scaling into smoothness balls, this obstructs an all-time $L^p$ rate when $sp>d$, \emph{without settling $L^p$ convergence alone}. In contrast, untied width-$\max(d,k,2)$ networks achieve both $L^p$ properties \citep[Theorem~1]{KMP}, and hidden width $k+1$ suffices uniformly for $d=1$ or $k>2d$ \citep{HS,hwang2023minimumwidthdeepnarrow}. Appendix~\ref{app:width} completes Theorem~\ref{thm:width}'s proof (including $m_2\ge k+1$, Proposition~\ref{prop:seq}), and Appendix~\ref{app:ff} gives a direct width-$(k+1)$ construction.

\section{How a degree cap changes the rate}\label{sec:analytic}
Returning to sufficient fixed width and stepping outside the algebraic smoothness rates of Sections~\ref{main:rates}--\ref{sec:lower}, we next consider real-valued analytic targets on $K_{\mathrm{re}}=[-1,1]^d$ and ask how a coordinate degree cap reshapes all-time decay. Let $\mathcal O_{\tau,D}$ comprise maps holomorphic and componentwise bounded by one on $\Om_\tau=\{z\in\C^d:\dist_\infty(z,K_{\mathrm{re}})<\tau\}$, real on $K_{\mathrm{re}}$; finite cap $D$ (distinct from decoder base and delay ratio) restricts to polynomials of coordinate degree at most $D$. Set
\[
 \Phi_D(t)=\max\{(1+t)^{1/(d+1)},(1+t)/(1+D)^d\},
\]
zeroing the second term at infinity, with errors and fixed-budget benchmarks defined as before on $K_{\mathrm{re}}$.

\begin{theorem}[Uniform degree transition]\label{th:analytic}
For $\tau>0$ and $D\in\{2,3,\ldots\}\cup\{\infty\}$, every $f\in\mathcal O_{\tau,D}$ admits a width-$(3d+k+90)$ network satisfying
\[
 e_\infty(f,\theta_f,t)\le C\exp(-c\Phi_D(t))\quad(t\ge0),\qquad
 E_m(T,\mathcal O_{\tau,D};\infty)\ge c_m\exp(-C_m\Phi_D(T))
\]
where the second bound holds at every fixed width. Constants are independent of $D,t,T$. Both conclusions extend to a fixed open Bernstein polyellipse for functions holomorphic there, continuous on its closure, real on the cube, with the same coordinate cap $D$ and a fixed componentwise modulus bound $M>0$.
\end{theorem}
Local Taylor accuracy $\exp(-c n)$ needs order $(1+\min(n,D))^d$ coefficients evaluated in $O(n)$ steps each (via recursive Horner evaluation and zero-preserving multiplication on tensor hats). For $D=\infty$, both count and precision grow with $n$, giving stretched-exponential decay $\exp(-c(1+t)^{1/(d+1)})$; for finite $D\ge2$, once $\Phi_D$'s branches meet at $1+t=(1+D)^{d+1}$, degree saturates and decay turns exponential, $\exp(-c(1+t)/(1+D)^d)$. The fixed-budget converse counts multiple thresholds per tensor interpolation node via Lemma~\ref{lem:sign} (supplemented by a quadratic piecewise-affine obstruction when the node count is small); Appendix~\ref{app:analytic} proves both bounds, transfers them to a Bernstein polyellipse by compactness and readout rescaling, and compares univariate Chebyshev approximation \citep{hutter2025quantifierreversalapproximationparadigmrecurrent,AHB}.

\section{Consequences and open questions}\label{sec:discussion}
\head{One free coefficient.}
Because Theorem~\ref{thm:rate} varies only one initialization bias within each row, unrolling it at width $m=d+42$ to $t=\lfloor c_dP\rfloor$ extends \citet[Theorem~3.1 and Corollary~3.2]{Zhang}---whose scalar $0<s\le1$ upper bounds assume $P\ge P_d^\star$ and $\min(M,P)\ge4$---to latent dimensions $M\in\{1,2,3\}$ (distinct from Theorems~\ref{th:C} and~\ref{th:analytic}). All dense slots total $m(d+1)+tm(m+1)+m+1\le P$ for small $c_d$ and large $P$; each slot is affine in one initialization bias, so the generator ignores the other $M-1$ coordinates. Encoding $d^{-s/2}f$ and rescaling the readout covers Zhang's Euclidean \ho\ ball via $\|x-y\|_2^s\le d^{s/2}\|x-y\|_\infty^s$, matched by Zhang's Theorem~3.3 lower bound of order $P^{-s/d}$.

\head{Time and two precisions.}
In \Tref{thm:fixed}'s mixed format, for $1\le b\le B$, $0<s\le1$, $1\le p\le\infty$, fixed $m\ge d+k+41$, and large enough constant coefficient and range bounds,
\[
 \sup_{f\in\HH^s}\inf_\theta e_p(f,\theta,T)
 \asymp (1+\min\{T,B,2^{bd}\})^{-s/d}.
\]
Ending the scan at the input mesh lets one network per $f,B,b$ achieve the upper bound for all $T$ monotonically from below; the converse holds at each prescribed $T$, since $\dist(x_1,2^{-b}\Z)^s$ varies by order $2^{-bs}$ inside each constant-output cell. Appendix~\ref{app:execution} proves this (Corollary~\ref{cor:three}) and characterizes the largest safe single-sample cone height (Proposition~\ref{pr:localheight}); layer counts assume exact accumulation and omit long-word access cost.

\head{The cost of intermediate estimates.}
Comparing our executed low-order construction against the same layer programmed for one prescribed resolution (Appendix~\ref{app:execution}) on 24 deterministic scalar targets ($s\in\{1/2,1\}$) gave largest layer ratios to reach the same candidate of $2.381$ in one dimension and $1.455$ in two; equal-budget progressive $L^2$ error reached $4.465$ times the single-resolution value. On 24 further targets, Proposition~\ref{pr:localheight}'s maximal local rule beat the one-unit rule on final error in 22 cases (tying twice), while transiently raising error on 17 targets for at most $0.209\%$ of padded integer times per target (peak ratio $1.716$).

\head{Width three and squaring.}
With separate biases, the square network of \citet[Theorem~8 and Eq.~(4) in its proof]{hutter2025quantifierreversalapproximationparadigmrecurrent} (their $D=1$, distinct from Section~\ref{sec:analytic}'s cap) reduces to four coordinates on $x\in[0,1]$: initialize $(Q,z,h,a)=(x,x,\rho(x-1/2),1)$, set $g=z/2-h$, and update
\[
 (Q,z,h,a)\longmapsto(\rho(Q-g),\rho(g),\rho(g-a/8),a/4).
\]
At our time $t$, their coordinates $(5,3,4,6)$ at $t+1$ equal $(Q,z,h,a/8)$ with two zero coordinates and a constant one discarded (they read $Q-g$; we read $Q$). The invariants $0\le z\le a$ and $h=\rho(z-a/2)$ identify this update with \eqref{eq:square} at $A=1$, so $Q$ approximates $x^2$ within $4^{-t-1}$. Proposition~\ref{prop:all} excludes width two; uniform width-three convergence to $x^2$, strictness in $m_3\le m_2\le m_1$, and critical-embedding ($\gamma=0$) rates remain open.

\head{Summary.}
Answering Section~\ref{main:intro}'s two questions, sufficient fixed width lets one fixed recurrence match fixed-budget worst-case rates at every step (Theorem~\ref{thm:rate}), with sharp state-growth, codebook, fixed-point, and degree-capped analytic bounds plus simultaneous hard targets (Propositions~\ref{pr:state}, \ref{pr:bits}; Theorems~\ref{thm:fixed}, \ref{th:analytic}; Corollary~\ref{cor:hard}). Conversely, Proposition~\ref{prop:all} obstructs width $k+1$, separating fixed recurrences from untied networks uniformly ($d=1$ or $k>2d$) and for a.e.\ convergence or $\sum_t e_p^p<\infty$ ($k\ge d-1$, Theorem~\ref{thm:width}). Separately, the empirical runs measure deterministic low-order layer counts and $L^2$ errors on prescribed targets, without claiming general theorems, learnability, or hardware speed. Alongside the open questions above, Corollary~\ref{cor:hard}'s log factor remains open, and our width-$(k+1)$ obstruction does not settle $L^p$ convergence alone ($1\le p<\infty$).

\label{endbody}
\clearpage
\bibliography{references}

@misc{AHB,
      title={Recurrent neural networks approximate continuous functions},
      author={Valentin Abadie and Clemens Hutter and Helmut B{\"o}lcskei},
      year={2026},
      eprint={2606.20325},
      archivePrefix={arXiv},
      primaryClass={cs.LG},
      url={https://arxiv.org/abs/2606.20325},
}

@misc{Park,
      title={Minimum Width for Universal Approximation},
      author={Sejun Park and Chulhee Yun and Jaeho Lee and Jinwoo Shin},
      year={2020},
      eprint={2006.08859},
      archivePrefix={arXiv},
      primaryClass={cs.LG},
      url={https://arxiv.org/abs/2006.08859},
}

@misc{Cai,
      title={Achieve the Minimum Width of Neural Networks for Universal Approximation},
      author={Yongqiang Cai},
      year={2023},
      eprint={2209.11395},
      archivePrefix={arXiv},
      primaryClass={cs.LG},
      url={https://arxiv.org/abs/2209.11395},
}

@article{JMLR:v24:22-1191,
  author  = {Chang hoon Song and Geonho Hwang and Jun ho Lee and Myungjoo Kang},
  title   = {Minimal Width for Universal Property of Deep RNN},
  journal = {Journal of Machine Learning Research},
  year    = {2023},
  volume  = {24},
  number  = {121},
  pages   = {1--41},
  url     = {http://jmlr.org/papers/v24/22-1191.html}
}

@misc{CW,
      title={The minimal width of neural networks and immersions of real projective space},
      author={BaoZhi Chu and Ben Weinkove},
      year={2026},
      eprint={2610.20229},
      archivePrefix={arXiv},
      primaryClass={stat.ML},
      url={https://arxiv.org/abs/2610.20229},
}

@misc{Loops,
  author = {{Anonymous}},
  title = {How much can loops replace parameters? {Sharp} parameter--computation frontiers for looped neural networks},
  year = {2026},
  howpublished = {{OpenReview} submission 24555, 51-page November revision},
  url = {https://openreview.net/forum?id=mEE3hChoIx},
  note = {Accepted at {ICLR}~2027}
}

@article{GJ,
  author = {Goldberg, Paul W. and Jerrum, Mark R.},
  title = {Bounding the {Vapnik-Chervonenkis} dimension of concept classes parameterized by real numbers},
  journal = {Machine Learning},
  volume = {18},
  pages = {131--148},
  year = {1995},
  doi = {10.1007/BF00993408},
  url = {https://doi.org/10.1007/BF00993408}
}

@misc{HS,
      title={Approximating Continuous Functions by {ReLU} Nets of Minimal Width},
      author={Boris Hanin and Mark Sellke},
      year={2018},
      eprint={1710.11278},
      archivePrefix={arXiv},
      primaryClass={stat.ML},
      url={https://arxiv.org/abs/1710.11278},
}

@misc{hutter2025quantifierreversalapproximationparadigmrecurrent,
      title={A Quantifier-Reversal Approximation Paradigm for Recurrent Neural Networks}, 
      author={Clemens Hutter and Valentin Abadie and Helmut Bölcskei},
      year={2025},
      eprint={2511.15326},
      archivePrefix={arXiv},
      primaryClass={cs.NE},
      url={https://arxiv.org/abs/2511.15326}, 
}

@InProceedings{BCW,
  author =	{Bournez, Olivier and Cohen, Johanne and Wurm, Adrian},
  title =	{{A Universal Uniform Approximation Theorem for Neural Networks}},
  booktitle =	{50th International Symposium on Mathematical Foundations of Computer Science (MFCS 2025)},
  pages =	{29:1--29:20},
  series =	{Leibniz International Proceedings in Informatics (LIPIcs)},
  ISBN =	{978-3-95977-388-1},
  ISSN =	{1868-8969},
  year =	{2025},
  volume =	{345},
  editor =	{Gawrychowski, Pawe{\l} and Mazowiecki, Filip and Skrzypczak, Micha{\l}},
  publisher =	{Schloss Dagstuhl -- Leibniz-Zentrum f{\"u}r Informatik},
  address =	{Dagstuhl, Germany},
  URL =		{https://drops.dagstuhl.de/entities/document/10.4230/LIPIcs.MFCS.2025.29},
  URN =		{urn:nbn:de:0030-drops-241365},
  doi =		{10.4230/LIPIcs.MFCS.2025.29},
}

@misc{hwang2023minimumwidthdeepnarrow,
      title={Minimum Width for Deep, Narrow MLP: A Diffeomorphism Approach}, 
      author={Geonho Hwang},
      year={2023},
      eprint={2308.15873},
      archivePrefix={arXiv},
      primaryClass={cs.LG},
      url={https://arxiv.org/abs/2308.15873}, 
}

@misc{KMP,
      title={Minimum width for universal approximation using {ReLU} networks on compact domain},
      author={Namjun Kim and Chanho Min and Sejun Park},
      year={2024},
      eprint={2309.10402},
      archivePrefix={arXiv},
      primaryClass={cs.LG},
      url={https://arxiv.org/abs/2309.10402},
}

@InProceedings{KS,
author="Koiran, Pascal
and Sontag, Eduardo D.",
editor="Ben-David, Shai",
title="{Vapnik-Chervonenkis} dimension of recurrent neural networks",
booktitle="Computational Learning Theory",
year="1997",
publisher="Springer Berlin Heidelberg",
address="Berlin, Heidelberg",
pages="223--237",
isbn="978-3-540-68431-2",
url={https://doi.org/10.1007/3-540-62685-9_19}
}

@article{JMLR:v24:23-0025,
  author  = {Jonathan W. Siegel},
  title   = {Optimal Approximation Rates for Deep ReLU Neural Networks on Sobolev and Besov Spaces},
  journal = {Journal of Machine Learning Research},
  year    = {2023},
  volume  = {24},
  number  = {357},
  pages   = {1--52},
  url     = {http://jmlr.org/papers/v24/23-0025.html}
}

@misc{TS,
      title={Statistical Gains from Looped Estimation under Parameter Budgets},
      author={Xinyu Tian and Xiaotong Shen},
      year={2026},
      eprint={2609.25778},
      archivePrefix={arXiv},
      primaryClass={stat.ML},
      url={https://arxiv.org/abs/2609.25778},
}

@article{Yarotsky,
title = {Error bounds for approximations with deep {ReLU} networks},
journal = {Neural Networks},
volume = {94},
pages = {103-114},
year = {2017},
issn = {0893-6080},
doi = {10.1016/j.neunet.2017.07.002},
url = {https://www.sciencedirect.com/science/article/pii/S0893608017301545},
author = {Dmitry Yarotsky},
}

@misc{Zhang,
      title={Sharp Approximation Rates for Neural Networks with Affine Latent Parameterizations},
      author={Shijun Zhang},
      year={2026},
      eprint={2608.31157},
      archivePrefix={arXiv},
      primaryClass={cs.LG},
      url={https://arxiv.org/abs/2608.31157},
}

@misc{ZLZ,
      title={On Enhancing Expressive Power via Compositions of Single Fixed-Size {ReLU} Network},
      author={Shijun Zhang and Jianfeng Lu and Hongkai Zhao},
      year={2023},
      eprint={2301.12353},
      archivePrefix={arXiv},
      primaryClass={cs.LG},
      url={https://arxiv.org/abs/2301.12353},
}

@misc{Liang,
      title={Looped {ReLU} {MLPs} May Be All You Need as Practical Programmable Computers},
      author={Yingyu Liang and Zhizhou Sha and Zhenmei Shi and Zhao Song and Yufa Zhou},
      year={2025},
      eprint={2410.09375},
      archivePrefix={arXiv},
      primaryClass={cs.LG},
      url={https://arxiv.org/abs/2410.09375},
}

@misc{Nagler,
      title={Optimal approximation of smooth functions by {ReLU} neural networks},
      author={Thomas Nagler},
      year={2026},
      eprint={2610.22693},
      archivePrefix={arXiv},
      primaryClass={stat.ML},
      url={https://arxiv.org/abs/2610.22693},
}

@article{Yang,
title = {On the optimal approximation of {Sobolev} and {Besov} functions using deep {ReLU} neural networks},
journal = {Applied and Computational Harmonic Analysis},
volume = {79},
pages = {101797},
year = {2025},
issn = {1063-5203},
doi = {10.1016/j.acha.2025.101797},
url = {https://www.sciencedirect.com/science/article/pii/S106352032500051X},
author = {Yunfei Yang},
}

\clearpage
\appendix
\section{From an instruction sequence to one ReLU layer}\label{app:compiler}
\begin{table}[t]
\centering\small
\caption{How parameter sharing and budget dependence shape rates and widths.}\label{tab:related}
\renewcommand{\arraystretch}{1.12}
\begin{tabular}{@{}>{\raggedright\arraybackslash}p{.30\linewidth}
                   >{\raggedright\arraybackslash}p{.26\linewidth}
                   >{\raggedright\arraybackslash}p{.38\linewidth}@{}}
\toprule
Work & Parameter choice & Rate or width guarantee\\
\midrule
\citet{hutter2025quantifierreversalapproximationparadigmrecurrent}, \citet{AHB} & One fixed network per target &
On an interval: exponential decay for polynomials; $O(t^{-s}\log^{1+s}t)$ for \ho\ functions\\
\addlinespace[6pt]
\citet{ZLZ}, \citet{TS} & Chosen per budget or resolution &
Repeated module or shared residual block at a chosen resolution\\
\addlinespace[6pt]
\citet{JMLR:v24:23-0025} & Untied layers, prescribed depth $L$ &
Sharp rate $L^{-2s/d}$ on strictly embedded Sobolev and Besov balls\\
\addlinespace[6pt]
\citet{HS}, \citet{hwang2023minimumwidthdeepnarrow}, \citet{CW} & Untied layers, arbitrary depth &
Uniform-norm width bounds via explicit constructions and topological obstructions\\
\addlinespace[6pt]
\citet{KMP} & Untied layers, compact cube &
Minimum width $\max(d,k,2)$ in $L^p$ for $1\le p<\infty$\\
\addlinespace[6pt]
This work & One recurrent ReLU layer per target &
Sharp all-time rate $(1+t)^{-s/d}$ at sufficient width; a.e.\ failure on a smooth target at width $k+1$\\
\bottomrule
\end{tabular}
\end{table}

Table~\ref{tab:related} summarizes the parameter-sharing and budget-dependence regimes contrasted in Section~\ref{main:intro}. This appendix builds the fixed single-layer register machine underlying Section~\ref{main:upper} and Theorem~\ref{thm:rate}: an instruction decoder (\Sref{app:decode}) selects one operation per step while a rotating register array (\Sref{app:ring}) brings any designated slot to one of two access positions, letting a single nonnegative accumulator serve every slot in the array, including \(32\) pairs of signed work slots. Pairing this machine with either a signed-overwrite output block (\Sref{app:ring}, width \(d+5k+86\)) or a cyclic-clock running-maximum block (\Sref{app:clock}, width \(d+k+90\)) yields the two regimes of \Lref{lem:compiler}, verified in \Sref{app:workspace}.

Throughout this appendix, a prime denotes the next state, and every row's right-hand side evaluates on the \emph{same old state}. Auxiliary affine expressions are understood to be substituted directly into the row formulas, whereas any positive part needing a new state is delayed explicitly by one step, guaranteeing that every update is a single affine map followed by coordinatewise ReLU.

\begin{lemma}[Implementation by one layer]\label{lem:compiler}
Start with \(d\) nonnegative slots containing \(1+x_j\), a constant
one and \(32\) zero pairs for signed values. Each pair stores the positive
and negative parts. Using Table~\ref{tab:registers}, addition, subtraction,
positive part, absolute value, minimum, maximum, copying, doubling and
halving each take a bounded number of steps of \eqref{eq:model}.
The range conditions below apply to the inputs and results of
\emph{each} elementary operation, including intermediate assignments.
Single data slots must remain nonnegative.
\begin{enumerate}[label=(\alph*)]
\item\label{it:fixed} For logical values of modulus at most \(4\), any
candidate in \([0,1]\) can update a chosen output by a maximum, starting
at zero. With readout \(Y\mapsto 2Y-\one\), width \(d+k+90\) suffices.
\item\label{it:var} At width \(d+5k+86\), a signed result can replace a
chosen output, starting at zero. Logical values must have modulus at most
the current scale \(\Lambda\), initially \(16\). Between operations one
can double the scale at bounded cost without changing the output.
At every physical step the array entries and accumulator are in
\([0,\Lambda]\), the three storage and pulse coordinates per output in
\([0,2\Lambda]\), and the decoder coordinates in \([0,D\Lambda]\),
where \(D\) is the decoder base of \Sref{app:decode}.
\end{enumerate}
The cost constants depend only on \(d,k\). In either case all output
coordinates retain their previous values until the designated update
takes effect. A single initialization bias selects the infinite
instruction sequence. All remaining coefficients are dyadic and fixed by
\(d,k\). Extra pairs may be added at width cost two each, with the cost
constant then depending also on their number.
\end{lemma}

Repeated doubling and addition thus multiply by an integer in work proportional to its bit length, subject to the indicated ranges.

\subsection{Reading a word and changing scale}\label{app:decode}

To decode one instruction symbol per step while supporting on-demand scale doubling, we first construct the variable-scale decoder of \Lref{lem:compiler}\ref{it:var}. Set \(G=k+6\), let \(D\) be the smallest power of two at least \(2G+2\), and choose an infinite instruction word \(\sigma_t\in\{0,\ldots,G\}\) (\(t\ge0\)) that starts idle (\(\sigma_0=0\), where zero represents an idle step) and places at least two idle symbols after every nonzero symbol. Start the common logical scale at \(\Lambda=16\). At time \(t\), the decoder maintains the fractional tail \(p_t\), scaled register \(P\), and adjacent threshold coordinates \(C_l,B_l\):
\begin{equation}\label{eq:word}
 \begin{aligned}
 p_t&=\sum_{j\ge0}2\sigma_{t+j}D^{-j-1}, & P&=\Lambda p_t,\\
 C_l&=\rho(DP-(2l-1)\Lambda), & B_l&=\rho(DP-2l\Lambda)
 \end{aligned}
\end{equation}
for \(1\le l\le G\), with sole nonconstant initialization bias \(P_0=16p_0<1\) and all thresholds initialized at zero. Because \(Dp_t=2\sigma_t+p_{t+1}\) and \(0\le p_{t+1}\le2G/(D-1)<1\), the old-state affine differences
\[
 J_l=C_l-B_l=\Lambda\one_{\{\sigma_t\ge l\}},\qquad
 J_{G+1}=0,\qquad I_l=J_l-J_{l+1}=\Lambda\one_{\{\sigma_t=l\}}
\]
extract the active symbol cleanly for every \(1\le l\le G\). Reserving symbol \(G\) for scale doubling, define the affine next-step quantities
\[
    \Lambda_*=\Lambda+J_G,\qquad
    P_*=DP-2\sum_{l=1}^G J_l+B_G .
\]
Because \(B_G=\Lambda p_{t+1}\) when \(\sigma_t=G\) and \(B_G=0\) otherwise, the relation \(P_*=\Lambda_*p_{t+1}\) holds even on a doubling step. The physical decoder rows are
\begin{equation}\label{eq:decode}
\begin{aligned}
 \Lambda'&=\rho(\Lambda_*),& P'&=\rho(P_*),\\
 C_l'&=\rho(DP_*-(2l-1)\Lambda_*),&
 B_l'&=\rho(DP_*-2l\Lambda_*).
\end{aligned}
\end{equation}
Since both starred expressions are affine in the old state, induction preserves \eqref{eq:word} at every step using \(2G+2\) coordinates.

For fixed-scale alphabets without doubling, simply fix \(\Lambda=\Lambda_*=1\), omit the scale row, set \(P_*=DP-2\sum_{l=1}^G J_l\), and choose any integer \(D\ge2G+1\). All \(G\) nonzero symbols now serve as operations; direct endpoint evaluation verifies the same threshold differences even when \(p_{t+1}=1\), using \(2G+1\) coordinates in total.

\subsection{A rotating array and one accumulator}\label{app:ring}

To serve every logical slot using a single nonnegative accumulator \(B\) (distinct from the decoder threshold coordinates \(B_l\) and later bit counts), rotate an array \(X_1,\ldots,X_{L_0}\) of length \(L_0=d+1+64\) initialized to \(1+x_1,\ldots,1+x_d,1\) followed by \(32\) zero pairs. Under the variable-scale decoder, define the gated ReLU
\[
                \mathcal G_j(v)=\rho\big(v-4(\Lambda-I_j)\big)
\]
for any affine expression \(v\). Initialize \(B\) and six delay pulses at zero, and update by
\begin{equation}\label{eq:ring}
\begin{aligned}
 g_+'&=\mathcal G_1(X_1),&
 g_-'&=\mathcal G_2(X_1),&
 g_h'&=\mathcal G_3(B/2),\\
 g_c'&=\mathcal G_4(B),&
 g_n'&=\mathcal G_5(B),&
 g_o'&=\mathcal G_5(X_2),\\
 B'&=\rho(B+g_+-g_--g_h-g_c),&&&\\
 X_i'&=\rho(X_{i+1})\quad(i<L_0),&
 X_{L_0}'&=\rho(X_1+g_n-g_o).&&
\end{aligned}
\end{equation}
The array slots rotate by one position at every step. Issued at time \(t\), symbols \(1,2,3,4\) respectively add the front slot to \(B\), subtract it clipped at zero, halve \(B\), or clear \(B\), completing at step \(t+2\). Symbol \(5\) overwrites the slot occupying position two at issue time: that slot reaches the front at \(t+1\) and becomes \(\rho(X_2(t)+B(t)-X_2(t))=B(t)\) at \(t+2\). At most \(L_0-1\) extra idle steps align any desired slot for reading or writing, while the two trailing idle symbols prevent adjacent pulses from interfering.

\para{Overwriting the visible output}
To overwrite one visible output while holding all others and keeping readouts invariant under scale doublings, index outputs by \(0\le i<k\), initialize \((N_i,O_i,S_i)\) at \((0,0,16)\), and set
\begin{equation}\label{eq:overwrite}
\begin{aligned}
 N_i'&=\mathcal G_{6+i}(\Lambda+X_1-X_2),&
 O_i'&=\mathcal G_{6+i}(S_i),\\
 S_i'&=\rho(S_i+N_i-O_i+J_G),&
 y_i&=S_i-\Lambda .
\end{aligned}
\end{equation}
Align the signed result pair at \(X_1,X_2\) and issue \(6+i\): two steps later, \(S_i\) becomes the old \(\Lambda+X_1-X_2\), while a scale doubling shifts both \(S_i\) and \(\Lambda\) by \(J_G\), leaving \(y_i\) fixed. Assuming the array and \(B\) remain in \([0,\Lambda]\), every offered \(\Lambda+X_1-X_2\) lies in \([0,2\Lambda]\) even across unrelated adjacent slots. Whenever \(0\le S_i\le2\Lambda\), the \(4\Lambda\) penalty suppresses unselected gates; an overwrite issued with no pending pulses holds \(S_i\) one step and then installs the offered value (including zero), whereas a separate doubling has \(N_i=O_i=0\) and \(S_i'=S_i+\Lambda\le3\Lambda\le2\Lambda'\). Induction from initialization yields the output bounds at every step, including \(0\le N_i,O_i\le2\Lambda\), at variable-scale width
\[
    (d+1+64)+7+(2G+2)+3k=d+5k+86 .
\]

\subsection{A maximum update using one clock}\label{app:clock}

To update one output by a running maximum without duplicating per-output gates, \Lref{lem:compiler}\ref{it:fixed} pairs the fixed-scale decoder of \Sref{app:decode} (\(G=6,D=16\)) and array \eqref{eq:ring} with \(\mathcal G_j(v)=\rho(v-32(1-I_j))\), adding one zero-initialized candidate pulse \(C'=\mathcal G_6(B)\). Issuing symbol six only when \(B\) holds a candidate in \([0,1]\) keeps \(0\le C\le1\) at every step.

Use cyclic clock coordinates \(J,Q,E\) (distinct from the stage index) starting at \((0,0,\rho(2-k))\). With \(J_*=J+1-kE\) and \(Q_*=Q+2J+1-k^2E\), the rows
\[
    J'=\rho(J_*),\qquad Q'=\rho(Q_*),\qquad E'=\rho(J_*-k+2)
\]
maintain \(J=t\bmod k,\ Q=J^2,\ E=\one_{\{J=k-1\}}\) by checking increment and wrap steps (including \(k=1\)). For \(0\le i<k\), define quadratic phase penalties \(\pi_i=i^2-2iJ+Q=(i-J)^2\) and \(\widehat\pi_i=i^2-2iJ_*+Q_*\); starting from \(Z_0=0,\ S_i(0)=i^2\), set
\begin{equation}\label{eq:maxclock}
  Z'=\rho(C),\qquad S_i'=\rho(S_i+\widehat\pi_i-\pi_i+Z-C),
          \qquad Y_i=S_i-\pi_i+Z .
\end{equation}
Substituting starred clock expressions before ReLU yields
\[
  Y_i'=\rho(Y_i+\widehat\pi_i-C)-\widehat\pi_i+C
       =\max(Y_i,C-\widehat\pi_i).
\]
Starting from \(Y_i=0\), only coordinate \(i=J'\) can increase since \(\widehat\pi_i\ge1\) elsewhere. To update coordinate \(i\), align issue time \(t\) of symbol six so \(t+2\equiv i\pmod k\) (at most \(k-1\) extra idle waits while the accumulator holds its value). The affine readout \(y_i=2Y_i-1\) stays valid at every step, with total width
\[
          (d+1+64)+13+8+(k+4)=d+k+90 .
\]

\subsection{Workspace and proof of the implementation lemma}\label{app:workspace}

\begin{table}[ht]
\centering
\caption{One allocation of the 32 signed pairs in the rotating array.
The input slots and the constant one are separate.}\label{tab:registers}
\small
\begin{tabular}{@{}p{0.13\linewidth}p{0.81\linewidth}@{}}
\toprule
Pairs & Quantities retained or reused in sequence\\
\midrule
1--6 & \(\kappa,A,A/R\), tree step, level total, stage total\\
7--12 & Product, integer multiple, coordinate difference, clipped coordinate,
offset, current factor\\
13--20 & Two square inputs, \(Q,z,a',a'-z\) for the current square,
first square result, difference of the two squares\\
21--26 & Temporaries for signs, absolute value, positive parts,
clipping, and overwriting operands\\
27--32 & Result, shifts, normalization, error allowance and candidate\\
\bottomrule
\end{tabular}
\end{table}

\begin{namedproof}{Proof of \Lref{lem:compiler}}
Put \(M=4\) in part~(a) and \(M=\Lambda\) in part~(b) (here \(M\) denotes the logical range cap). We first implement every elementary operation on an ideal rotating array, checking that every intermediate accumulator value stays within \([0,M]\), and then verify the physical gate invariants.

Encode each signed value \(v\) as the nonnegative pair \((v^+,v^-)=(\rho(v),\rho(-v))\) (treating any single nonnegative slot as having negative part zero); subtraction simply swaps the subtrahend's two parts before adding. To form the positive part of a sum, clear \(B\), add both positive parts, and subtract both negative parts with clipping: if both positive parts are nonzero then both negative parts vanish, so the intermediate sum equals the final result and stays at most \(M\); otherwise at most one positive term contributes at most \(M\). Clipping subtractions only decrease \(B\) and satisfy \(\rho(\rho(u-v)-w)=\rho(u-v-w)\) for \(v,w\ge0\). Swapping the roles of the two lists produces the negative part with the same bound (which also covers doubling). Halving loads each part and applies symbol three, while positive part and absolute value are simply \((v^+,0)\) and \((v^++v^-,0)\).

To avoid an intermediate value as large as \(2M\) when computing minima or maxima, use the componentwise identities
\[
 \begin{split}
  \min(u,v)&\ \longleftrightarrow\
   \big(\min(u^+,v^+),\max(u^-,v^-)\big),\\
  \max(u,v)&\ \longleftrightarrow\
   \big(\max(u^+,v^+),\min(u^-,v^-)\big).
 \end{split}
\]
For nonnegative scalar parts \(a,b\), store \(w=\rho(a-b)\) in a temporary slot; then \(a-w\) and \(b+w\) give the minimum and maximum while keeping every accumulator value inside \([0,M]\). Write both result parts into a temporary pair before copying them to the destination (so a partially overwritten pair is never read), which also supports in-place updates; two such operations implement clipping.

In Table~\ref{tab:registers}, square evaluations reuse four pairs (for \eqref{eq:square}, hold \(z\), form \(a'-z\), take the minimum, and halve before overwriting \(z\)), while six temporary pairs handle results, inner positive parts, sign swaps, and copies. Tree itineraries, shifts, and loop counts live entirely inside the instruction word and consume no array slots.

We conclude with the physical induction from zero-initialized pulses. Every data-gate argument in \eqref{eq:ring} lies in \([0,M]\) at issue time, so unselected gates vanish under penalty \(32\) in (a) or \(4\Lambda\) in (b), while every selected pulse lies in \([0,M]\) on the next step. The first idle symbol allows those pulses to act once, realizing the verified logical access at step two; the second idle symbol leaves all pulses clear before the next issue, and pure rotation during alignment waits preserves all bounds. Consequently, \(X_i,B\) and all six data pulses stay in \([0,M]\) even between logical assignments. In (b), scale doubling runs between instructions with all pulses clear, rotating the array while preserving its logical contents, \(B\), and the visible readout via \eqref{eq:overwrite}; by \eqref{eq:word}, \(P\le\Lambda\) and \(C_l,B_l\le D\Lambda\), so the output bounds established above hold at every physical step. In (a), only symbol six supplies candidates and \eqref{eq:maxclock} handles every clock phase. Each elementary operation uses bounded accesses and waits, all nonprogram coefficients and initializations are dyadic and fixed by \(d,k\), and adding extra pairs simply lengthens the rotating array.
\end{namedproof}

\begin{remark}[Finite instruction prefixes]\label{rem:prefix}
In the power-of-two decoders, replacing \(\sigma_T,\sigma_{T+1},\ldots\)
by zeros leaves the first \(T\) actions, data and readouts through
time \(T\) unchanged. Indeed the threshold differences in
\eqref{eq:word} depend on the current symbol, with the remaining
tail confined to its permitted interval. The decoder coordinates
themselves can differ. This gives an \(O_{d,k}(T+1)\)-bit dyadic
initialization for this horizon. It is an exact prefix statement and
does not assert robustness to rounding the state after each step.
\end{remark}

\section{A continuous baseline at width \texorpdfstring{\(d+k+41\)}{d+k+41}}\label{app:cone}

To prove the quantitative half of \Tref{th:C}---and establish the first row of \Tref{thm:rate} for low-order \ho\ balls ($0<s\le1$) at width $d+k+41$---we dispense with the general signed register machine and construct a dedicated single-layer cone evaluator.

\subsection{A grid of lower cones}\label{app:envelope}

To approximate a continuous target monotonically from below at low width, we form the pointwise maximum of downward cones on a dyadic grid whose adjacent quantized heights differ by at most one. In dimension \(a\), take a scalar \(F:[0,1]^a\to[0,1]\) with \(h=2^{-j}\), \(H=2^{-\ell}\) (\(0\le\ell\le j\)), and \(\omega_F(h)\le H\). Over grid points \(q\in\{0,h,\ldots,1\}^a\), define
\begin{equation}\label{eq:cones}
 n(q)=(\lfloor F(q)/H\rfloor-1)_+,\qquad
 P(x)=\max_q \rho\big(Hn(q)-(H/h)\|x-q\|_1\big).
\end{equation}
Splitting the segment from \(x\) to \(q\) into at most \(\lceil\|x-q\|_1/h\rceil\) pieces yields \(F(q)-F(x)\le H+(H/h)\|x-q\|_1\). Whenever \(n(q)>0\), the cone height at \(q\) is at most \(F(q)-H\) (otherwise the cone vanishes); a nearest grid point loses at most \(H\) to function variation, \(2H\) to downward quantization, and \(aH/2\) to distance, giving
\begin{equation}\label{eq:coneerror}
                 0\le F-P\le(3+a/2)H .
\end{equation}
Because adjacent heights \(n(q)\) differ by at most one, the layer tracks scaled heights \(h n(q)\) incrementally and rescales the final maximum only once; see \citet[Appendix~D.1, proof of Proposition~3.2]{ZLZ} for a related adjacent-quantization technique.

\subsection{Rows and schedule}\label{app:lowrows}

\begin{namedproof}{Proof of the quantitative part of \Tref{th:C}}
Normalize \(F=(f/M+\one)/2\) and apply \eqref{eq:cones} per component with \(a=d\). At stage \(j\ge1\), choose the smallest power of two \(H\) at least \(\max(h,\omega_F(h))\), so \(H\le1\) and \(H\le\max(h,2\omega_F(h))\). Drive the layer with the fixed-scale decoder of \Sref{app:decode} (\(G=11,D=32\), idle initial symbol). Let \(d\) rotating slots \(X_i\) hold shifted coordinates \(1+x_i-q_i\) cyclically (starting at \(q=0\)), and initialize four scalar registers \(h,A,D_0,R_0\) at \((1/2,0,0,0)\), where \(D_0\) is the distance sum and \(R_0\) the running maximum. Using \(g_j(v)=\rho(v+I_j-1)\), define ten zero-initialized pulse rows:
\begin{equation}\label{eq:lowpulses}
\begin{aligned}
 X_+'&=g_1(h),&X_-'&=g_2(h),& A_+'&=g_3(h),& A_-'&=g_4(h),\\
 H_0'&=g_5(h/2),&D_+'&=g_6(X_1-1),&
 D_-'&=g_6(1-X_1),\\
 G_0'&=g_7(A-D_0-R_0),& B_0'&=g_8(R_0),&
 C'&=g_9(R_0).
\end{aligned}
\end{equation}
The remaining data rows are
\begin{equation}\label{eq:lowdata}
\begin{aligned}
 X_i'&=\rho(X_{i+1})\quad(i<d),&
 X_d'&=\rho(X_1+X_+-X_-),\\
 h'&=\rho(h-H_0),&A'&=\rho(A+A_+-A_-),\\
 D_0'&=\rho(D_0+D_++D_--dI_{10}),&
 R_0'&=\rho(R_0+G_0+B_0-I_{11}).
\end{aligned}
\end{equation}
Pair these with the three clock coordinates, \(Z\), and \(S_i\) (\(0\le i<k\)) from \Sref{app:clock} driven by candidate \(C\), and fixed readout \(M(2Y-\one)\), for total width \(d+k+23+4+10+3+1=d+k+41\).

For each component, build \(A=h n(0)\) via symbol-three increments and traverse the grid from the origin along adjacent points (increasing order in one dimension; alternating forward and reverse lower-dimensional paths across consecutive parallel slices in higher dimensions). At each vertex, invoke symbol six once per logical coordinate to accumulate \(D_0=\|x-q\|_1\), symbol seven to update \(R_0=\max(R_0,A-D_0)\), and symbol ten to clear \(D_0\). On each move, shift the changed coordinate slot via symbol one or two (opposite to the motion of \(q\)) and adjust \(A\) via symbol three or four if needed, maintaining \(A=h n(q)\) at every evaluation. For \(h=2^{-j}\) and \(H=2^{-\ell}\), the completed maximum is \(R_0=(h/H)P\): double \(R_0\) with symbol eight exactly \(j-\ell\) times, publish via symbol nine, clear \(R_0\) via symbol eleven, and return the logical grid coordinates and \(A\) to zero by unit grid moves and decrements without updating the maximum. After all \(k\) components finish, halve \(h\) via symbol five.

Follow every active symbol by two idle symbols. A move issued at \(t\) aligns its slot at the front at \(t+1\) and acts at \(t+2\); a distance read samples the front at issue time (each costing at most \(d-1\) extra idle steps), while the candidate aligns with the target clock phase two steps after issue, and symbols ten and eleven clear in one step. The invariants \(0\le X_i\le2,\ D_0\le d,\ 0\le A,R_0\le1,\ h\le1/2\) hold by the grid invariants and through doubling (since \(P\le1\)) and force every inactive pulse to vanish, so \eqref{eq:maxclock} preserves \(Y_i\le F_i\) and monotonicity at every step.

Including initialization, return, and doublings, each component uses at most \((d+4)(2^j+1)^d+(d+2)2^j+j+2\) active symbols. With one shared halving, the initial idle step, and at most \(d+k+3\) steps per active symbol including waits, cumulative completion times satisfy
\[
   T_j\le C_0 2^{dj},\qquad
   C_0=1+2(d+k+3)k\big((d+4)2^d+d+7\big).
\]
For \(T_j\le t<T_{j+1}\), the completed mesh \(h=2^{-j}\) satisfies \(h\le2 C_0^{1/d}u_t\) with \(u_t=(1+t)^{-1/d}\). Combining \eqref{eq:coneerror} with \(\omega_F(h)=\omega_f(h)/(2M)\) gives
\[
 e_\infty(f,\theta_f,t)
 \le(6+d)\max\{2 C_0^{1/d}M u_t,\ \omega_f(2 C_0^{1/d}u_t)\}.
\]
Before \(T_1\), the error is at most \(2M\), covered by the same bound. Segment splitting gives \(\omega_f(cu_t)\le\lceil c\rceil\omega_f(u_t)\) for \(c\ge1\), establishing the continuous bound and, on \(\HH^s\) with \(0<s\le1\) (where \(M=1\) and the idle initial symbol makes only \(p_0\) target-dependent), the rate \(O((1+t)^{-s/d})\).
\end{namedproof}

\section{A qualitative construction with tent maps}\label{app:narrow}

At width \(3d+3k+1\) (smaller than \(d+k+41\) whenever \(d+k<20\)), rotating tent-map orbits encode both cone centers and firing times. Because future branch symbols perturb earlier orbit positions, the key is bounding cumulative earlier perturbations uniformly over all legal continuations.

\subsection{The layer and its timing}

To evaluate cones synchronously without an instruction decoder, set \(n=d+k\), \(u=x/2+\one/4\), and \(K=[1/4,3/4]^d\), keeping the \(d\) coordinates \(u_i\) fixed, and define the tent map \(T(v)=2v-4\rho(v-1/2)\) on \([0,1]\). Using \(n+1\) coordinates \(r_1,\ldots,r_n,w\) with initial \(r_i\in[0,1]\) chosen below and \(w=\rho(r_1-1/2)\), the rows
\[
 r_i'=\rho(r_{i+1})\ (i<n),\qquad
 r_n'=\rho(2r_1-4w),\qquad w'=\rho(r_2-1/2)
\]
cycle the orbits while applying \(T\) to the exiting coordinate, so frame \(a\) starts at \(t=an\) with all \(n\) orbits advanced \(a\) times.

Add \(d\) coordinates \(D_i\) initialized at four and \(2k\) zero-initialized coordinates \(P_j,Y_j\). Putting \(v_1=r_n/2,\ v_i=r_{i-1}\) for \(i>1\) (with \(1\le i\le d,1\le j\le k\)), update by
\begin{equation}\label{eq:tentrows}
\begin{aligned}
 D_i'&=\rho(8r_i-u_i),\\
 P_j'&=\rho\!\left(\tfrac13-r_{d+j-1}
                    +\sum_{i=1}^d(8v_i-u_i-2D_i)\right),\\
 Y_j'&=\rho(Y_j+P_j).
\end{aligned}
\end{equation}
The initial \(D_i\) suppress the first unused update of \(P_j\), and total width is \(d+(n+1)+d+2k=3d+3k+1\).

A window \(r\) at step \(t\) contributes to \(P_j\) at \(t+2\) (and joins \(Y_j\) at \(t+3\)) exactly
\begin{equation}\label{eq:window}
              \rho\!\left(\tfrac13-r_{d+j}
                         -\sum_{i=1}^d|8r_i-u_i|\right).
\end{equation}
Indeed, one step later the \(v_i\) recover the original \(r_i\) except \(v_1=T(r_1)/2=\min(r_1,1-r_1)\): when \(r_1\le1/2\), \(z-2\rho(z)=-|z|\) yields \eqref{eq:window}; when \(r_1>1/2\), this replacement only lowers the preactivation while the original first distance already exceeds three, so both expressions vanish.

Call the first \(d\) orbits center orbits and the last \(k\) timing orbits, maintaining all timing values in \([1/4,1]\). Every non-frame window cyclically shifts the block of exactly \(d\) center orbits, placing a timing orbit among its first \(d\) positions and adding distance at least \(5/4\); thus \eqref{eq:window} vanishes in every non-frame window, even when computations initiated in different frames overlap.

\subsection{Prescribing a finite set of cones}

The inverse branches of \(T\) are \(A(v)=v/2\) and \(B(v)=1-v/2\). Any infinite branch word determines an initial value via nested closed intervals of length \(2^{-j}\) for length-\(j\) prefixes, with subsequent frame values governed by the corresponding suffixes. Every desired center value admits a branch expansion, so prescribing a length-\(j\) prefix fixes it within \(2^{-j}\) uniformly over all continuations. Timing words use \(B\) everywhere except for isolated \(A\)'s (with no consecutive \(A\)'s), which keeps timing values at least \(1/2\) on a \(B\) frame and at least \(1/4\) on an \(A\) frame.

To fire a single cone in output component \(j\) at frame \(a\), place \(A\) at frames \(a\) and \(a+g\) (with odd gap \(g\ge3\)) in its timing word, filling all intervening frames and all other timing orbits with \(B\). For this timing orbit \(\tau_a\), because \(B\) has fixed point \(2/3\) and slope \(-1/2\),
\[
   \tfrac13-\tau_a
    =\tfrac13-A B^{g-1}(\tau_{a+g})
    =2^{-g}(\tfrac23-\tau_{a+g}).
\]
Following the second \(A\) by \(\nu\) copies of \(B\) forces \(|\tau_{a+g}-1/3|\le2^{-\nu}/3\): the first firing height therefore stays within \(2^{-g-\nu}/3\) of \(b_g=2^{-g}/3\), while the second event contributes at most \(2^{-\nu}/3\) regardless of its center. Simultaneously prescribing length-\(\nu\) center prefixes approximating \(q_i/8\) at frame \(a\) (for \(q\in[0,1]^d\), without prescribing the second center independently) introduces a total distance error of at most \(8d2^{-\nu}\).

Combining height and center perturbations, the increments initiated during this finite block approximate \(e_j\rho(b_g-\|u-q\|_1)\) (where \(e_j\) is the \(j\)-th unit vector) within \((8d+2)2^{-\nu}\) uniformly over all legal continuations. Separating disjoint blocks by \(B\)'s and allocating a positive error allowance to each summand therefore realizes any finite sum of such cones to arbitrary uniform accuracy.

\para{Density of positive cone sums}
To approximate any continuous nonnegative function \(G\ge0\) on \(K\) by a positive sum of equal-height cones, extend \(G\) by coordinatewise clipping to \(K\), and let \(\phi(v)=(1-\|v\|_1)_+\) with normalizing constant \(c_d=\int_{\R^d}\phi(v)\dd v>0\). For height \(b=b_g\) (distinct from earlier bias and bit counts), local lattice integer \(L_0\ge1\), and mesh \(\delta=b/L_0\), form the Riemann sum
\[
      \frac1{c_d L_0^d}\sum_{q\in\delta\Z^d}
                      G(q)\phi((u-q)/b).
\]
On \(K\), only finitely many centers contribute, and all of them lie inside \([0,1]^d\) because \(b<1/4\). Comparing the integral of \(\phi\) against a translated mesh-\(1/L_0\) Riemann sum (where each cell oscillates by at most \(d/L_0\) and the cells meeting the support have bounded total volume) shows that the normalized weights sum to \(1+O_d(1/L_0)\) uniformly in \(u\), yielding error at most \(C_d(\|G\|_\infty/L_0+\omega_G(b))\). Finally, rounding each coefficient \(G(q)/(c_d L_0^d)\) down to a multiple of \(b\) perturbs at most \(C_d L_0^d\) active terms at any point, adding at most \(C_d b L_0^d\) in error and leaving an exact sum of repeated height-\(b\) cones; choosing \(L_0\) large and then odd \(g\) sufficiently large yields arbitrary accuracy componentwise.

\subsection{One choice of the entire infinite word}

\begin{namedproof}{Completion of the qualitative part of \Tref{th:C}}
Normalize the target to \(G(u)=(f(2u-\one/2)/M+2\one)/4\in[1/4,3/4]^k\) with readout \(M(4Y-2\one)\). For any \(N\)-frame prefix, let \(S_N(\xi)\) sum all increments \emph{initiated} during those \(N\) frames under legal continuation \(\xi\). Two continuations that share \(h\) further buffer frames on every orbit differ by at most \(2^{-(N+h-a)}\) at frame \(a<N\), so \eqref{eq:window} yields the future-perturbation bound
\begin{equation}\label{eq:future}
 \|S_N(\xi)-S_N(\xi')\|_\infty
 \le(8d+1)\sum_{a=0}^{N-1}2^{-(N+h-a)}
 \le(8d+1)2^{-h}.
\end{equation}

We now extend the prefix inductively while maintaining a uniform strictly positive lower bound on every component of \(G-S_N(\xi)\) over all inputs and legal continuations (trivially valid at \(N=0\)); let \(M_\nu\) denote the supremum residual after prefix stage \(\nu\). At stage \(\nu\), evaluate the reference residual \(R_*=G-S_N(B^\infty)\) under the all-\(B\) continuation, with minimum \(m_*=\min_{u,j}R_{*,j}(u)>0\). First append \(h\) all-\(B\) buffer frames (which initiate no increments) so that the right side of \eqref{eq:future} falls below \(m_*/16\), and then append a finite cone block approximating \(R_*/2\) within \(m_*/16\) uniformly over all legal continuations. Every legal continuation of the extended length-\(N'\) prefix then satisfies componentwise
\[
     3R_*/8\le G-S_{N'}\le5R_*/8,\qquad
     M_{\nu+1}\le(5/8)\max_{u,j} R_{*,j}(u)\le(5/8)M_\nu .
\]
Because the buffer bound already absorbs all subsequent perturbations to earlier cones, the invariant passes to stage \(\nu+1\).

The nested prefixes uniquely determine fixed initial orbit values. Every increment is nonnegative and enters the visible readout three steps after initiation; partial sums never overshoot \(G\), and once all increments from a chosen prefix stage have appeared, the residual stays at most \(M_\nu\), proving uniform convergence at all late times.
\end{namedproof}

\section{Norms and local approximation}\label{app:spaces}
This appendix supplies the function-space foundations behind Sections~\ref{main:rates} and~\ref{main:upper}: we formalize the cube Sobolev and Besov norms, construct the continuous piecewise-polynomial nodal expansion with exact supports, prove the summed local polynomial error bound (\Lref{lem:local}) up to the boundary, and derive the $\ell^q$ coefficient and $L^p$ tail estimates used across all stages.

\subsection{Norms and embedding condition}
We formalize the inhomogeneous cube norms summarized in Section~\ref{main:rates}, ignoring null sets and setting \(1/\infty=0\) for \(1\le q,r\le\infty\). For integer order \(s=n\), \(\|f\|_{W^{n,q}}\) sums the \(L^q\) norms of all weak derivatives through order \(n\). For fractional order \(s=n+\beta\) (\(0<\beta<1\)), add to the \(W^{n,q}\) norm the sum over \(|\nu|=n\) of the Sobolev--Slobodeckij seminorms of \(g=D^\nu f\):
\[
 [g]_{\beta,q}^q=
 \int_{\Om}\int_{\Om}
   \frac{|g(x)-g(y)|^q}{|x-y|^{d+\beta q}}\dd x\dd y
 \quad(q<\infty),\qquad
 [g]_{\beta,\infty}=\operatorname*{ess\,sup}_{x\ne y}
       \frac{|g(x)-g(y)|}{|x-y|^\beta}.
\]
Here \(|\cdot|\) denotes Euclidean length on vectors and total order on multi-indices. Equivalently, with essential suprema for infinite indices, each fractional seminorm takes the unified double-domain form
\[
 \left\|\frac{D^\nu f(x)-D^\nu f(y)}{|x-y|^{\beta+d/q}}\right\|_{L^q(\Omega^2)}.
\]

For the intrinsic Besov norm, set \(K=\lfloor s\rfloor+1\) and define the forward-difference modulus by
\[
 \Delta_u^K f(x)=\sum_{j=0}^K(-1)^{K-j}\binom Kj f(x+ju),
 \qquad
 \omega_K(f,t)_q=\sup_{|u|\le t}
   \|\Delta_u^K f\|_{L^q(\{x\in\Om:x+Ku\in\Om\})}.
\]
Take \(\|f\|_{\Bqr}=\|f\|_q+
 \|t^{-s}\omega_K(f,t)_q\|_{L^r((0,1),\dd t/t)}\), with essential supremum for \(r=\infty\); written with the step variable of Section~\ref{main:rates}, this is
\[
 \|f\|_{B^s_{q,r}}=\|f\|_q+
 \|h^{-s}\omega_K(f,h)_q\|_{L^r((0,1),\mathrm dh/h)}.
\]
Throughout the Sobolev and Besov analysis we assume the strict embedding condition
\begin{equation}\label{eq:strict}
  \gamma=s-d(1/q-1/p)_+>0.
\end{equation}
\subsection{A continuous local expansion}\label{sec:basis}

To build nested piecewise-polynomial spaces across scales, set \(K=\lfloor s\rfloor+1\) and let \(R\) be the smallest power of two at least \(\max(1,K-1)\). At level \(\ell\ge0\), partition the cube into cells of side \(h=2^{-\ell}\) and let \(S_\ell\) be the nested space of continuous functions whose restriction to each cell has degree at most \(R\) in each coordinate. Place \(R+1\) equispaced nodes per axis on each cell, identifying shared-face nodes to obtain global nodes \(z_i=hi/R\) for \(i\in\{0,\ldots,R2^\ell\}^d\).

For a scalar H\"older function \(f\), direct nodal interpolation gives \(I_\ell f\in S_\ell\) whose face traces agree by uniqueness of tensor interpolation on each face. On any cell, the Taylor polynomial of total degree \(a_0\) at a cell corner has remainder at most \(Ch^s\) (by one-dimensional Taylor expansion along segments and the \(\alpha\)-H\"older bound on top derivatives, or directly from the defining modulus when \(a_0=0\)). Since interpolation reproduces this polynomial and has bounded norm (the finitely many unit-cell basis polynomials have bounded absolute sum),
\begin{equation}\label{eq:taylor}
 \|f-I_\ell f\|_\infty\le C2^{-s\ell}.
\end{equation}
Putting \(I_{-1}=0\) and \(D_\ell=I_\ell f-I_{\ell-1}f\) yields \(D_\ell\in S_\ell\) with \(\|D_\ell\|_\infty\le C2^{-s\ell}\) (including \(\ell=0\)); we reuse \(I_\ell\) for the local approximants below.

\para{Keeping the support exact}
To expand each detail level as a sum of bounded, locally supported products of affine factors, take a one-dimensional node index \(i\) with \(a=i\bmod R\) and \(z=hi/R\), and set
\[
 v_i(x)=
 \begin{cases}
  \min\{h,|x-z|\},&a=0,\\[1pt]
  \clip_{[0,h]}(x-z+ah/R),&a\ne0,
 \end{cases}
 \qquad
 \delta_a=\prod_{\substack{0\le b\le R\\b\ne a}}\frac{a-b}{R}.
\]
Here \(\clip_{[A,B]}\) projects onto \([A,B]\). For a multi-index \(i\) with \(a_j=i_j\bmod R\), define
\begin{equation}\label{eq:basis}
 \psi_{\ell i}(x)=
 \prod_{j=1}^d\ \prod_{\substack{0\le b\le R\\b\ne a_j}}
       \frac{v_{i_j}(x_j)-bh/R}{h},\qquad
 c_{\ell i}=\frac{D_\ell(z_i)}{\prod_{j=1}^d\delta_{a_j}} .
\end{equation}
With \(K_0=(R+1)^d\), this yields
\begin{equation}\label{eq:expansion}
 D_\ell=\sum_i c_{\ell i}\psi_{\ell i},\qquad
 |\psi_{\ell i}|\le1,\qquad
 \#\{i:\psi_{\ell i}(x)\ne0\}\le K_0 .
\end{equation}
Indeed, an interior node's two endpoints supply zero factors outside its cell, whereas at a vertex reflection in the vertex swaps the left and right endpoint Lagrange polynomials across the two adjacent cells (also covering the cube's right boundary), and the \(b=R\) factor vanishes outside them. Dividing by the product of the \(\delta_{a_j}\) recovers the exact nodal basis, so each term has support volume at most \((2h)^d\); all divisions in the coefficient formula occur offline. By \eqref{eq:taylor},
\begin{equation}\label{eq:cinfty}
             \max_i |c_{\ell i}|\le C2^{-s\ell}.
\end{equation}

\subsection{Local approximation with bounded overlap}\label{sec:local}

For each side-\(h\) cell \(Q\), choose a cube \(Q^*\) in \(\Om\) of side \(l=\min(3h,1)\) containing every cell whose closure meets \(\overline Q\) (enlarge \(Q\) by one cell per direction and translate back inside the domain as needed, taking the whole domain at the first two levels); these enlarged cubes have bounded overlap. Writing \(\PP_{<K}\) for polynomials of total degree less than \(K\), set \(e(U)=\inf_{p_*\in\PP_{<K}}\|f-p_*\|_{L^q(U)}\) for scalar \(f\).

\begin{lemma}[Summed local errors]\label{lem:local}
For the Sobolev and Besov balls of \Tref{thm:rate} one has
\begin{equation}\label{eq:local}
                     \|(e(Q^*))_Q\|_{\ell^q}\le Ch^s.
\end{equation}
This estimate uses only the source norm.
\end{lemma}
\begin{proof}
We treat integer Sobolev, fractional Sobolev, and Besov balls in turn. First, for integer order \(s\), choose a polynomial of total degree at most \(s-1\) matching all derivative averages on \(Q^*\) through that order: working downward from top degree, each same-order monomial derivative vanishes unless the multi-indices match (where it equals a nonzero constant), so correcting a lower order never disturbs higher orders. Any mean-zero function on \(Q^*\) satisfies \(\|v\|_q\le Cl\|\nabla v\|_q\) (including \(q=1,\infty\)): taking representatives absolutely continuous on almost every coordinate line for derivatives below top order (also when \(q=\infty\)), telescope \(v\) minus its mean across consecutive coordinate averages, apply the one-dimensional fundamental theorem on almost every section, and use contraction of each averaging operator. Iterating this Poincar\'e bound on the residual and its derivatives bounds \(e(Q^*)\) by \(Ch^s\sum_{|\nu|=s}\|D^\nu f\|_{L^q(Q^*)}\).

Second, for nonintegral Sobolev order \(s=n+\beta\), match averages through order \(n\). For \(g=D^\nu f,\ |\nu|=n\) and \(q<\infty\), Jensen's inequality gives
\[
 \|g-g_{Q^*}\|_{L^q(Q^*)}^q
 \le l^{-d}\int_{(Q^*)^2}|g(x)-g(y)|^q\dd x\dd y
 \le C h^{\beta q}[g]_{\beta,q;Q^*}^q .
\]
Both variables stay restricted to \(Q^*\); for \(q=\infty\), apply the essential difference quotient directly. Iterating the mean-zero bound \(n\) times and invoking the bounded overlap of \(Q^*\) and \((Q^*)^2\) establishes \eqref{eq:local} in every Sobolev case.

Third, for the Besov case, we establish an averaged-difference Whitney inequality on the open unit cube \(D=(0,1)^d\) (distinct from the decoder base and later degree cap). Fix \(0<c_0<1/(4K)\), let \(A(g)\) be the joint \(L^q(\dd x\dd u)\) norm of \(\Delta_u^K g(x)\) over \(\{|u|<c_0,\ x,x+Ku\in D\}\), and claim
\begin{equation}\label{eq:whit}
              \dist_{L^q(D)}(g,\PP_{<K})\le C A(g).
\end{equation}
To prove \eqref{eq:whit}, split \(D\) at its coordinate midpoints into \(2^d\) sub-boxes. On each sub-box pick a smooth nonnegative unit-mass kernel \(\eta\) compactly supported in the inward open orthant with \(|u|<c_0\), so that all \(x+ju\), \(0\le j\le K\), lie in \(D\) whenever \(x\) lies in that open sub-box. Define the smoothing operator on each sub-box by
\[
 Sg(x)=\sum_{j=1}^K(-1)^{j+1}\binom Kj
                    \int\eta(u)g(x+ju)\dd u .
\]
By the forward-difference identity and H\"older's inequality, \(\|g-Sg\|_q\le C A(g)\). After changing variables, each integral acts on the zero extension of \(g\) via a smooth kernel with bounded first derivatives in \(x\), so \(S\) maps bounded \(L^q\) sets into uniformly bounded equicontinuous families separately on the closed sub-boxes. By Arzel\`a--Ascoli, a common subsequence converges uniformly on all finitely many boxes and therefore in \(L^q\) (including \(q=\infty\), since box-boundary trace discrepancies have measure zero).

Now argue by contradiction: if \eqref{eq:whit} failed, subtracting nearly best polynomials and normalizing would produce a sequence with \(\|g_i\|_q\le2\), distance one from \(\PP_{<K}\), and \(A(g_i)\to0\). Compactness of \(S\) together with \(\|g_i-Sg_i\|_q\le C A(g_i)\) yields an \(L^q\) subsequential limit \(g\) still at distance one from \(\PP_{<K}\), yet \(A(g)=0\) because \(A\) is continuous by the triangle inequality and translation of each difference term. For every unit direction \(v\), pick nonzero shifts \(u\to0\) with \(u/|u|\to v\) from the full-measure set where \(\Delta_u^K g\) vanishes; transferring the difference to a compactly supported smooth test function, dividing by \(|u|^K\), and letting \(u\to0\) gives \((v\cdot\nabla)^K g=0\) distributionally. Equating coefficients as a polynomial in \(v\) kills all order-\(K\) distributional derivatives. Mollifying on interior cubes then gives polynomials of degree less than \(K\) by Taylor's formula; finite-dimensional closedness in local \(L^1\) and uniqueness on overlaps patch them into a single polynomial on \(D\), contradicting distance one.

Finally, rescaling \eqref{eq:whit} for finite \(q\) yields
\[
 e(Q^*)^q\le C l^{-d}\int_{|u|<c_0l}
       \int_{\{x\in Q^*:x+Ku\in Q^*\}}
                     |\Delta_u^K f(x)|^q\dd x\dd u .
\]
Summing over \(Q\) at the \emph{same} shift \(u\) before integrating, bounded overlap bounds the sum by \(C\omega_K(f,c_0 l)_q^q\). For \(q=\infty\), maximize over cells using Borel representatives: every fixed translation preserves null sets, so Fubini bounds the joint essential supremum in \((x,u)\) by the supremum over shifts of the \(x\)-essential suprema, and nonsingular affine rescalings preserve null sets as well. Monotonicity on \([t,2t]\) in the Besov integral (with the supremum for \(r=\infty\) and the \(L^q\) bound at large \(t\)) gives \(\omega_K(f,t)_q\le Ct^s\), completing the proof of \eqref{eq:local}.
\end{proof}

\subsection{One value per shared node}\label{sec:globalnode}

Because source functions need not admit pointwise evaluation, choose on each cell \(Q\) a best polynomial \(p_Q\in\PP_{<K}\) for \(f\) on \(Q\) (existing by finite dimensionality), assign each global node \(z\) the value \(p_{Q_z}(z)\) from one fixed incident cell \(Q_z\), and tensor-interpolate as in \Sref{sec:basis} to obtain \(I_\ell f\in S_\ell\). For any node \(z\) of cell \(Q\) and a best polynomial \(p_*\) on \(Q^*\), inclusion \(Q_z\subseteq Q^*\) (up to the boundary) and rescaled unit-cell polynomial norm equivalence give
\[
 |p_{Q_z}(z)-p_*(z)|
 \le C h^{-d/q}\|p_{Q_z}-p_*\|_{L^q(Q_z)}
 \le 2C h^{-d/q}e(Q^*).
\]
Since interpolation reproduces \(p_*\), taking the \(L^q(Q)\) norm cancels \(h^{-d/q}\) and yields \(\|f-I_\ell f\|_{L^q(Q)}\le C e(Q^*)\), using polynomial values only even when \(f\) has no continuous representative. By \Lref{lem:local},
\[
  \|f-I_\ell f\|_q\le C2^{-s\ell},\qquad
  \|D_\ell\|_q\le C2^{-s\ell}.
\]
As before, \(D_0=I_0f\) is controlled by the unit-ball bound. Applying \eqref{eq:basis}--\eqref{eq:expansion} to \(D_\ell\), assigning each node to one incident cell with its cellwise polynomial inverse estimate, and noting at most \(K_0\) nodes per cell yields
\begin{equation}\label{eq:coeff}
       \|c_\ell\|_{\ell^q}\le C h^{-d/q}\|D_\ell\|_q
                     \le C 2^{(d/q-s)\ell}.
\end{equation}
For \(p\le q\), unit volume gives \(\|D_\ell\|_p\le\|D_\ell\|_q\); for \(p>q\), support volume and bounded overlap give \(\|D_\ell\|_p\le C h^{d/p}\|c_\ell\|_{\ell^p}
\le C h^{d/p}\|c_\ell\|_{\ell^q}\). Hence in both cases
\begin{equation}\label{eq:tail}
        \|D_\ell\|_p\le C2^{-\gamma\ell},\qquad
        \left\|f-\sum_{\ell=0}^L D_\ell\right\|_p\le C2^{-\gamma L}.
\end{equation}
The series converges in \(L^p\), and uniqueness of limits in measure identifies its sum with \(f\); for \(p=\infty\), differences of continuous partial sums have equal essential and closed-cube suprema, yielding uniform convergence to the unique continuous representative.

\section{Evaluation and cost of a complete stage}\label{app:walk}

We first prove the zero-preserving multiplication primitive of Section~\ref{main:upper}, then build the single-level prefix-tree evaluator and complete the H\"older, Sobolev, and Besov upper bounds of \Tref{thm:rate}.

\begin{namedproof}{Proof of Lemma~\ref{lm:mult}}
For $x\in[0,A]$, start at $Q=z=x,\ a'=A$ and repeat $b'$ times, in order,
\begin{equation}\label{eq:square}
 z\gets\tfrac12\min(z,a'-z),\qquad Q\gets Q-z,\qquad a'\gets a'/4.
\end{equation}
By induction on its two linear branches, the tent subtracted at iteration $j$ has height $A4^{-j}$ on each prior dyadic interval, matching the midpoint error of the chord of $x^2/A$. Hence $Q_{b'}$ interpolates that square at spacing $A2^{-b'}$ with error in $[0,A4^{-b'-1}]$. Halving first, set $M=Q_{b'}(|u/2+v/2|)-Q_{b'}(|u/2-v/2|)$; both outputs lie in $[0,A]$ and coincide whenever either operand vanishes. This moving-scale construction uses the interpolation idea of \citet{Yarotsky}.
\end{namedproof}

\subsection{A level evaluation with a single change of scale}\label{sec:leaf}

To evaluate one detail level without paying address length per active node, we walk the tree of shared binary prefixes: descending an edge subtracts a dyadic step on each coordinate whose next bit is one, and ascending reverses those shifts without a stack since the instruction word fixes the itinerary. A single power-of-two input scaling bounds all products and partial sums before exact restoration by doubling.

We formalize this evaluator in generality covering \Sref{sec:sparse}, where \eqref{eq:cinfty} fails. Fix a level and power-of-two step \(H>0\), set \(n_i=\trunc(c_{\ell i}/H)\) toward zero, and retain only nonzero integers. Encode each coordinate address in \(B_\ell=\ell+\log_2 R+1\) bits (including a leading right-endpoint bit); reading one bit per axis per depth yields a tree with at most \(2^d\) children per node. Let \(\mathcal T\) be the union of all retained paths, with \(|\mathcal T|\) vertices.

\begin{lemma}[Cost per level]\leavevmode\phantomsection\label{lem:level}%
There is a sequential computation of \(\widehat D_\ell=\sum_i w_i\)
with \(w_i=0\) when \(n_i=0\), satisfying
\begin{align}
 |c_{\ell i}\psi_{\ell i}-w_i|
   &\le \tfrac54\min\{H,|c_{\ell i}|\},&
 |w_i|&\le |c_{\ell i}|,&
 \psi_{\ell i}(x)=0&\ \Longrightarrow\ w_i(x)=0 .
 \label{eq:perterm}
\end{align}
The input slots are restored exactly. The elementary operation count is at most
\begin{equation}\label{eq:levelcost}
 C_{d,R}\left(1+\ell+|\log_2 H|+|\mathcal T|+
          \sum_{n_i\ne0}(1+\log_2 |n_i|)\right).
\end{equation}
Before restoring the scale of the level sum, all local work values have
absolute value at most \(4\). The restored value is bounded by
\(K_0\max_i|c_{\ell i}|\).
\end{lemma}

\begin{proof}
An empty level returns zero immediately. Otherwise, choose the largest power of two \(\kappa=2^{-w}\) not exceeding \(1/(16K_0\max_i|n_i|)\) and set \(A=\kappa h\). Form \(\kappa,A,A/R\) by halving the constant one, and halve each of the \(d\) input slots \(w\) times so they hold \(\kappa(1+x_j)\). Now execute a stackless depth-first walk on \(\mathcal T\) (whose itinerary is hardcoded in the instruction word), starting at step size \(2\kappa\): on descending an edge, halve the step and subtract it from each coordinate whose next address bit is one; on ascending, add the step back before doubling it.

After \(u\) descents corresponding to prefix integer \(p_u\), coordinate slot \(j\) holds \(\kappa(1+x_j-2^{1-u}p_u)\) since \(p_{u+1}=2p_u+\text{next bit}\), with every prefix position remaining in \([0,1]\). At a leaf the step equals \(A/R\) and the slot holds
\[
              X_j=\kappa(1+x_j-z_{i_j}).
\]
Upon returning to the root, \(w\) doublings restore all shifted input slots exactly; all non-walk setup and restoration cost \(O_{d,R}(1+w+\ell)\).

At each visited leaf, form \(\min(A,|X_j-\kappa|)\) at a cell vertex and \(\clip_{[0,A]}(X_j-\kappa+a_j A/R)\) at an interior node; subtracting \(b'A/R\) for each Lagrange factor index \(b'\ne a_j\) in \(\{0,\ldots,R\}\) (via at most \(R\) repeated additions) yields the \(A\)-scaled factors of \eqref{eq:basis}. Choose the smallest multiplication precision \(b\ge0\) with \(4^b\ge dR|n_i|\) (distinct from the factor index and from the bias and short-bit symbols elsewhere). Starting from \(P=A\), multiply sequentially by all \(dR\) factors using \(M_{A,b}\). Every partial product remains in \([-A,A]\); normalized by \(A\), each step amplifies prior error by at most one and adds at most \(4^{-b-1}\), giving
\[
       |P/A-\psi_{\ell i}|\le dR4^{-b-1}\le 1/(4|n_i|).
\]
Crucially, exact zero preservation in Lemma~\ref{lm:mult} guarantees that any zero factor forces the current and every subsequent product to vanish regardless of earlier rounding errors.

Next, form the integer multiple \(|n_i|P\) from the binary bits of \(|n_i|\) (most to least significant) by starting at zero, doubling, and adding \(P\) on one bits, then apply the sign of \(n_i\) by swapping the signed pair's parts. Every intermediate multiple has modulus at most \(|n_i|A\le h/(16K_0)\). By exact zero preservation and the pointwise support count \eqref{eq:expansion}, any partial leaf sum has modulus at most \(h/16\) regardless of how many leaves are visited. All local operands (including both square-rule arguments, shifted inputs at most two, and offsets at most one) therefore remain bounded in modulus by four.

Finally, shift the entire level sum by the power of two \(H/A\) in at most \(|\log_2 H|+w+\ell\) elementary shifts, keeping every intermediate value between the smaller and larger endpoint magnitudes. Each retained term equals \(w_i=Hn_iP/A\), so \(|Hn_i|\le|c_{\ell i}|\) yields the second bound of \eqref{eq:perterm}. Approximation error is at most \(H+H/4\) for retained terms and at most \(|c_{\ell i}|\) for dropped ones, while the pointwise support bound yields the restored magnitude limit \(K_0\max_i|c_{\ell i}|\). Since each leaf costs \(O_{d,R}(1+\log_2|n_i|)\), every tree edge is traversed twice, and \(w\) is bounded by a constant depending on \(d,R\) plus the maximum bit length, the operation budget \eqref{eq:levelcost} follows.
\end{proof}

\subsection{Completing the H\"older upper bound}\label{sec:denseclose}

Shrinking quantization steps geometrically toward coarser levels bounds total stage error by a dyadic safety margin; subtracting that margin before taking a running maximum keeps the visible output valid throughout subsequent stages.

\begin{namedproof}{Proof of the upper bound in \Tref{thm:rate}}
Work one component at a time on \(F=(1+f)/2\) (so \(0\le F\le1\)) and expand \(F/B_0\) via \eqref{eq:expansion} for a sufficiently large fixed power of two \(B_0\). By \eqref{eq:taylor} and \eqref{eq:cinfty}, choosing \(B_0\) uniformly on the ball ensures
\[
 K_0\sum_{\ell\ge0}\max_i|c_{\ell i}|\le\tfrac12,\qquad
 \|F/B_0-I_J(F/B_0)\|_\infty\le\tfrac12\,2^{-sJ}.
\]
At stage \(J=1,2,\ldots\), recompute levels \(0\) through \(J\) with \(E=2^{-sJ}\) and \(H_\ell\) the largest power of two at most \(\eps_0 E2^{-(J-\ell)}\) for a small fixed \(\eps_0>0\). By \eqref{eq:perterm} and exact support, level \(\ell\) has error at most \((5/4)K_0H_\ell\), summing to at most \(E/2\) by choice of \(\eps_0\). The computed sum \(H_*\) thus obeys
\[
  |H_*-F/B_0|\le E\le\eta_J,\qquad
  \eta_J=2^{-\lfloor sJ\rfloor}<2E .
\]

Because all level sums and partial totals stay bounded by \(1/2\), forming \(\eta_J\) by halving one and setting \(P=B_0\rho(H_*-\eta_J)\) (doubling only after the positive part) keeps every work value within modulus four and yields
\begin{equation}\label{eq:publish}
 0\le P\le F,\qquad 0\le F-P\le2B_0\eta_J.
\end{equation}
Updating the current output \(Y\) by a running maximum with this candidate (\Lref{lem:compiler}\ref{it:fixed}) and reading out \(2Y-1\) ensures every update either improves or preserves the estimate pointwise.

For the step count, even full trees at each level have \(O_{d,R}(2^{d\ell})\) nodes and tree size, and \eqref{eq:cinfty} gives
\[
       |n_i|\le C\,2^{(s+1)(J-\ell)} .
\]
Summing all \(k\) components, scales, shifts, alignment delays, and updates bounds total stage work via a geometrically weighted arithmetic progression:
\begin{equation}\label{eq:densecost}
 C\left((1+J)^2+
       \sum_{\ell=0}^J2^{d\ell}(1+J-\ell)\right)\le C'2^{dJ}.
\end{equation}
In particular, the finest level---with the most addresses---needs only bounded effort per address.

Pad each stage with idle instructions to a fixed integer multiple of \(2^{dJ}\) and concatenate their words; the times \(T_J\) by which stage \(J\) finishes updating all coordinates obey \(T_J\le C2^{dJ}\). For \(T_J\le t<T_{J+1}\), monotonicity and \eqref{eq:publish} yield error at most \(4B_0\eta_J\) while \(1+t\le T_{J+1}\le C2^{d(J+1)}\), establishing the rate (before \(T_1\), error is at most two). Coefficient and state assertions follow from \Lref{lem:compiler}\ref{it:fixed}.
\end{namedproof}

\subsection{Strictly embedded Sobolev and Besov balls}\label{sec:sparse}

Extending \Sref{sec:leaf} to Sobolev and Besov balls requires two modifications. First, because targets are equivalence classes without pointwise grid values, we use the overlapping-cube polynomial nodes of \Sref{sec:globalnode}. Second, when \(p>q\), the \(L^p\) tail at level \(J\) alone is too large while visiting every site down to the deeper cutoff would break the \(O(2^{dJ})\) budget, so we traverse only significant fine-level coefficients along shared address prefixes.

\subsection{Paying for the significant fine coefficients}\label{sec:fine}

At stage \(J\ge1\), set
\[
   N=2^{dJ},\qquad E=2^{-sJ},\qquad L=\lceil sJ/\gamma\rceil .
\]
Then \eqref{eq:tail} bounds the tail by \(O(E)\), with \(L=J\) whenever \(p\le q\). When \(p>q\), fix a slope \(\lambda\) satisfying
\begin{equation}\label{eq:lambda}
 \frac d q-s<\lambda<
 \begin{cases}
     sq/(p-q), &p<\infty,\\
     0, &p=\infty.
 \end{cases}
\end{equation}
This interval is nonempty precisely under \eqref{eq:strict} in that case. Define \(H_\ell\) by rounding down to a power of two:
\begin{equation}\label{eq:steps}
  E\,\begin{cases}
       2^{-(J-\ell)},&0\le\ell\le J,\\
       2^{\lambda(\ell-J)},&J<\ell\le L .
      \end{cases}
\end{equation}
Run \Lref{lem:level} separately per level and component. For \(p>q\), the lower endpoint of \eqref{eq:lambda} keeps retained counts and bit costs summable relative to \(N\), while the upper endpoint keeps errors summable relative to \(E\) (with fine steps decreasing up to dyadic rounding when \(p=\infty>q\)).

\para{Error}
Dense levels \(\ell\le J\) contribute pointwise error at most \((5/4)K_0 H_\ell\), summing to \(O(E)\). At sparse levels \(j=\ell-J>0\) with finite \(p>q\), combining \(\min(H,|c|)^p\le H^{p-q}|c|^q\) with the support bound of \eqref{eq:perterm} gives
\begin{align*}
 \|\widehat D_\ell-D_\ell\|_p^p
 &\le C h^d H_\ell^{p-q}\sum_i |c_{\ell i}|^q\\
 &\le C E^p 2^{-[sq-\lambda(p-q)]j}.
\end{align*}
Taking \(p\)-th roots produces a summable geometric sequence; for \(p=\infty>q\), the pointwise bound \(CE2^{\lambda j}\) is likewise summable. Including the tail past \(L\), total error is \(O(E)\).

\para{Coefficient costs}
Level \(\ell\) has \(V_\ell=(R2^\ell+1)^d\) possible coefficients, whose mean modulus is at most \(V_\ell^{-1/q}\|c_\ell\|_{\ell^q}\le C2^{-s\ell}\) by \eqref{eq:coeff}. On dense levels \(\ell\le J\), concavity of the logarithm yields
\[
 \frac{1}{V_\ell}\sum_i\log_2(1+|n_i|)
 \le\log_2\!\left(1+C2^{(s+1)(J-\ell)}\right)
 \le C'(1+J-\ell).
\]
Full trees thus cost \(O(N)\) as in \eqref{eq:densecost}. On sparse levels \(\ell=J+j>J\) (here \(q\) is finite), the count \(M_\ell\) of nonzero integers obeys
\begin{equation}\label{eq:sparsity}
 M_\ell\le\sum_i |n_i|^q
 \le H_\ell^{-q}\sum_i |c_{\ell i}|^q
 \le C N 2^{-\eta j},\qquad \eta=q(s+\lambda)-d>0 .
\end{equation}
Since \(1+\log_2 |n_i|\) is at most \(C |n_i|^q\) for nonzero integers, \eqref{eq:sparsity} controls both retained counts and bit lengths.

\para{Address costs}
Depth \(a\) holds at most \(\min(2^{da},M_\ell)\) visited vertices. Writing \(V=2^{d B_\ell}\) and \(M'=M_\ell>0\), and splitting when \(2^{da}\) first reaches \(M'\), gives
\[
    |\mathcal T|\le\sum_{a=0}^{B_\ell}\min(2^{da},M')
       \le C_d M'\big(1+\ln(V/M')\big).
\]
Because the right side increases in \(M'\) up to \(V\), substituting \(\min(V,CN2^{-\eta j})\) from \eqref{eq:sparsity} and using \(V\asymp_{d,R}N2^{dj}\) bounds the tree cost by \(C' N(1+j)2^{-\eta j}\) (empty trees cost no walk). Summing \(1+\ell+|\log_2 H_\ell|\) from \eqref{eq:levelcost} over \(L=O(J)\) levels adds only \(O((1+J)^2)=O(N)\), so the full stage takes \(O(N)\) operations.

\begin{namedproof}{Completion of the upper bound in \Tref{thm:rate}}
We first verify the range condition required by \Lref{lem:compiler}\ref{it:var}. Local work in \Lref{lem:level} stays within modulus four; by \eqref{eq:perterm}, bounded overlap, and \eqref{eq:coeff}, each restored level sum has modulus at most \(C_0 2^{(d/q-s)\ell}\), with intermediate rescaling shifts staying between endpoint magnitudes. Hence every logical value---including partial stage sums and published results---lies within modulus
\begin{equation}\label{eq:scale}
 C_1\left(1+\sum_{\ell=0}^{L}2^{(d/q-s)\ell}\right),
\end{equation}
for a class-dependent constant \(C_1\ge\max(4,C_0)\). Because \eqref{eq:scale} is nondecreasing, it also covers values held from earlier stages. Doubling the scale before stage \(J\) until it reaches or exceeds \eqref{eq:scale} takes \(O(1+J)\) extra steps without altering the readout, so \Lref{lem:compiler}\ref{it:var} bounds all physical states across the stage.

Pad stages to lengths \(C_2 2^{dJ}\) for a fixed sufficiently large integer \(C_2\) and concatenate the words. Between completion of stage \(J\ge0\) (stage zero being the initial zero vector) and completion of stage \(J+1\), every output coordinate holds a finished estimate from one of those two stages; pointwise, the maximum error across components is bounded by the sum of the two full-vector maximum errors. Each full vector has \(L^p\) error \(O_k(2^{-sJ})\) by the scalar bounds, so the triangle inequality and \(1+t\le C2^{d(J+1)}\) give the all-time rate (before stage one finishes, the initial zero vector has uniformly bounded error by \eqref{eq:tail} and the \(D_0\) bound).

Finally, at stage \(J\ge2\) we have \(1+t\gtrsim 2^{d(J-1)}\). Since \eqref{eq:scale} grows at most exponentially in \(J\) and stays bounded for \(s>d/q\), and all states (including the decoder) stay within a fixed multiple of this scale or its initial value, the claimed state growth follows.
\end{namedproof}

\section{Sharp state growth on Besov balls}\label{app:state}
This appendix proves Proposition~\ref{pr:state}, showing that the state-growth envelope $G(t)$ on strictly embedded $B^s_{q,\infty}$ balls with $q<\infty$ is both achievable (via offline coefficient clipping whenever $p<q$ and $s<d/q$) and unavoidable (via radial power and logarithmic singularities) for any fixed network attaining the optimal all-time rate $(1+t)^{-s/d}$.

\begin{namedproof}{Proof of Proposition~\ref{pr:state}}
For achievability, the regime depends on how $s$ compares with $d/q$ and how $p$ compares with $q$. When $s>d/q$, the scale bound \eqref{eq:scale} is uniformly bounded across all stages; at the critical line $s=d/q$, it grows as $O(1+J)$; and when $s<d/q$ with $p\ge q$, we have $\delta=\gamma$, so \eqref{eq:scale} gives $O(2^{a_* L})$ with $L=\lceil sJ/\delta\rceil$. Because prior stages are padded, these bounds remain valid at every step, including steps preparing stage $J$.

The delicate case is $s<d/q$ and $p<q$, where the nonnegative gap yields $\gamma=s$ and stage cutoff $L=J$, while the signed exponent satisfies $\delta>s$. To avoid overshoot beyond the optimal range, set $L_*=\lceil sJ/\delta\rceil\le J$, fix $0<\mu<sq/(q-p)$, and at each level $\ell=L_*+j$ ($j\ge0$) clip every coefficient offline in magnitude to the geometrically decaying cap
\[
 M_\ell=2^{a_*L_*}2^{-\mu j}
\]
(distinct from the retained counts of Appendix~\ref{app:walk}) before encoding the instruction word; clipping only shrinks quantized integer sizes and retained prefix paths. By bounded pointwise overlap, support volume, and the coefficient estimate \eqref{eq:coeff}, the clipping residual $r_\ell$ at level $\ell$ obeys
\begin{align*}
 \|r_\ell\|_p^p
 &\le C2^{-d\ell}\sum_{|c_{\ell i}|>M_\ell}|c_{\ell i}|^p
 \le C2^{-d\ell}M_\ell^{p-q}2^{(d-sq)\ell}\\
 &= C2^{-p\delta L_*}2^{-[sq-\mu(q-p)]j}.
\end{align*}
Here we used $\delta=d/p-a_*$. Summing the $p$-th roots over $j\ge0$ gives $\sum_\ell\|r_\ell\|_p\le C2^{-sJ}$, while the dense quantization error bound applies unchanged to the clipped coefficients. By \eqref{eq:perterm} for partial sums, the scales below $L_*$ and the caps from $L_*$ onward both sum to $O(2^{a_* L_*})$. Replacing \eqref{eq:scale} by a sufficiently large fixed multiple of $1+2^{a_* L_*}$ remains nondecreasing in $J$, takes only $O(1+J)$ scale doublings to reach, and yields the claimed state bound.

For necessity, a lower bound of one on $1+\sup_x\|z_t(x)\|_\infty$ is automatic; otherwise $p<\infty$ and $s\le d/q$. Writing $|x-x_0|$ for Euclidean distance to the cube midpoint $x_0$, define the target up to a positive normalizing factor by
\[
 f(x)=|x-x_0|^{-a_*}\quad(a_*>0),\qquad
 f(x)=\log(1/|x-x_0|)\quad(a_*=0)
\]
in the first output component (with any value at $x_0$) and zero in the remaining components. Both functions lie in $L^q$ because $qa_*<d$. Substituting $x=x_0+|u|z$ for $u\ne0$ turns the order-$K$ forward difference into $|u|^{-a_*}$ times the unit-direction difference of the origin-centered function (canceling the additive constant in the logarithmic case). Its $L^q(\R^d)$ norm is uniformly bounded: on $|z|\le2K+1$ by local integrability of $q$-th powers of finitely many translates, and outside that ball by integrating the $K$-th directional derivative, which is bounded by $C|z|^{-K-a_*}$ along the difference segments (integrable since $(K+a_*)q>d$). Restricting to admissible cube shifts gives $\|\Delta_u^K f\|_q\le C|u|^{d/q-a_*}=C|u|^s$, so a fixed positive scaling places $f$ inside the unit ball of $B^s_{q,\infty}$.

Finally, set $M=1+\|y_t\|_\infty$. In the power case $a_*>0$, the normalized target exceeds $2M$ on a punctured ball around $x_0$ of radius $c M^{-1/a_*}$, forcing $e_p\ge c' M^{1-d/(pa_*)}=c'M^{-\delta/a_*}$. In the logarithmic case $a_*=0$, a punctured ball of radius $c\exp(-CM)$ forces $e_p\ge c'\exp(-C'M)$. Combining the assumed approximation rate with $M\le C_\theta(1+\sup_x\|z_t(x)\|_\infty)$ from the fixed affine readout completes the proof.
\end{namedproof}

\section{Packing, hard targets, and finite codebooks}\label{app:hard}
\subsection{A packing that also works for finite \texorpdfstring{\(p\)}{p}}\label{app:packing}

We first prove the sign-pattern bound of Lemma~\ref{lem:sign} by enumerating activation masks and applying the Goldberg--Jerrum polynomial sign-table bound, and then convert it into the worst-case rate converse of \Tref{thm:rate}.

\begin{namedproof}{Proof of Lemma~\ref{lem:sign}}
The fixed-width network has \(P=md+m^2+2m+km+k\) real parameters. For each input point and each time \(t\) (up to \(T\)), enumerate all binary activation masks across the \(t+1\) ReLU layers (including initialization). With an activation mask fixed, every preactivation and every final output minus a threshold is a polynomial in the network parameters of degree at most \(t+2\): by induction, each application of \(W\) raises parameter degree by at most one, and the affine readout adds at most one. Across all \(N\) inputs, \(T+1\) times, and activation masks, the total number of polynomials is at most
\[
       S=N(T+1)\big(m(T+1)+Q\big)2^{m(T+1)} .
\]
Pad with constant polynomials to \(S'=\max(P,S)\) if needed. Including zero signs, \citet[Corollary 2.1]{GJ} bounds the number of realizable sign tables by \((8e(T+2)S'/P)^P\). Treating zero preactivations as inactive, each sign table determines every true activation path and hence every threshold comparison, leaving at most \(T+1\) choices of the common readout time per sign table. Taking base-2 logarithms proves \eqref{eq:sign}; the factor \(T+1\) uses the common stopping time explicitly.
\end{namedproof}

The rate converse combines \Lref{lem:sign} with a finite-\(p\) bump packing related to \citet[Theorem 22]{JMLR:v24:23-0025}. While uniform error directly controls bump signs on every plateau, for finite \(p\) we fix each target's approximating network and stopping time \emph{before} selecting one common set of sample points that works for at least half the targets, avoiding any translation-invariance assumption.

\begin{namedproof}{Lower bounds in \Tref{thm:rate}}
Take a smooth bump \(\psi\in C^\infty_c((0,1)^d)\) valued in \([0,1]\) and identically equal to one on a plateau of volume \(v>0\). Partition the unit cube into \(N=n^d\) subcubes (\(n\ge1\)) and define
\[
 u_\beta(x)=n^{-s}\sum_{i\in\{0,\ldots,n-1\}^d}
                 \beta_i\psi(nx-i),\qquad \beta_i\in\{-1,1\}.
\]
Because cell supports are disjoint, every order-\(j\) derivative of the zero extension has sup norm at most \(C_j n^{j-s}\), yielding the integer Sobolev and \(C^{s-1,1}\) norm bounds for integer \(s\). For nonintegral \(s=m_0+\sigma\) (\(0<\sigma<1\)), order-\(m_0\) derivative increments at displacement \(u\) are at most \(C n^{-\sigma}\min(1,n|u|)\), giving the top H\"older and \(q=\infty\) difference-quotient bounds; for finite \(q\), the difference-quotient integral satisfies
\[
        C n^{-\sigma q}\int_0^\infty
           \min(1,nr)^q r^{-1-\sigma q}\dd r\le C'.
\]
For Besov norms, combining the sup bound with \(K\) integrations of the directional derivative yields \(\omega_K(u_\beta,t)_q\le C n^{-s}\min(1,(nt)^K)\); splitting the norm integral at \(1/n\) gives a uniform bound because \(K>s\), with the same bound for the supremum in \(t\). In every class, a fixed constant \(a_{\mathrm b}>0\) therefore places \(a_{\mathrm b}u_\beta\) in the unit ball uniformly over all \(n,\beta\); put this function in the first output coordinate and zero in all remaining coordinates.

Suppose for contradiction that every one of the \(2^N\) targets admitted error strictly below \(c_*a_{\mathrm b}n^{-s}\). For each sign string \(\beta\), first fix a network and a common time \(t\le T\) achieving that error; only then draw one independent uniform point inside each rescaled plateau, using the same random sample across all strings. Any misclassified sign relative to threshold zero incurs absolute error at least \(a_{\mathrm b}n^{-s}\). For finite \(p\), each plateau has volume \(v/N\), so the expected number of sign errors for a fixed string is at most
\[
       \frac N v
       \frac{\|y_{t,1}-a_{\mathrm b}u_\beta\|_p^p}{(a_{\mathrm b} n^{-s})^p}
       \le \frac{Nc_*^p}{v}\le\frac N{16}
\]
for sufficiently small \(c_*\); for \(p=\infty\) and \(c_*<1\), almost surely no errors occur. By Markov's inequality and averaging over the finite set of \(2^N\) strings, there exists a single \emph{common} sample placing at least half the strings within Hamming distance \(N/8\) of realizable sign vectors, without making any pointwise inference from an \(L^p\) norm.

For \(0<u<1/2\), at most \(2^{Nh_2(u)}\) binary strings lie within Hamming distance \(Nu\) of any given string, where \(h_2(u)=-u\log_2 u-(1-u)\log_2(1-u)\), because every term \(j\le Nu\) in the binomial expansion of \((u+1-u)^N\) carries weight at least \(u^{Nu}(1-u)^{N-Nu}\). Consequently,
\[
              2^{N-1}\le\Pi\,2^{Nh_2(1/8)}.
\]
Since \(h_2(1/8)<1\), this contradicts \Lref{lem:sign} with \(Q=1\) once \(n=\lceil(C_*(T+1))^{1/d}\rceil\) for sufficiently large \(C_*\). The resulting lower bound \(c_*a_{\mathrm b}n^{-s}\) is at least \(c_m(1+T)^{-s/d}\).
\end{namedproof}

\subsection{Hardness at all sufficiently large budgets}
To strengthen the worst-case rate converse of Appendix~\ref{app:packing} into a single target hard across every large budget and every fixed width, we sum independent bump families across dyadic resolutions and condition on all levels except one.

\begin{namedproof}{Proof of Corollary~\ref{cor:hard}}
Draw independent fair signs across all cells and dyadic levels, writing $u_j$ for the bump sum $u_\beta$ of Appendix~\ref{app:packing} at resolution $n_j=2^j$. Place in the first output component (and zero elsewhere) the random series
\[
 f=a\sum_{j\ge1}w_j u_j
\]
with $w_j=1$ for the first assertion and $w_j=j^{-1-\eps}$ for the second; the series converges uniformly in every case. For any positive summable weights, the single-level norm bounds of Appendix~\ref{app:packing} and the triangle inequality verify membership in the unit ball for small $a$. For $w_j=1$ and nonintegral $s=a_0+\alpha$ ($0<\alpha<1$), derivatives through order $a_0$ converge uniformly, and splitting the sum at $2^j|u|=1$ bounds top increments by $C\sum_j 2^{-\alpha j}\min(1,2^j|u|)\le C'|u|^\alpha$. For $B^s_{q,\infty}$ with constant weights, the same split gives
\[
 \omega_K(f,h)_q\le C a\sum_j 2^{-sj}\min(1,(2^jh)^K)\le C'a h^s
\]
because $K>s$. Thus one deterministic choice of $a>0$ places $f$ in the unit ball uniformly over all sign realizations.

Now fix a width $m$, set $T_j=\lfloor\eta_m 2^{jd}\rfloor$ with $\eta_m>0$ sufficiently small, and condition on all levels except level $j$; their sum (including the factor $a$) is a fixed continuous function $g$. Call a level-$j$ sign string successful if some width-$m$ network at some common time $t\le T_j$ attains $L^1$ error strictly below $c_* a w_j 2^{-sj}$. This event is measurable: at each finite time the error is continuous in the parameters by uniform convergence on compact input sets as the parameters converge, so rational parameter vectors suffice for the strict inequality, while $f$ depends measurably on the sign sequence by uniform convergence.

Apply the plateau-sampling argument of Appendix~\ref{app:packing} to the successful level-$j$ strings alone, fixing their competitors before drawing one common sample point per plateau and comparing the readout to the shared shifted threshold $g(x_i)$ at each sample $x_i$. With $N=2^{jd}$, \eqref{eq:sign} bounds the conditional success probability by
\[
 2^{1-(1-h_2(1/8))N+C_{d,k,m}(2+T_j+\log_2(N+1))}
 \le 2^{-cN}
\]
for all sufficiently large $j$, independently of the other levels and summably across $j$. By Borel--Cantelli and a countable intersection over all widths $m$, a single realization fails to be successful for all sufficiently large $j$ at every fixed width $m$. Given any large budget $T$, choose the first $j$ with $T_j\ge T$; then $2^{jd}\asymp_m T$, $j\asymp_m\log(2+T)$, and the budget-$T$ error is no smaller than at $T_j$. On the unit cube, this $L^1$ lower bound implies all stated $L^p$ lower bounds.
\end{namedproof}

\subsection{Finite-codebook bounds}
Finally, we record the short proof of Proposition~\ref{pr:bits} from Section~\ref{sec:lower}.

\begin{namedproof}{Proof of Proposition~\ref{pr:bits}}
For the upper bound, keep the first $\lfloor B/\log_2 D\rfloor$ digits of the infinite program word and append zeros; since each digit takes at most $D$ values, this yields a codebook of size at most $2^B$. By Remark~\ref{rem:prefix} (Appendix~\ref{app:workspace}), all actions through the truncation point match those of the uncut program. Because two idle symbols follow every active symbol, any pending update finishes identically within two steps and all visible readout values persist thereafter, covering cuts that fall inside a stage. For the prescribed-time converse, combine the time lower bound of Theorem~\ref{thm:rate} with the bump packing of Appendix~\ref{app:packing}, using $\Pi\le2^B$ and taking $n^d$ to be a sufficiently large multiple of $1+B$.
\end{namedproof}

\section{Fixed-point arithmetic and matching lower bounds}\label{app:precision}
This appendix proves Theorem~\ref{thm:fixed}: first for uniform $B$-bit precision, next for the mixed $(B,b)$ format on \ho\ balls, and finally for the matching rounded lower bounds (including the coupled $(K_j,V_j)$ oscillation recursion summarized in Section~\ref{sec:lower}). At precision $r$, stored numbers are multiples of $2^{-r}$, and all parameters (including the readout) lie on their assigned grids; model bounds, dimensions, and clipping ranges chosen uniformly over the ball are fixed before selecting a target. Integer bits for the states cost $O(\log(2+B))$ in the polynomial-range case and $O(1)$ in the constant-range case. Each dot product accumulates exactly using the sum of the operand fractional lengths plus enough integer guard bits for the row sum, retaining only the specified precision between steps.

\subsection{One precision for the entire network}
Let $D$ denote the appropriate decoder base, set $N=\lfloor c_0 B\rfloor$ with $c_0\log_2 D\le1$, and keep the first $N$ digits padded with zeros. Then
\[
 P_0=\Lambda_0\sum_{j=0}^{N-1}2\sigma_j D^{-j-1},\qquad \Lambda_0\in\{1,16\}
\]
lies on the $B$-bit grid. Because the decoder \eqref{eq:decode} uses only integer coefficients, all of its rows remain exact and issue the intended symbols even across scale changes; at time $N$, the tail and all its threshold coordinates vanish. In exact arithmetic, this truncated computation's readout matches the full one through $N$ and also at $N+1$: a new publication issued at $N$ would first affect the output at $N+2$, doubling the scale has no immediate effect on the output, and a publication issued at $N-1$ takes effect at $N+1$, by which time all pulses from the prefix have acted.

For the high-order and variable-scale constructions, compare the rounded and exact trajectories of the \emph{same truncated program}. Through $N+2$, choose $R_B$ larger by at least two than the exact coordinate bounds of Appendices~\ref{app:compiler} and~\ref{app:walk} (including the readout and the whole clock); these bounds persist with a zero tail because decoder coordinates are bounded in terms of the scale alone, giving the asserted range order. Since clipping and ReLU are nonexpansive and each rounding costs at most $2^{-B}$, the maximum state discrepancy obeys
\[
 \Delta_0\le C2^{-B},\qquad
 \Delta_{t+1}\le m M_0\Delta_t+2^{-B}.
\]
Hence the readout discrepancy is at most $L^{t+2}2^{-B}$ for a fixed $L>1$. Taking $c_0\log_2 L<1/2$ bounds it by $O(2^{-B/2})$ uniformly in $x$ through $N+2$; for finite $p$, applying the triangle inequality to the two readouts and the target needs no pointwise target values.

Once the prefix ends, the final readout persists without drift. For large $B$, the data discrepancy stays below $1/4$, so after stopping, the fixed penalty $32$ (or variable penalty $4\Lambda$) strictly dominates every inactive gate argument, including both output pulses. Once pending pulses act, data registers are merely copied or rotated while the clock evolves exactly on integers; the maximum readout stays fixed by \eqref{eq:maxclock} with zero candidate, and the signed readout stays fixed by \eqref{eq:overwrite} with constant scale. Both identities use grid-preserving additions and subtractions, keeping rotations and clock phases inside the same bounds with no later discrepancy growth. Since $1+N\asymp1+B$, \eqref{eq:rounded} follows for these constructions; the low-order case follows from the next subsection with $b=B$, and boundedly many small $B$ are covered by a zero network after increasing the rate constant.

\subsection{Only one long coordinate for H\"older targets}
Use the fixed-scale decoder ($D=16$ for the rotating array, $D=32$ for the cones) and $N=\lfloor B/\log_2 D\rfloor$, letting $P$ be the long coordinate. At $v=DP=2\sigma_t+p_{t+1}$, the two stored thresholds obey
\[
 Q_b(\rho(v-2l+1))-Q_b(\rho(v-2l))=\one_{\{\sigma_t\ge l\}}.
\]
Below the threshold both terms vanish; otherwise rounding commutes with integer translation. Thus $P'=DP-2\sum_l J_l$ stays exact on its long grid. Critically, the next threshold rows substitute this exact old-state expression for $P'$ into their preactivations before clipping and flooring separately to the short grid, recovering the displayed difference at the next step without ever rounding $P'$ to $b$ bits first. Only shifts and integer offsets read the long word; all other rows receive $P$'s information solely through these exact differences. Padding stage $j$ (cones) to $C_0 2^{dj}$ steps or stage $J$ (high-order) to $C_0 2^{dJ}$ steps with $C_0$ fixed and sufficiently large bounds every started stage index by $C_1+d^{-1}\log_2(2+B)$.

\head{Low orders.}
In \eqref{eq:cones} replace the height rule by $(\lfloor F(q)/H\rfloor-2)_+$; adjacent height increments still have modulus at most one, and at the rounded input $x'=Q_b x$ each positive cone lies below $F(x')-H$. Whenever $j+1\le b$, we have $\|x'-x\|_\infty\le h$ and $|F(x')-F(x)|\le H$, so every candidate remains a lower bound at the true input while the extra unit and input displacement cost at most $2H$, giving error $O(2^{-sj})$. All heights, input shifts, distances, and pulse values (including $h/2$) lie on the short grid; inactive gates in \eqref{eq:lowpulses} vanish exactly, and \eqref{eq:lowdata} and the clock use grid-preserving updates. This verifies the rounded implementation also at equality in a gate bound.

Although the second unit of slack simplifies the error estimate, the original one-unit rule also suffices on these nested grids: since $r=\|x'-q\|_\infty$ is a multiple of $2^{-b}$,
\[
 \|x-q\|_\infty<r+2^{-b}\le (\lfloor r/h\rfloor+1)h .
\]
Splitting the segment gives $F(q)-F(x)\le (1+\lfloor r/h\rfloor)H$, which the original unit of slack and distance penalty $(H/h)\|x'-q\|_1$ already cover whenever the cone is positive.

\head{Depth of a dyadic number.}
For $s>1$, call the least integer $r\ge0$ with $2^rv\in\Z$ the depth of $v$. If the input slots have depth at most $r$, exact execution of the stage in Section~\ref{sec:denseclose} keeps current-stage data at depth at most
\begin{equation}\label{eq:depth}
 r+C_2(J+1)
\end{equation}
for a smoothness-dependent constant $C_2$. A previously published value may occupy all $b$ fractional places but enters only a grid-preserving maximum, and old scratch slots are cleared or overwritten before reuse.

To verify \eqref{eq:depth}, observe from \eqref{eq:cinfty} and the choice of $H_\ell$ that $w,\ell,|\log_2 H_\ell|,\log_2(1+|n_i|)$ in Section~\ref{sec:leaf} are all $O(J+1)$. Additions, subtractions, maxima, minima, and doublings never increase maximum depth, while each halving adds at most one. Scaling the input down $w$ times gives tree steps of depth at most $w+\ell+\log_2 R$ that are restored exactly by doubling on the return walk, so total edge count does not multiply depth. Each leaf starts a new product at $A$ with only $dR$ multiplications in sequence, each using $O(J+1)$ successive halvings in \eqref{eq:square}; integer multiples and leaf sums use no halving, each level sum takes one final shift, inputs are restored at each level, and levels add without rescaling earlier sums. Since the only division in \eqref{eq:ring} is the halving pulse on the loaded accumulator, \eqref{eq:depth} holds for the physical implementation as well.

\head{Reserving the low bits.}
Put $g_J=C_3(J+1)$ for an integer $C_3>C_2$. At the start of stage $J$, halve every nonnegative input slot $g_J$ times and immediately double it back $g_J$ times. Because physical halving in \eqref{eq:ring} subtracts a rounded pulse, any grid point $v\in 2^{-b}\Z$ maps to
\[
 v-Q_b(v/2)=2^{-b}\lceil 2^bv/2\rceil .
\]
Starting from $v\in[1,2]\cap 2^{-b}\Z$, applying $i$ halvings yields
\[
 2^{-b}\left\lceil 2^b v/2^i\right\rceil\in[2^{-i},2^{1-i}]
 \qquad(0\le i\le g_J\le b).
\]
Because the endpoints lie on the short grid, all intermediate values remain in $[0,2]$, and the subsequent $g_J$ doublings restore $[1,2]$ while rounding the initial value upward onto $2^{g_J-b}\Z$. Since these dyadic grids are nested, successive stage projections equal a single projection of $1+Q_b x_i$ onto the current grid. Removing the unit offset leaves quantized inputs $x_J$ of depth at most $b-g_J$ with $\|x_J-x\|_\infty\le2^{g_J-b}$, at a cost of only $O_d(g_J)$ added instructions per stage. Choosing $C_*$ large enough that $b-g_J\ge sJ+\log_2(2d)+1$ at every started stage makes all remaining arithmetic exact by \eqref{eq:depth} while keeping input-induced error in $f$ at most $d2^{g_J-b}\le2^{-sJ}$.

In \eqref{eq:publish}, replace the candidate by $B_0\rho(H_*-2\eta_J)$: the extra allowance $\eta_J$ absorbs the input error in $F/B_0$, keeping the candidate within $O(2^{-sJ})$ of $F(x)$ from below. This allowance is subtracted before rescaling so all work values remain in range, and stage step counts are unchanged in order. In both low-order and high-order constructions, padded schedules and monotone updates establish the rate through the active prefix; any pending publication preserves the lower-bound invariant, and the idle suffix holds the final readout fixed. Because the unit cube has volume one, these uniform bounds on $\HH^s$ imply all finite-$p$ upper bounds as well.

\subsection{Converses for rounded dynamics}\label{app:rounded-lower}
Greedily removing Hamming balls of radius $n^d/8$ from the Appendix~\ref{app:hard} packing and applying the plateau volumes yields $2^{c n^d}$ targets at pairwise $L^p$ separation at least $c'n^{-s}$. Since at a fixed time there are only $2^{O_m(1+B)}$ rounded parameter vectors in either format, taking $n^d$ a sufficiently large multiple of $1+B$ proves the storage bound. Proving the time bound requires handling the discontinuities of rounding.

\head{Many fractional bits.}
Write $b=B$ in the uniform format. When $b>A_0(T+1)$, partition the bounded parameter box into cubes of side $2^{-A_0(T+1)}$ and pick one legal representative per occupied cube, giving $2^{O_m(T+1)}$ representatives. Any two same-cube, same-precision networks have output distance through $T$ bounded in sup norm by
\[
 L_0^{T+2}\big(2^{-A_0(T+1)}+2^{-b}\big).
\]
Indeed, bounded coefficients and nonexpansive clipping toward zero bound state norms through time $j$ by $C^{j+1}$ independently of $R_B$; each step adds at most $C^{j+2}$ times the parameter gap plus $2^{-b}$ from rounding to a fixed multiple of the prior discrepancy, and enlarging $L_0$ absorbs the geometric sum. Explicitly, the log count of representatives is at most $C_m(1+A_0)(T+1)$. Take $n=\lceil[C'(1+A_0)(T+1)]^{1/d}\rceil$ with $C'$ large enough that packing members outnumber representatives, then choose $A_0$ so large that $2L_0^{T+2}2^{-A_0(T+1)}<c'n^{-s}/4$ for every $T\ge0$ (using exponential decay in $(1+A_0)(T+1)$). If all packing members admitted error below a quarter of their separation, the representatives would cover them within half that separation, an impossibility. Since $B\le A_0(T+1)$ is covered by the storage bound, this completes the uniform converse.

\head{A single long coordinate.}
In the remaining mixed case $b\le A_0(T+1)$, we count signs. Fix the short parameters and one quantized input, leaving only the long coordinate's initialization bias $\xi$ free on the ordered grid $\Xi=[-M_0,M_0]\cap 2^{-B}\Z$. View the long coordinate $P_j$ and short state vector $\mathbf u_j$ as functions of $\xi$; below, an interval consists of consecutive elements of $\Xi$.

\head{Endpoints and initialization.}
For either precision $r\in\{b,B\}$, each state update at preactivation $v$ satisfies
\begin{equation}\label{eq:clip-round}
 F_r(v):=Q_r\big(\clip_{[0,R_B]}(\rho(v))\big)
       =\clip_{[0,R_B]}\big(Q_r(v)\big).
\end{equation}
Indeed, the endpoints are grid points and $Q_r$ is nondecreasing; in particular, $0<v<2^{-r}$ gives the stored endpoint zero. At initialization, $P_0=F_B(\xi+c_0)$ for the fixed input contribution $c_0$. Splitting $\Xi$ according as $Q_B(\xi+c_0)$ is at most zero, strictly between zero and $R_B$, or at least $R_B$ yields at most three nonempty intervals on which $\mathbf u_0$ is fixed and $P_0$ is nondecreasing, with total oscillation at most $2M_0+2^{-B}$.

\head{Counting changes without enumerating offsets.}
At time $j$, maintain a partition $\mathcal I_j$ of $\Xi$ on each interval of which $\mathbf u_j$ is constant and $P_j$ is monotone in either direction, setting
\[
 K_j=|\mathcal I_j|,\qquad
 V_j=\sum_{I\in\mathcal I_j}\operatorname{osc}_I P_j,\qquad
 \operatorname{osc}_I g=\max_I g-\min_I g .
\]
On a parent interval $I$, every next state row has the form $F_r(aP_j+c_I)$ for constants $|a|\le M_0$ and $c_I$, so it is monotone on $I$ even if $a<0$. Writing $v_I=\operatorname{osc}_I P_j$, nonexpansiveness before rounding and the grid spacing bound its oscillation by $M_0 v_I+2^{-r}$. In particular, each short row changes in one direction by at least $2^{-b}$ per jump, hence at most $1+2^b M_0 v_I$ times.

Refine $I$ at every change of the next short rows and at the at most two changes of endpoint status of the next long row, which by \eqref{eq:clip-round} compare $Q_B(aP_j+c_I)$ to $0$ and $R_B$ under the same endpoint inequalities as at initialization. On each child interval, the next short state is constant and the next long coordinate is monotone; monotonicity on all of $I$ bounds the sum of child long oscillations by the parent's oscillation. Summing over all $I\in\mathcal I_j$ yields
\begin{align}
 K_{j+1}&\le (m+2)K_j+(m-1)M_0\,2^b V_j,\notag\\
 V_{j+1}&\le M_0 V_j+2^{-B}K_j .\label{eq:variation}
\end{align}
Since $2^{b-B}\le1$, the combination $K_j+2^b V_j$ grows by at most a fixed factor per step, so the initial bounds imply $K_T\le C^{T+1}2^b$ independently of $B$ and $R_B$. This requires no bound on the denominator of the self-weight beyond the assigned precision and uses the fact that only one state coordinate varies on a parent interval.

\head{One common bias at all sample points.}
On each final interval, a rounded output coordinate is monotone, so comparison to zero with a fixed tie convention splits it into at most two pieces. Taking the union of cuts from any $N$ inputs on the \emph{same} grid $\Xi$ yields at most $1+2NC^{T+1}2^b$ pieces by the uniform $K_T$ bound, each fixing the full sign vector. Combining this with the $2^{O_m(1+b)}$ short-parameter choices and at most $m$ choices of the long coordinate gives
\[
 \log_2\Pi \le C_m\big(1+b+T+\log_2(N+1)\big)
 \le C'_m\big(1+T+\log_2(N+1)\big).
\]

Now apply the bumps of Appendix~\ref{app:packing} with $N=n^d$ a sufficiently large multiple of $1+T$. Suppose every labeling has a time-$T$ approximant within a small fixed fraction of the bump height; select those approximants first and draw one common uniform point per plateau. Each labeling has at most $N/16$ expected sign mistakes for $p<\infty$ (by the plateau-volume estimate) and none under uniform loss, so some common sample places at least half the labelings within Hamming distance $N/8$ of realizable vectors. The bound above then gives $2^{N-1}\le \Pi\,2^{N h_2(1/8)}$, a contradiction. This proves the time lower bound in every row; combining it with the storage bound proves the converse in \Tref{thm:fixed}.

\section{Width obstructions, subsequences, and feedforward bounds}\label{app:width}
Using the notation of Section~\ref{sec:faces} (with $\mathcal A(z)=Wz+b$, $p_0(z)=Vz+c$, faces $H_i=\{z:z_i=0\}$, and remaining input coordinates set to zero when restricting to the first coordinate line), this appendix supplies the full proofs of Proposition~\ref{prop:all} and Theorem~\ref{thm:width}, establishes the common-subsequence width bound $m_2\ge k+1$, and verifies the uniform feedforward width comparisons of \Tref{thm:width}. In particular, Section~\ref{sec:ff} records the finer feedforward bounds
\[
 B_*\le\mf\le\min\{d+k,\max(2d+1,k)+1\}.
\]
Set \(\mathcal D=\{2,3,4,7,8\}\) and, reading an empty maximum as zero,
\begin{equation}\label{eq:B}
 B_*=\max\left\{d+1,\ k+\one_{\{d<k\le2d\}},
       \ \max_{\substack{n\in\mathcal D\\n\le d}}\big(n+\min(n,k)\big)\right\}.
\end{equation}

\subsection{Proof of Proposition~\ref{prop:all} and Theorem~\ref{thm:width}}

We begin with the complete proof of the width-$(k+1)$ countable-convergence obstruction sketched in Section~\ref{sec:faces}.

\begin{namedproof}{Proof of Proposition~\ref{prop:all}}
Every proper affine subspace of $\R^k$ has finite preimage under $f(u)=(u^2,\ldots,u^{k+1})$, because any nontrivial affine equation in the output coordinates yields a nonzero polynomial in $u$. If $\rank V<k$, every output stays in a proper affine subspace, proving the claim immediately. Otherwise $\ker V=\R w$ for a nonzero vector $w\ne0$. We discard countably many points from $S$ in three stages and show that no point can remain.

\head{Boundary visits.}
At each finite step $t$, the map $u\mapsto y_t(u,x')$ is piecewise affine with finitely many pieces, so it matches $f$ at only finitely many points; discard all such finite-time hits. Next discard all points of $S$ whose states stay strictly positive from some time $t$ onward. Indeed, fix $t$ and an affine piece of $z_t(u,x')$. With no subsequent clipping, the outputs $p_0\mathcal A^n z_t(u,x')$ stay affine in $u$. If they converge at two distinct points of that piece, then their affine coefficients converge as well, and the first coordinate of the affine limit equals $u^2$ at most twice; if fewer than two points converge on the piece, there is nothing to show. Taking the countable union over $t$ and pieces leaves only points of $S$ whose trajectories visit $\bigcup_i H_i$ infinitely often.

Next discard the finite preimages under $f$ of $p_0(H_i\cap H_j)$ for $i\ne j$ and of $p_0(H_i)$ whenever $p_0|_{H_i}$ is singular. Because these finitely many proper affine subspaces are closed, convergence $y_t(u,x')\to f(u)$ implies that every sufficiently late visit to $\bigcup_i H_i$ has \emph{exactly one} zero coordinate on a nonsingular face $H_i$. On that face, the current output $v$ uniquely determines the state as $R_i(v)$, where $R_i$ is the affine inverse of $p_0|_{H_i}$.

\head{Exceptional limits.}
Let $E_j$ set coordinate $j$ to zero while leaving all other coordinates unchanged. For every available inverse $R_i$, index $j$, and integer $n\ge1$, discard the preimages under $f$ of the fixed sets of
\[
 p_0\mathcal A R_i,\qquad p_0\mathcal A^2 R_i,\qquad p_0 E_j\mathcal A^n R_i
\]
whenever the map in question is not the identity; each such fixed set is a proper affine subspace or empty.

Now consider any face $i$ for which both $p_0\mathcal A R_i$ and $p_0\mathcal A^2 R_i$ are identities. The first identity puts the one-step displacement inside the readout kernel, so $\mathcal A R_i(v)-R_i(v)=w\beta_i(v)$ for an affine scalar function $\beta_i$. If $\beta_i\not\equiv0$, subtracting the two identities gives $VWw=0$, hence $Ww=\lambda w$ for a scalar $\lambda$ (distinct from the sparse-level slope of Section~\ref{main:upper}). Induction on $a\ge1$ then yields the excursion identity \eqref{eq:excursion} with $0^0=1$:
\[
 \mathcal A^a R_i(v)=R_i(v)+w\beta_i(v)S_a,\qquad S_a=\sum_{b'=0}^{a-1}\lambda^{b'} .
\]
For each coordinate $j$, the affine preactivation $\ell_a(v)=(\mathcal A^a R_i(v))_j$ has coefficient vector $A+S_a B$ (including the constant term). Because $S_a$ has an extended real limit along each parity subsequence of $a$, the unit-normalized nonzero coefficient vectors have only finitely many accumulation directions as $a\to\infty$: if a finite limit of $S_a$ cancels $A+S_a B$, any nonzero directions approaching that cancellation lie among $\pm B/\|B\|_2$ (when $B\ne0$), whereas for $B=0$ the direction is constant whenever defined. Discarding the finite preimages of the proper or empty hyperplanes $\{v:q_*\cdot(v,1)=0\}$ over all accumulation directions $q_*$ completes our countable list of exclusions.

\head{Long gaps.}
Fix any remaining point $u\in S$ and set $y=f(u)$. Suppose first that the gaps between consecutive visits to $\bigcup_i H_i$ are unbounded. Passing to a subsequence of excursions of lengths $n_l\ge3$ tending to infinity between common initial and terminal faces $i,j$, let $v_l\to y$ denote the initial outputs. Because every interior state is strictly positive, no clipping occurs at offsets one and two; convergence and continuity therefore give $p_0\mathcal A^aR_i(y)=y$ for $a=1,2$, so both maps must be identities by our exclusions. If $\beta_i\equiv0$, then $R_i(v_l)$ remains on $H_i$ after one step, contradicting strict positivity in the interior. Applying \eqref{eq:excursion} to the terminal coordinate $j$ gives the preactivation signs
\[
 \ell_a(v_l)>0\quad(1\le a<n_l),\qquad \ell_{n_l}(v_l)\le0 .
\]
For each fixed integer $a\ge1$, the first inequality holds for all sufficiently large $l$, so $A+S_aB$ is nonzero and its unit direction $q_a$ satisfies $q_a\cdot(y,1)\ge0$ in the limit $v_l\to y$. Because this holds for every positive integer $a$, it holds in particular at $a=n_l$. Passing to a further subsequence along which $q_{n_l}\to q_*$, the lower bound persists at $y$ while the terminal inequality at $v_l$ gives $q_*\cdot(y,1)\le0$ in the limit. Hence $q_*\cdot(y,1)=0$, contradicting our final exclusion.

\head{Bounded gaps.}
Otherwise, visit gaps remain bounded, leaving only finitely many transition types $(i,j,n)$. Because only the terminal coordinate $j$ is clipped at the end of a late excursion, the exact visit-to-visit output map is $p_0E_j\mathcal A^n R_i$. Every transition type occurring infinitely often must fix $y$ by continuity and is therefore the identity by our exclusions. Eventually all visit outputs coincide---and hence equal their limit $y$---yielding a finite-time hit of $y$ and the final contradiction.
\end{namedproof}

Combining Proposition~\ref{prop:all} with the common-subsequence obstruction and feedforward bounds proved in the next two subsections yields Theorem~\ref{thm:width}.

\begin{namedproof}{Proof of Theorem~\ref{thm:width}}
By Proposition~\ref{prop:all}, the convergence set for $f(x_1)$ is countable on every line parallel to the first axis. Because it is Borel by the countable limit criterion, Fubini's theorem implies that it has Lebesgue measure zero. For $1\le p<\infty$, Tonelli's theorem shows that $\sum_t e_p^p<\infty$ implies almost-everywhere convergence; zero padding therefore rules out both properties at every smaller width as well. Rescaling the curve into any smoothness ball changes nothing because the affine readout undoes scaling: in particular, this obstructs an all-time $L^p$ rate whenever $sp>d$, without settling $L^p$ convergence alone.

For the untied comparison in $L^p$, \citet[Theorem~1]{KMP} provides for each $1\le p<\infty$ and each $j$ an untied ReLU network of hidden width $\max(d,k,2)$ with cube $L^p$ error at most $2^{-j}$, satisfying both summability and almost-everywhere convergence. For uniform approximation, finite unrolling gives $m_{\ff}\le m_3\le m_2\le m_1$, and Theorem~\ref{th:C} bounds $m_1$ from above. Proposition~\ref{prop:seq} below proves $m_2\ge k+1$ by propagating positivity backward from an interior limit, Section~\ref{sec:ff} verifies the uniform feedforward bounds of \citet{HS} and \citet{hwang2023minimumwidthdeepnarrow} in our hidden-width convention, and Appendix~\ref{app:ff} provides a self-contained width-$(k+1)$ feedforward construction.
\end{namedproof}

\subsection{Convergence along a common subsequence}

To complement the full-sequence obstruction at width $k+1$, we next rule out width \(k\) even under common-subsequence uniform convergence.

\begin{proposition}\label{prop:seq}
Uniform approximation along a common subsequence with one network
per target requires \(m_2\ge k+1\).
\end{proposition}
\begin{proof}
By zero padding, it suffices to rule out width \(k\). Choose a
polynomial curve \(f:[0,1]\to\R^k\) passing through the vertices of a
nondegenerate simplex and, at an interior parameter, its barycenter;
make its first coordinate nonaffine by interpolation, adding one more
prescribed value if needed. Every proper affine subspace has finite
preimage under \(f\): otherwise a hyperplane equation containing that
subspace would vanish identically on the polynomial curve and therefore
contain all simplex vertices. Extend the target to the cube by ignoring
all remaining input coordinates.

Suppose \(p_0(z_{t_j})\to f\) uniformly along some subsequence
\(t_j\to\infty\). Reaching the simplex vertices forces \(V\) to be
invertible, so \(z_{t_j}\to h=p_0^{-1}f\) uniformly. If \(W\) were
singular, every state after a recurrent step would lie in
\(\mathcal{A}(\R^k)\cup\bigcup_i H_i\), a closed finite union of proper
affine subspaces that cannot contain the image of \(h\); hence
\(\mathcal{A}\) is invertible as well.

Now fix a positive integer \(l\). If any of the last \(l\) states
through time \(t_j\) has a zero coordinate, the last such boundary hit
places
\[
             z_{t_j}\in\bigcup_{i,\,0\le a<l} \mathcal{A}^a(H_i).
\]
Outside finitely many \(u\), the limit \(h(u)\) avoids this closed
finite union of proper affine subspaces, so the last \(l\) steps
eventually involve no clipping and therefore satisfy
\(\mathcal{A}^{-l}h(u)\ge0\). Continuity extends this inequality to all
\(u\), affinity extends it to the convex hull \(K=\conv h([0,1])\), and
it also holds at \(l=0\). Because \(\mathcal{A}^{-l}(\intr K)\) is open
and contained in the nonnegative orthant, it is strictly positive for
every \(l\ge0\).

Choose a nondegenerate closed interval \(I\) around the barycenter
parameter with \(h(I)\) compactly inside \(\intr K\). Uniform
convergence places \(z_{t_j}(I)\) inside \(\intr K\) for all
sufficiently large \(j\). Because every strictly positive state has the
unique predecessor \(\mathcal{A}^{-1}z\), backward induction via
interior positivity keeps every earlier state strictly positive all the
way back to time zero. Initialization and all subsequent states through
\(t_j\)---and hence their readouts---are therefore affine on \(I\),
contradicting uniform convergence on \(I\) to our nonaffine polynomial
curve.
\end{proof}

\subsection{Comparison with feedforward widths}\label{sec:ff}

\begin{namedproof}{Uniform comparisons in \Tref{thm:width}}
Unrolling any finite number of recurrent steps produces \(t+1\) hidden
layers of width \(m\), giving \(\mf\le m_3\le m_2\le m_1\). Zero
padding together with Propositions~\ref{prop:seq} and~\ref{prop:all}
yields the recurrent lower bounds, while \Tref{th:C} supplies the
recurrent upper bounds.

To apply external feedforward bounds accurately, note how width
conventions transfer: any upper bound that counts all layers also bounds
hidden width, whereas any all-layers lower bound transfers directly to
hidden width whenever it exceeds both input and output dimensions. On
the cube, this hidden-width convention is essential for the finite-\(p\)
result of \citet{KMP}, while whole-space approximation \citep{Park},
leaky rectifiers \citep{Cai}, and deep recurrent networks on finite
sequences \citep{JMLR:v24:22-1191} change the domain, activation, or architecture.

\citet[Theorem 1]{HS} give \(d+1\le\mf\le d+k\). In addition, an affine
readout needs at least \(k\) hidden coordinates for uniform density: on
a curve passing through \(0,e_1,\ldots,e_k\), any output confined to a
proper affine subspace has constant projection onto some unit-\(\ell^1\)
normal, whereas the target projection has range at least \(1/k\). For
\(d<k\le2d\), \citet[Theorem 3]{KMP} give the lower bound \(k+1\), whose
hypothesis holds because \(x\mapsto\rho(x)+\eps\tanh x\) is a continuous
injection converging uniformly to ReLU.

\citet[Theorems 1.1, 6.1 and Corollary 1.1]{CW} prove the bound
\(n+\min(n,k)\) whenever \(\mathbb{RP}^{n-1}\) admits the stated smooth
immersion into \(\R^n\), in particular for \(n\in\mathcal D\). Their
convention counts input and output dimensions too; whenever this bound
exceeds both, it transfers directly to hidden width, and otherwise the
preceding elementary or scalar bounds already suffice. Affine rescaling
transfers their compact-annulus obstruction to the cube; for \(n\le d\),
extend the target to ignore the final \(d-n\) inputs and restrict a
putative approximant to that slice. This establishes the lower bound
\(B_*\) in \eqref{eq:B}, including the regime \(k>n\) where the term is
\(2n\) (for example, \(B_*=6\) at \((d,k)=(3,4)\), already matching
\(k+2\)).

On the upper-bound side, \citet[Theorem 20, equations
(46)--(47)]{hwang2023minimumwidthdeepnarrow} yields the ReLU bound \(\max(2d+1,k)+1\); extending
the target off the cube by coordinatewise clipping applies uniform
approximation on compact sets. Thus Hanin--Sellke (for \(d=1\)) and
Hwang (for \(k>2d\)) give feedforward hidden width at most \(k+1\),
establishing the strict uniform separation \(m_{\ff}\le k+1<m_1\).
\end{namedproof}

\Aref{app:ff} next gives a direct width-\((k+1)\) feedforward
construction in both separation regimes.

\section{A direct feedforward construction in the separation regimes}\label{app:ff}

To make the strict uniform separation in \Tref{thm:width} fully
self-contained, we directly verify the sufficient feedforward width
\(k+1\) when \(d=1\) or \(k>2d\) (these bounds also follow from the
published estimates \citep{HS,hwang2023minimumwidthdeepnarrow}). For \(d=1\), a single hinge slot
advances successive knots while \(k\) shifted slots accumulate partial
sums. For \(k>2d\), we perturb a polynomial approximant into an
injective immersion, extend the velocity field of a linear-to-target
homotopy to a Lipschitz vector field on an ambient box, and split its
ReLU Euler updates across one hinge slot and \(k\) state slots.

\begin{proposition}\label{prop:ff}
If \(d=1\) or \(k>2d\), ordinary feedforward ReLU networks of hidden
width \(k+1\) are dense in \(C([0,1]^d,\R^k)\) in the uniform norm.
\end{proposition}
\begin{proof}
For \(d=1\), interpolate each component by a piecewise linear function
on a common fine mesh, producing an affine vector map plus
\(\sum_j a_j\rho(x-t_j)\) with increasing knots \(t_j\). One hinge slot
advances the knots via
\(\rho(\rho(x-t_j)-(t_{j+1}-t_j))=\rho(x-t_{j+1})\), while the other
\(k\) slots accumulate partial sums shifted by a sufficiently large
vector so that all finitely many partial sums remain nonnegative on the
interval; the affine readout removes the shift at the end.

Suppose now that \(k>2d\), and first approximate the target on the cube
by a polynomial map \(p\). We claim that an arbitrarily small linear
perturbation \(A\in\R^{k\times d}\) makes \(g(x)=p(x)+Ax\) injective
with rank-\(d\) derivative everywhere on the cube. A self-intersection
at \(x\ne y\) requires \(A(x-y)=p(y)-p(x)\); solving for one column of
\(A\) via a nonzero coordinate of \(x-y\) covers such bad matrices by
maps from parameter spaces of dimension \(kd-k+2d<kd\). Likewise, rank
failure obeys \(Av=-Dp(x)v\) with \(|v|=1\), yielding dimension at most
\(kd-k+2d-1\). Restricting to countably many bounded coordinate patches
with denominators bounded away from zero (using local sphere charts for
rank failure) covers all bad matrices by Lipschitz images of
lower-dimensional parameter boxes. Because each box has strictly smaller
dimension than \(kd\), subdividing it into side-\(\eps\) cubes covers
its image by balls of radius \(O(\eps)\) whose total \(kd\)-dimensional
measure vanishes as \(\eps\to0\); the countable union therefore has
measure zero and cannot fill any ball of choices of \(A\).

Next, define a smooth polynomial homotopy from the linear map
\(\phi_0(x)=Dg(0)x\) to \(g(x)-g(0)\): set \(\phi_t(x)=(g(tx)-g(0))/t\)
for \(0<t\le1\), and \(\phi_0(x)=Dg(0)x\). This defines a polynomial in
\((t,x)\). On the compact parameter cube, \((t,x)\mapsto(t,\phi_t(x))\)
is injective with full-rank derivative, so its inverse on the image is
Lipschitz: otherwise pairs whose image-to-domain secant ratio tends to
zero would, by compactness and injectivity, have a subsequence
converging to a common point, where a further subsequence of normalized
secants would yield a nonzero vector killed by the derivative. Hence the
velocity \(V(t,\phi_t(x))=\partial_t\phi_t(x)\) is Lipschitz on this
image. Extend it coordinatewise to a closed rectangle surrounding the
image with a positive spatial margin via \(\inf_z(V_i(z)+L|w-z|)\) over
image points \(z\), for a sufficiently large Lipschitz constant \(L\).

Approximate this extended vector field uniformly within \(\delta\) on
the rectangle by a finite ReLU sum
\(\sum_{j=1}^M a_j\rho(b_j\cdot y+c_jt+e_j)\): first approximate by
polynomials via Stone--Weierstrass, then express each \(n\)-factor
homogeneous monomial as a linear combination of powers of linear forms
via the polarization identity
\[
 z_1\cdots z_n
 =\frac{1}{2^n n!}\sum_{\eps\in\{-1,1\}^n}
       \left(\prod_i\eps_i\right)\left(\sum_i\eps_i z_i\right)^n.
\]
Approximate the resulting univariate powers on their required compact
ranges by piecewise linear functions; constants and linear terms can
also be represented by hinges.

Finally, integrate the approximating flow in \(n\) steps of size
\(h=1/n\) starting from the linear map \(\phi_0(x)\). At time
\(t=l h\), apply the \(M\) sequential updates
\(y\gets y+h a_j\rho(b_j\cdot y+c_jt+e_j)\) one after another, with time
entering as a fixed layer bias. For this fixed finite sum, intermediate
displacements within one time step stay at most \(C_\delta h\), and the
Lipschitz bounds on the summands keep the sequential update within
\(C_\delta' h^2\) of a single simultaneous Euler step. Because the exact
polynomial trajectories have bounded second time derivative, endpoint
uniform errors satisfy
\[
       e_{l+1}\le (1+L'h)e_l+h\delta+C_\delta'' h^2,\qquad e_0=0,
\]
where \(L'\) is a Lipschitz constant of the extended field, yielding
\(\max_l e_l\le e^{L'}(\delta+C_\delta''h)\). Given spatial margin
\(\eta>0\), choose \(\delta\) small and then \(n\) large so that both
the endpoint bound and \(C_\delta h\) lie below \(\eta/3\); applied up
to any first possible exit, these bounds keep even intermediate states
strictly inside the spatial margin. Each summand needs only \(k\)
translated nonnegative state coordinates and one hinge slot: one layer
produces the hinge while copying the state, and the next adds its
contribution. The affine readout removes the translation and adds
\(g(0)\); combining with the initial polynomial approximation and linear
perturbation, the total uniform error can be made arbitrarily small.
\end{proof}

\section{Proof of the analytic and polynomial bounds}\label{app:analytic}

This appendix proves \Tref{th:analytic}---combining local Taylor expansions and a tensor-hat partition of unity for the upper bound, and multi-threshold Lagrange interpolation for the lower bound---transfers both estimates to a Bernstein polyellipse, and compares our multivariate bounds with univariate Chebyshev approximation.

\subsection{Local expansions and their evaluation}

To evaluate local Taylor polynomials across a fixed grid without letting numerical errors leak across cells, we multiply each polynomial by a tensor-hat partition of unity; exact zero preservation in \Lref{lm:mult} keeps the number of active terms bounded by \(2^d\) at every point even under approximate evaluation.

\begin{namedproof}{Upper bound in \Tref{th:analytic}}
Map the cube via \(u=(x+\one)/2\), which halves complex distances, and
set \(F(u)=(1+f(2u-\one))/2\) for one output component. Choose the largest
power of two \(g\le\min(1,\tau/4)\) and place a step-\(g\) grid in
\([0,1]^d\). At each grid center \(q\), define
\[
 v_i=\clip_{[-1,1]}((u_i-q_i)/g),\qquad
                  \lambda_q=\prod_{i=1}^d(1-|v_i|).
\]
These tensor hats form a partition of unity with at most \(2^d\)
positive values at any input. Because the transformed domain contains
the open polydisc of radius \(\tau/2\) around each center, applying the
Cauchy estimate on smaller radii and taking the limit gives
\[
   \left|a_{q,\nu}\right|
     =\left|g^{|\nu|}\partial^\nu F(q)/\nu!\right|
        \le (2g/\tau)^{|\nu|}\le 2^{-|\nu|}.
\]
Restriction to the real cube and boundary continuity of derivatives make
these coefficients real. Wherever \(\lambda_q>0\), the Taylor expansion in
\(v\) is valid; everywhere (including outside the support),
\(|v_i|\le1\) and the absolute coefficients sum to at most \(2^d\).

Across doubling stages \(n=1,2,4,\ldots\), set \(a=\min(n,D)\) and
\(N=(a+1)^d\), retaining all multi-indices \(0\le\nu_i\le a\). When
\(D\le n\) the truncation error vanishes identically; otherwise the
omitted tail is bounded by
\[
       d\left(\sum_{j>n}2^{-j}\right)2^{d-1}
                         =d2^{d-1}2^{-n}.
\]
Choose a power of two \(B_0\ge2^{2d+6}(d+1)\), divide every coefficient
by \(B_0\), and truncate toward zero to \(b\) binary fractional places
(distinct from bias and short-bit symbols elsewhere), where
\[
       b=n+\lceil\log_2 N\rceil+2d+\lceil\log_2(d+1)\rceil+8 .
\]
Load each coefficient magnitude from zero by reading its retained digits
in reverse order, adding each digit before halving, and encode its sign
via the choice of signed-pair slots.

Evaluate each local tensor polynomial by recursive Horner evaluation,
one axis at a time: the \(N\) leaves supply coefficients, and \(N-1\)
multiply-adds occur (each internal node with \(a+1\) children performs
\(a\) multiply-adds). Replace every multiplication by \(M_{1,b}\) and
clip after each addition to \([-1,1]\). Every exact partial Horner value
for the unrounded scaled polynomial has modulus at most \(2^d/B_0\), so
clipping never increases error. Because each intermediate value is used
once, every multiplier \(v_i\) has modulus at most one, and \Lref{lm:mult}
adds at most \(4^{-b}\) per product, induction up the recursion tree
bounds the root error by \(N2^{-b}+(N-1)4^{-b}\). Multiplying
successively by the \(d\) factors of \(\lambda_q\) under the same rule
adds at most \(d4^{-b}\) and annihilates every term outside its support
exactly.

Let \(H_n\) sum these contributions over all centers. The partition of
unity bounds analytic truncation error and the pointwise support count
bounds numerical error, yielding
\begin{equation}\label{eq:analyticerr}
       |H_n-F/B_0|
       \le (d2^{d-1}/B_0)2^{-n}
                  +2^d(2d+3)N2^{-b}\le 2^{-n}.
\end{equation}
Substituting \(b,B_0\) verifies the constants directly. For any prefix
of centers, nonnegativity and the unit sum of exact hats keep the sum of
absolute contributions at most \(2^d/B_0+2^d(2d+3)N2^{-b}<1\), while
before clipping each Horner addition has modulus at most two.

\para{Implementation}
Store \(1+u_i-q_i\) in the input slots, updating along a grid walk and
retracing to the origin afterward. Form each clipped \(v_i\) on demand
by subtracting one and doubling with immediate clipping after every
doubling; this equals a single clipping after all doublings, at cost
\(O_\tau(1)\). The grid walk, Horner recursion, returns, and coefficient
bits follow a predetermined instruction order. Add \(d\) extra signed
pairs to hold one partial Horner sum per recursion level, and assign the
first twelve pairs of Table~\ref{tab:registers} to the grid step, a
constant, the center sum, a return value, a coordinate difference, a
clipped coordinate, a hat factor, a product, a coefficient, the error
allowance, a candidate, and a temporary, leaving the rest of that table
unchanged. Form candidate \(B_0\rho(H_n-2^{-n})\): by \eqref{eq:analyticerr}
it lies in \([0,F]\) with deficit at most \(2B_0 2^{-n}\). Publish it via
the maximum update of \Lref{lem:compiler}\ref{it:fixed} under the same
safe ranges; the \(d\) extra pairs bring total width to \(d+k+90+2d\).

Because the number of centers depends only on \(d,\tau\) and
\(b=O_d(n)\), each stage (including all output components and alignment
delays) costs at most \(C_{d,k,\tau} n(1+\min(n,D))^d\). Under the
doubling schedule, all previous stages combined cost at most a constant
multiple of this. From completion of stage \(n\) until completion of
stage \(2n\),
\[
           1+t\le C\min\{n^{d+1},n(1+D)^d\}.
\]
Thus \(n\ge c\Phi_D(t)\). Monotonicity of completed estimates proves the
all-time upper bound, absorbing the first stage into the constant
uniformly in \(D\).
\end{namedproof}

\subsection{Many levels at each sample point}

\begin{namedproof}{Lower bound in \Tref{th:analytic}}
Set \(A=1+T\), \(q=\min(D,\lfloor A^{1/(d+1)}\rfloor)\ge1\), and
\(N=(q+1)^d\). Let \(l_i\) be the Lagrange polynomials on the \(q+1\)
equispaced points of \([-1,1]\). Throughout the complex
\(\tau\)-neighborhood of the interval,
\[
 \sum_{i=0}^q|l_i(z)|
 \le \left(\frac{(2+\tau)q}{2}\right)^q
     \sum_{i=0}^q\frac{1}{i!(q-i)!}
 =\frac{((2+\tau)q)^q}{q!}\le [e(2+\tau)]^q .
\]
Indeed, \(l_i\) has denominator magnitude \((2/q)^q i!(q-i)!\), each
numerator factor is at most \(2+\tau\), and \(q!\ge(q/e)^q\). At every
tensor node independently prescribe one of \(2^b\) equally spaced levels
on \([-a_q,a_q]\) where \(a_q=[e(2+\tau)]^{-dq}\); tensor interpolation
in the first component (zeros elsewhere) yields members of
\(\mathcal O_{\tau,D}\).

Uniform error strictly less than \(a_q2^{-b}\) identifies the selected
level by the \(2^b-1\) midpoint thresholds at each node. If every
labeling achieved this error, \Lref{lem:sign} would imply
\[
              Nb\le C_m\big(A+\log_2(N+1)+b\big).
\]
When \(N>2C_m\), setting \(b=\lceil2C_m(A+\log_2(N+1))/N\rceil+1\)
gives a contradiction. Since \(q\le\Phi_D(T)\) and \(A/N\le\Phi_D(T)\)
(as either \(q=D\) or \(q+1>A^{1/(d+1)}\)), we obtain
\(b\le C_m'\Phi_D(T)\), so the packing yields the claimed exponential
lower bound.

When \(N\le2C_m\), we have \(A\le2C_m\Phi_D(T)\) and invoke the
piecewise-affine obstruction for squaring \citep[Appendix E.1]{AHB}.
Place \(\kappa x_1^2\) in the first component with
\(\kappa=(1+\tau)^{-2}\), which is allowed for every \(D\ge2\). Along
the first coordinate line, each layer splits each affine segment into at
most \(m+1\) pieces, so at most \(T+1\) layers (including
initialization) leave a segment of length at least
\(l=2/(m+1)^{T+1}\) on which the readout is affine. On this segment, the
target second difference at endpoints and midpoint is at least
\(\kappa l^2/2\), forcing uniform error at least \(\kappa l^2/8\) and
giving the required bound via \(A\). For the degree-one distinction in
several dimensions, \(\kappa x_1x_2\) restricted to \(x_1=x_2\) gives
the same quadratic obstruction.
\end{namedproof}

\begin{namedproof}{Transfer to a polyellipse}
For \(\sigma>1\), let \(E_\sigma\) be the open Bernstein ellipse with
foci \(\pm1\) and semiaxes \((\sigma+\sigma^{-1})/2\) and
\((\sigma-\sigma^{-1})/2\). Let \(\F_{\sigma,M,D}\) consist of maps
holomorphic on \(E_\sigma^d\), continuous on its closure, real-valued on
the real cube, and bounded componentwise by \(M>0\) in modulus, under
the same coordinate degree cap \(D\in\{2,3,\ldots\}\cup\{\infty\}\) as
\(\mathcal O_{\tau,D}\). By compactness, pick \(0<\tau_-<\tau_+\) with
\(\overline{\Om_{\tau_-}}\subset E_\sigma^d\) and
\(\overline{E_\sigma^d}\subset\Om_{\tau_+}\). Restricted to the real
cube,
\[
  \mathcal O_{\tau_+,D}\subset M^{-1}\F_{\sigma,M,D}
                          \subset\mathcal O_{\tau_-,D}.
\]
The left inclusion transfers the lower bound and the right transfers the
upper bound; scaling the affine readout by \(M\) or \(M^{-1}\) leaves
width and time unchanged.
\end{namedproof}

\subsection{Comparison in one dimension}
For \(d=1\), we require \(D\ge2\) because affine functions are
represented exactly.

Exponential approximation of univariate polynomials is known
\citep{hutter2025quantifierreversalapproximationparadigmrecurrent,AHB}: \citet[Equation (9)]{AHB} give time constant
\(72(D+1)\) with an onset depending on degree and coefficient norm.
Their Table 3 reports a \(\sqrt t\) exponent for \(n!\) derivative
bounds and a different scale for unit bounds; in one variable, unit
derivative bounds at all orders including zero yield an entire extension
bounded by \(e^\tau\) on each \(\tau\)-neighborhood via Taylor expansion
at a nearest real point.

For comparison, the discrete Chebyshev cycles of
\citet[Lemmas C.20--C.22 and (190)--(204)]{AHB} for scalar univariate
targets yield the same two upper-bound scales with degree choice
\(d_i=\min(D,\lceil 2^{i/2}\rceil)\) and \(q_i=\lceil 2^i/d_i\rceil\).
On a fixed annulus around the unit circle, \(f((z+z^{-1})/2)\) has
uniformly bounded modulus, so the Laurent coefficient estimate gives a
geometric Chebyshev tail that vanishes at the degree cap. With
precisions \(p_i,n_i\) from their (190), summing errors term by term
adds, on top of that tail,
\[
 2(d_i+1)2^{-p_i}+C2^{-2n_i}\sum_{j=1}^{d_i}j^2=O(2^{-q_i}).
\]
Each cycle costs \(O((d_i+1)(q_i+\log(d_i+1)))=O(2^i)\); while cycle
\(i\)'s result is held, \(1+t=O(2^i)\) and
\(q_i\ge\max(2^{i/2}/2,2^i/D)\), yielding both asserted scales with
constants independent of \(D\). By contrast, our proof uses multivariate
local Taylor expansions and establishes a converse with arbitrary real
weights and a common stopping time.

\clearpage
\section{Executing one program at every budget}\label{app:execution}

This appendix establishes the three-resource tradeoff for low-order \ho\ targets in the mixed fixed-point format (Corollary~\ref{cor:three}), characterizes the largest safe single-sample cone height (Proposition~\ref{pr:localheight}), and reports deterministic execution experiments measuring the constant-factor layer overhead of all-time availability.

\subsection{Time, storage and input quantization}\label{sec:joint}
\begin{corollary}[Three resources]\label{cor:three}
In the mixed format, for $0<s\le1$, $m\ge d+k+41$ fixed, $1\le b\le B$, sufficiently large constant coefficient and clipping bounds, and $1\le p\le\infty$,
\[
 \sup_{f\in\HH^s}\inf_\theta e_p(f,\theta,T)
 \asymp \big(1+\min\{T,B,2^{bd}\}\big)^{-s/d}.
\]
The upper bound holds for all $T$ with one network per $f,B,b$ and monotone readouts from below.
\end{corollary}
\begin{proof}
For the upper bound, keep the longest prefix of complete stages through level $b-1$ that fits inside $\lfloor B/5\rfloor$ program symbols and append zeros. Because cumulative padded length through stage $j$ is comparable to $2^{dj}$, the last level $l$ finished by step $T$ obeys $2^{dl}\asymp 1+\min\{T,B,2^{bd}\}$ (with $l=0$ before the first completion). Apply Appendix~\ref{app:precision} for $l>0$; the initial state $Y_0=0$ and readout $y_0=-\one$ suffice for $l=0$ (including $b=1$). One may also stop at $j=b$: the terminal halving leaves the readout unchanged, and the idle suffix never invokes a finer mesh.

For the prescribed-time converse, add the input-quantization lower bound to \Tref{thm:fixed}. The unit ball contains $g_b(x)=\dist(x_1,\delta\Z)^s$ ($\delta=2^{-b}$) in one output component. On each uniform $b$-bit input cell, this function has the law of $M U^s$ with $M=(\delta/2)^s$ and $U$ uniform on $[0,1]$. Integrating about the median gives mean absolute error at least $M(1-2^{-s})/(1+s)$ for any cell constant, yielding error $\gtrsim 2^{-bs}$ in every stated norm.
\end{proof}

\clearpage
\subsection{The largest safe height from one sample}\label{sec:largestheight}
Use $F=(1+f)/2$ in one component, rounded input $x'=Q_bx$, mesh $h=2^{-j}\ge\delta$, dyadic height unit $\max(h,h^s/2)\le H\le1/2$, and fixed slope $a=H/h$, forming the candidate $\max_q(H n(F(q))-a\|x'-q\|_1)_+$ from one node rule $n:[0,1]\to\N_0$.
\begin{proposition}\label{pr:localheight}
The candidate lies below $F$ for all targets and inputs if and only if $n(v)\le n_*(v)$ for all $v$, where
\[
 R=\max_{r\in\{0,\delta,\ldots,1-\delta\}}\big((r+\delta)^s/2-ar\big),
 \qquad n_*(v)=\max\{0,\lfloor(v-R)/H\rfloor\}.
\]
The maximal rule preserves the unit bound on neighboring height differences.
\end{proposition}
\begin{proof}
Since the maximand is nonincreasing for $r\ge h-\delta$, some maximizer $r_*$ satisfies $r_*\le h-\delta$ and $0<R\le H$. For $r=\|x'-q\|_\infty<1$, variation from $q$ to $x$ is at most $(r+\delta)^s/2\le R+ar$, while at $r=1$ the penalty is at least one; this proves sufficiency, and neighboring samples differ by at most $H$.

For necessity, if $n(v)>n_*(v)$, take $q=0$ and $F(x)=(v-\|x\|_\infty^s/2)_+$, so $2F-1$ lies in the ball. As $x_1$ increases to $r_*+\delta$ with other coordinates zero, the origin cone is eventually $Hn(v)-ar_*\ge a\delta>0$, strictly exceeding the limiting target $(v-R-ar_*)_+$.
\end{proof}

\head{Fixed-point implementation.}
The rounded scan requires $H=2^{-\ell}$ with $1\le\ell\le j\le b$ in the stated range; it stores $hn_*$ and doubles the maximum $j-\ell$ times. Because $n_*\le1/H\le2^j$ and neighbors differ by at most one, the instruction bound in Appendix~\ref{app:lowrows} holds with height-dependent publication times.

\clearpage
\subsection{Test functions and continuum error}\label{sec:cellrisk}
We test scalar outputs for $(d,s)\in\{1,2\}\times\{1,1/2\}$ at widths $43$ and $44$, compiling six deterministic targets per setting for primary comparisons and reserving six further targets per setting for a separate follow-up. All have the form $c+\prod_{i=1}^d g_i(x_i)$ ($-3/8\le c\le 1/8$), using the same target function at every time and precision; a zero target provides a separate control.

For $s=1$, each factor is piecewise linear on quarters with initial value in $[1/8,1/4]$, slopes in $[1/4,1/2]$, and optional reflection. For $s=1/2$, put $\psi(u)=\dist(u,\Z)$ and
\[
 g_i(u)=v_i+\sum_{l\ge0}a_{il}\psi(2^l u),\qquad
 a_{il}=\epsilon_{il}2^{-3-\lceil l/2\rceil},\quad
 v_i\in[13/32,18/32],
\]
with 12-periodic signs, keeping each factor in $[1/8,3/4]$. For increments $2^{-n-1}<w\le2^{-n}$, summing $2^{-l/2}\min(2^lw,1/2)$ separately over $l<n$ and $l\ge n$ bounds each sum by $(1+\sqrt{2})\sqrt w$; thus each factor has half-order seminorm at most $(1+\sqrt2)/4$ and the product seminorm is at most $2(3/4)(1+\sqrt2)/4<1$.

\head{Measuring error inside cells.}
On any $b$-cell ($b\ge2$) with factor endpoint values $l_i,r_i$, all rough-factor terms below level $b$ are affine, while each remaining tent has mean $1/4$ and variance $1/48$. Distinct centered tents are orthogonal: on every period of the finer tent the coarser one is affine, and the centered finer tent has zero mean and first moment. Hence the conditional moments are
\[
 \mu_i=(l_i+r_i)/2+\tfrac14\sum_{l\ge b}a_{il},
 \qquad V_i=(r_i-l_i)^2/12+\tfrac1{48}\sum_{l\ge b}a_{il}^2.
\]
The tails are geometric over period 12 (omitted for linear pieces). By independence inside each cell, $\mu=c+\prod_i\mu_i$ and $V=\prod_i(V_i+\mu_i^2)-\prod_i\mu_i^2$. With $\mathbb E$ averaging the $2^{bd}$ cells and $y$ the actual cell output,
\[
             e_2^2=\mathbb E V+\mathbb E(\mu-y)^2 .
\]
Here $\mathbb E V$ is the optimal squared error for unrestricted cell constants: purely from input information, even one fixed rough target has $\mathbb E V\gtrsim 2^{-b}$ at \emph{every} $b\ge2$ (from its level-$b$ coefficient and positive factors), while smooth targets obey $\mathbb E V\gtrsim 2^{-2b}$ by the slope bound.

\head{Protocol.}
Set $H_j=2^{-\min(j,1+\lfloor sj\rfloor)}$ and use the two-unit rule of \Aref{app:precision}, padding each stage to $48\cdot2^j$ steps ($d=1$) or $64\cdot4^j$ ($d=2$) with cumulative length $S_j$. Take $J=14,7$ and $b=4,6,\ldots,14$ or $b=2,3,\ldots,7$, respectively. With $A=\{S_j,\lfloor .63 S_j\rfloor:1\le j\le J\}$, cross times $A\cup\{0,1,8S_J\}$ with budgets $B=5n+r$ ($n\in A\cup\{7,2S_J\}$, $r$ cycling zero through four as $n$ increases), keeping $\min(S_b,\lfloor B/5\rfloor)$ symbols then zeros. A publication scheduled at $p$ is visible when $T\ge p$ and at least $p-1$ prefix symbols remain, yielding $100{,}968$ shared-trajectory evaluations including controls.

For every prefix, $e_2(t)(1+\min(t,B,2^{bd}))^{s/d}$ attains its maximum just before an update or when the scaling factor stops increasing, checked exactly from the publication list. At a completed stage, the nearest node to $x'$ costs at most $H_j$ in variation, $3H_j$ in height loss, and $dH_j/2$ in distance before rescaling, giving $e_\infty\le(8+d)H_j$. Since $S_j\le C_d 2^{dj}$ ($C_1=96,C_2=86$), the scaled error is bounded by $2(8+d)(10C_d)^{s/d}$, including the initial period.

\clearpage
\subsection{Independent budgets and the cost of one trajectory}\label{sec:delaytest}
\begin{figure}[ht]
\centering
\includegraphics[width=\linewidth]{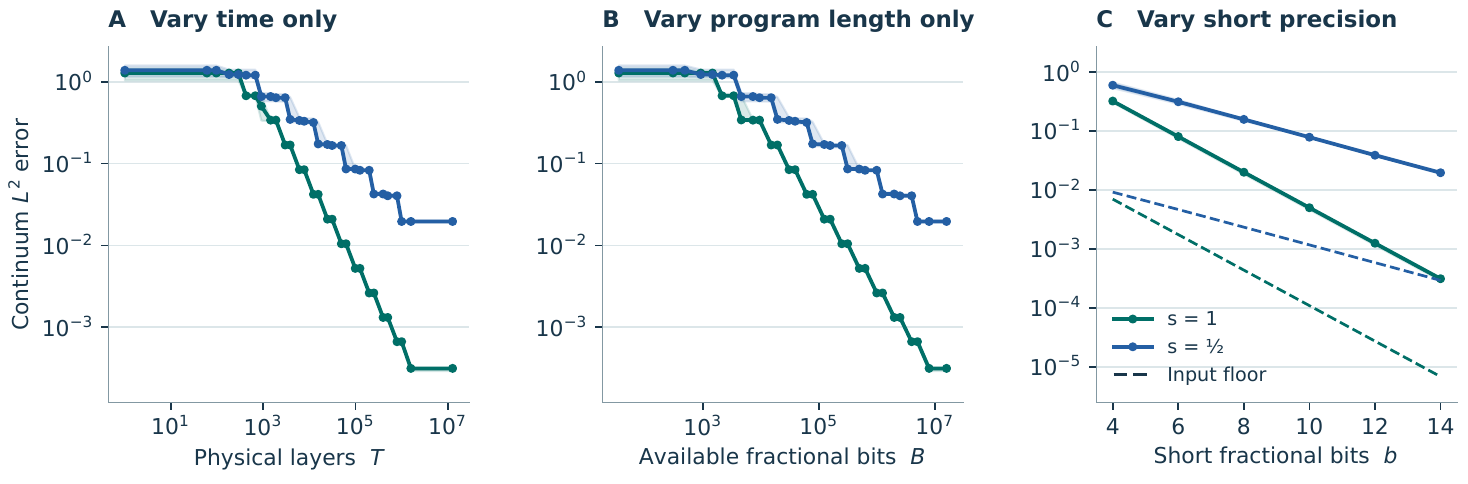}
\caption{One-dimensional medians and ranges over the six primary targets (plotting one dimension only, varying one resource while holding the other two at their maxima). Dashed curves give the median input floor $(\mathbb E V)^{1/2}$.}\label{fig:res}
\end{figure}

Figure~\ref{fig:res} reflects the cost of five bits per instruction in one dimension. Across all four settings (in Table~\ref{tab:delay} order), observed scaled maxima were $3257.44$, $86.35$, $97.98$, and $16.03$, below the respective ceilings $17280$, $557.71$, $586.52$, and $108.31$. Final median ratios to the input floor were $44.4$, $66.9$, $94.4$, and $116.6$, motivating the follow-up below.

\head{A budget-specific reference.}
To isolate the cost of progressive availability, omit optional padding and compare against a dedicated single-stage program running on the \emph{same} recurrent matrix: after one idle step and $j-1$ halvings, the dedicated program executes only stage $j$. Both schedules pay all mandatory alignment waits and produce the exact same stage-$j$ candidate. Write $p_j,q_j$ for progressive and dedicated publication times, $D=\max_{j\le J}p_j/q_j$ for the worst arrival delay (distinct from the decoder base and the coordinate degree cap), and $u=\min(T,\lfloor B/5\rfloor+1)$ at $b=J$. Let $E_{\mathrm{single}}(u)$ denote the smallest $L^2$ error among the initial readout and all stages with $q_j\le u$ (choosing one dedicated stage for the entire domain). Because the progressive trajectory retains earlier improvements, it obeys $E_{\mathrm{prog}}(\lceil Du\rceil)\le E_{\mathrm{single}}(u)$, dilating both time and program capacity while comparing only these two schedules.
\begin{table}[ht]
\centering
\begin{tabular}{ccrrrr}\toprule
$d$&$s$& Median $p_J/q_J$&Largest $D$&Largest $E_{\mathrm{prog}}(u)/E_{\mathrm{single}}(u)$&Final median $e_2$\\\midrule
1&1&2.358&2.381&4.465&0.000313\\
1&$1/2$&2.252&2.320&2.267&0.01963\\
2&1&1.348&1.454&2.420&0.03973\\
2&$1/2$&1.348&1.455&2.167&0.28146\\\bottomrule
\end{tabular}
\caption{Progressive availability on the primary targets. Equal-budget ratios cover all distinct budgets; the final column reports the last progressive estimate.}\label{tab:delay}
\end{table}

\clearpage
\subsection{Safety margins and checks on the implementation}\label{sec:marginexp}
\begin{figure}[ht]
\centering
\includegraphics[width=\linewidth]{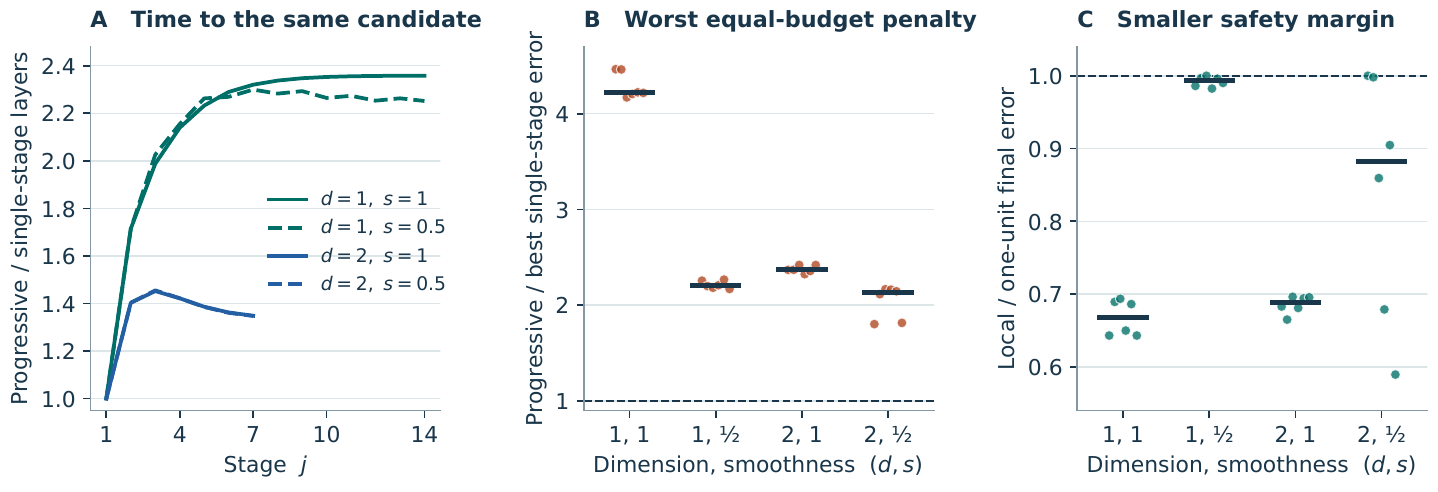}
\caption{Panel~A shows median publication delays; Panel~B shows the largest equal-budget loss ratio per primary target; Panel~C compares the maximal local rule with the one-unit rule on the separate follow-up targets. In B and C, bars denote medians and the horizontal spread of points aids visibility.}\label{fig:paired}
\end{figure}

\head{A follow-up with new targets.}
On the follow-up targets at $b=J$ (Figure~\ref{fig:paired}, panel~C, and Table~\ref{tab:margin}), we keep target samples, matrix, and padded stage budgets fixed, varying only the height rule. Evaluating $R$ in Proposition~\ref{pr:localheight} offline gives maximizing distance zero for $s=1$ and $(1/(16a^2)-\delta)_+$ on these dyadic grids for $s=1/2$, checked against all distances. The integer test $v-Hn+ar_*\ge(r_*+\delta)^s/2$ selects the largest feasible positive integer $n$, returning zero if none passes (including when $v<R$). Taking only half this margin fails on the proof's origin example at $v=H+R/2$.

\begin{table}[ht]
\centering
\begin{tabular}{ccrrrrr}\toprule
$d$&$s$&Two units&One unit&Local&Local / two&Local / one\\\midrule
1&1&0.000299&0.000179&0.000120&0.399&0.668\\
1&$1/2$&0.01950&0.01178&0.01161&0.596&0.993\\
2&1&0.03991&0.02446&0.01684&0.422&0.689\\
2&$1/2$&0.30342&0.17984&0.15511&0.523&0.882\\\bottomrule
\end{tabular}
\caption{Final continuum $L^2$ errors on six separate follow-up streams per setting. The last two columns report medians of paired ratios; Local denotes the rule of Proposition~\ref{pr:localheight}.}\label{tab:margin}
\end{table}

At matched stage ends, the local rule improved on one unit for 22 of 24 final outputs (tying on two) and beat two units in all 24. Because larger heights can alter increment counts and delay a publication, local error transiently exceeded one-unit error on 17 targets, spanning at most $0.209\%$ of integer times from zero through $S_J$ on any one target, with peak instantaneous ratio $1.716$ after rounding. Without padding, final publication-time ratios lay between $0.983$ and $1.010$. These are layer counts only, with no claim of faster hardware execution.

\clearpage
\subsection{Validation, controls and reproducibility}
\head{Counting the delay.}
Put $W_i=(d+2)[(d+4)(2^i+1)^d+(d+2)2^i+i+2]$. By \Aref{app:lowrows}, earlier stages take at most $\sum_{i<j}W_i$ steps, the first distance operation aligns both stage-$j$ scans within at most $d-1$ extra steps, and a dedicated scan needs at least $3(d+3)(2^j+1)^d$ layers (site visits, moves, initial wait, and publication delay), giving
\[
 \frac{p_j}{q_j}\le1+\frac{d-1+\sum_{i<j}W_i}{3(d+3)(2^j+1)^d}.
\]

All 252 nonconstant target--stage pairs passed. Evaluating both schedules at zero and at the union of their publication times, the worst equal-budget ratio occurred for $d=s=1$ at $u=243165$, where the progressive scan had reached level 12 while a dedicated program could finish level 14 (errors $0.001292$ and $0.000289$ after rounding).

\head{Matrix and clock checks.}
We ran $1{,}170$ primary and $144$ follow-up replays (eight inputs each), using one matrix per dimension for all scalar programs with single input rounding, exact accumulation, state clipping $[0,64]$, and output clipping $[-64,64]$. Because each matrix update of $P$ cancels its leading digit, a shift tracks the exact suffix, whose first $b+11$ bits suffice for every rounded threshold: since $P$ carries coefficient $32^2$, doubled integer row coefficients let us floor $2048\cdot2^bP$ before adding the integer short contribution and dividing by two, with no schedule entering the recurrence.

Direct integer multiplication agreed at 20,818 times in 20 small cases (including three outputs and cuts after $p-2,p-1,p$ symbols), verifying readout and pulse at every change, publication, and next step. All 32 injected decoder, offset, timing, or value faults were detected.

\head{Independent evaluation.}
For the continuum calculation we used the equivalent maximum of cones on the rounded grid, where unit height differences let a maximizing node move to a corner of its containing cell without loss. We independently enumerated all nodes on the probes; the moment calculation then accounts for the cell interior. Computing the first two moments directly or by pooling child cells differed by at most $5.6\cdot10^{-17}$ in absolute value.

\head{Controls and scope.}
The zero target exhibits different slopes under the imposed $H_j$ and shares its prefix through level $b$ with $g_b$ from Corollary~\ref{cor:three}, despite their different continuum errors. For the constant-one target, if $x'=Q_bx$ is a level-$j$ node, its cone attains $1-rH_j$ for margin $r=1,2$; earlier candidates cannot exceed this since $H_i\ge H_j$ for $i\le j$, leaving published residual $2rH_j$ there. Recording $1-y(0)$ at each level's publication with $b=J$ and $1\le j\le J$ ($J=14$ in one dimension, $7$ in two) across two smoothness labels and two margins gave $2\cdot2(14+7)=84$ scalar checks, all exact; off the stage grid, the distance penalty still enters the candidate. These integrated losses describe deterministic low-order programs on prescribed targets; training and generalization were outside the study.

\head{Target generation.}
Seed NumPy's PCG64 at $640271+10000d+100/s+i$ ($i=0,\ldots,5$ primary; $6,\ldots,11$ follow-up) and draw independent uniform integers on inclusive ranges: $512c$ from $[-192,64]$, and per axis in order either initial value times 16 from $[2,4]$, four slopes times 16 from $[4,8]$, and a reflection bit (smooth factors), or $32v_i$ from $[13,18]$ and twelve sign bits with zero meaning negative (rough factors).

\end{document}